\documentclass{article}
\usepackage{microtype}
\usepackage{graphicx}
\usepackage{booktabs}
\usepackage{hyperref}
\usepackage{etoc}

\usepackage[preprint]{icml2026}
\makeatletter\providecommand{\@LN}[2]{}\providecommand{\@LN@col}[1]{}\makeatother %
\usepackage[T1]{fontenc}
\usepackage[utf8]{inputenc}
\usepackage{amsmath,amssymb,mathtools,bm}
\usepackage{amsthm}
\newtheorem{lemma}{Lemma}
\newtheorem{proposition}{Proposition}
\newtheorem{theorem}{Theorem}
\newtheorem{corollary}{Corollary}
\usepackage{tabularx,array,multirow,colortbl}
\usepackage{tikz,pgfplots}
\pgfplotsset{compat=1.18}
\usepgfplotslibrary{groupplots}
\usetikzlibrary{positioning,arrows.meta,fit,calc,patterns,decorations.pathreplacing}
\usepackage[capitalize]{cleveref}
\definecolor{oursbg}{RGB}{226,239,249}
\definecolor{wr}{RGB}{31,119,180}
\definecolor{ns}{RGB}{160,160,160}
\definecolor{sf}{RGB}{214,96,77}
\newcommand{\ours}{\rowcolor{oursbg}}
\newcommand{\method}{state writing}
\newcommand{\Method}{State writing}

\makeatletter\renewcommand{\Notice@String}{Preprint.}\makeatother
\AtBeginDocument{\hypersetup{pdfsubject={},pdfauthor={Anonymous Authors}}}
\icmltitlerunning{Verified and Learned State Writing for Few-Step Flow-Map Language Models}

\begin{document}
\twocolumn[
\icmltitle{Verified and Learned State Writing for\texorpdfstring{\\}{ }Few-Step Flow-Map Language Models}
\begin{icmlauthorlist}
\icmlauthor{Zhiqi Li}{gt}
\icmlauthor{Yuchen Zhu}{gt}
\icmlauthor{Fred Zhangzhi Peng}{duke}
\icmlauthor{Duowen Chen}{gt}
\icmlauthor{Molei Tao}{gt}
\icmlauthor{Bo Zhu}{gt}
\end{icmlauthorlist}
\icmlaffiliation{gt}{Georgia Institute of Technology, Atlanta, GA, USA}
\icmlaffiliation{duke}{Duke University, Durham, NC, USA}
\icmlcorrespondingauthor{Zhiqi Li}{zli3167@gatech.edu}
\icmlkeywords{flow maps, language models, speculative decoding, reinforcement learning}
\vskip 0.3in
]
\printAffiliationsAndNotice{}
\etocdepthtag.toc{body}
\begin{abstract}
Continuous diffusion language models, and the flow-map models distilled from them, compute all positions of a block of tokens jointly in a continuous state. The positions are coupled in the computation of the distributions, but the endpoint of a call of the network factorizes into one distribution per position, so the token chosen at one position leaves the distribution at every other unchanged. Distilled flow-map models are used as drafters in speculative decoding of autoregressive models and as few-step generators, and both uses are limited by this endpoint: in speculative decoding, all branches of the verification tree are therefore given the same children; in reward training, the policy remains a product over positions. We introduce \method{}, an approach for conditioning the calls of a flow-map model on chosen tokens. It feeds chosen tokens back into the state and resets the remaining positions to noise, and the next call conditions on them: we prove that the optimal denoiser returns the exact conditional at every position, and a released flow-map model never trained on written tokens already exhibits this conditioning. In speculative decoding, a second call that writes no token adds no accepted tokens, whereas writing the prefixes of the verification tree achieves the highest speed-up, $6.5\times$ on Qwen3-8B, with no training and no change to the output, and $7.0\times$ with a fine-tuned 32-token drafter. In generation, the task's reward trains which positions to write, and four-call accuracy on hard Sudoku rises from 71.8\% with the tuned sampler to 82.2\%, against 68.8\% when the same reward trains the endpoint.
\end{abstract}

\section{Introduction}
\label{sec:in000tro}

Continuous diffusion language models generate a block of tokens through a continuous computation that couples all positions~\citep{plaid,langflow,elf,sigma}. Flow-map language models distill this process into a map that predicts its endpoint in one network call~\citep{fmlm,dfm}. One call therefore proposes a whole block efficiently: a flow-map model solves reasoning tasks in a few calls~\citep{postrefine}, and as a drafter in speculative decoding it proposes many tokens at once for a target model to verify~\citep{flashmap}. Both uses depend on how the tokens of the block are chosen.

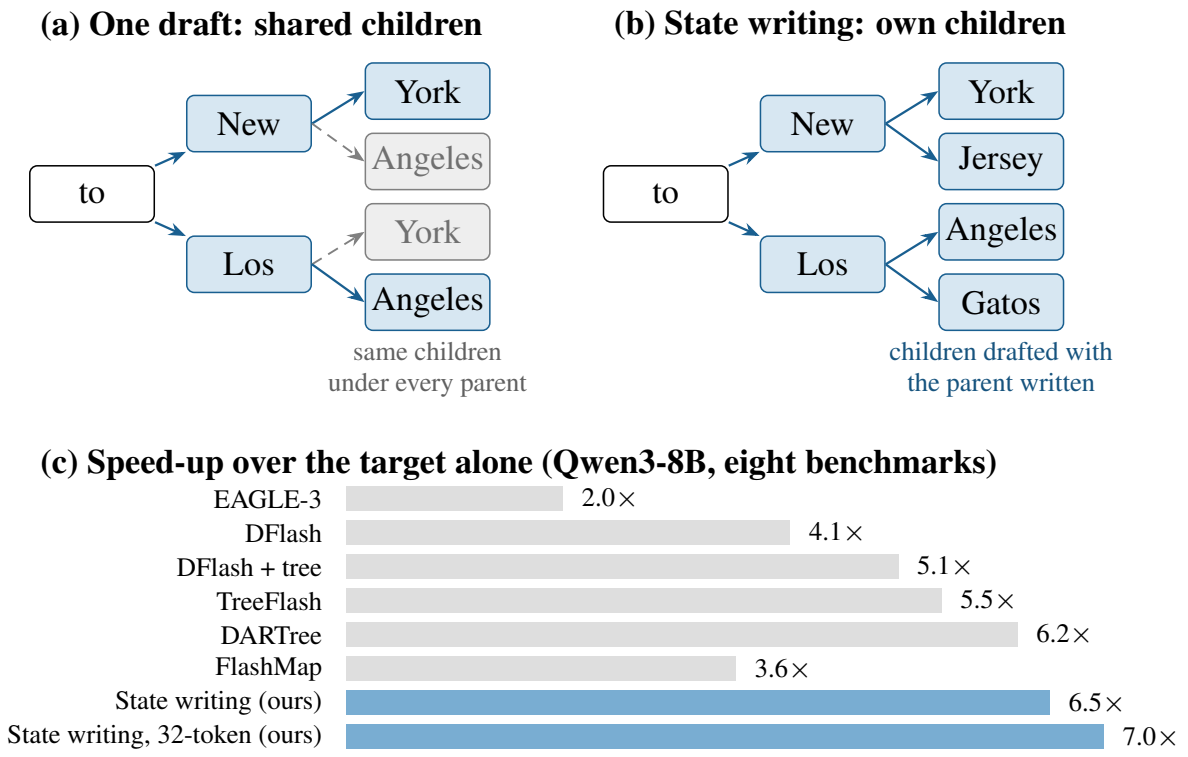
\begin{figure}[t]
\centering
\resizebox{0.96\linewidth}{!}{%
\begin{tikzpicture}[font=\small,
  tokn/.style={draw,rounded corners=2pt,minimum height=5.2mm,minimum width=11.5mm,inner sep=1.5pt},
  good/.style={tokn,fill=wr!18,draw=wr!80!black},
  bad/.style={tokn,fill=ns!18,draw=ns!80!black,text=ns!70!black},
  root/.style={tokn,fill=white},
  ge/.style={-{Stealth[length=1.6mm]},wr!80!black,line width=0.6pt},
  be/.style={-{Stealth[length=1.6mm]},ns!80!black,densely dashed,line width=0.5pt}]
\node[font=\small\bfseries,anchor=west] at (-0.6,2.75) {(a) One draft: shared children};
\node[root] (r) at (0,1.2) {to};
\node[good] (n) at (1.45,1.85) {New};
\node[good] (l) at (1.45,0.55) {Los};
\node[good] (ny) at (3.1,2.15) {York};
\node[bad] (na) at (3.1,1.5) {Angeles};
\node[bad] (ly) at (3.1,0.85) {York};
\node[good] (la) at (3.1,0.2) {Angeles};
\draw[ge] (r) -- (n); \draw[ge] (r) -- (l);
\draw[ge] (n.east) -- (ny.west); \draw[be] (n.east) -- (na.west);
\draw[be] (l.east) -- (ly.west); \draw[ge] (l.east) -- (la.west);
\node[font=\scriptsize,align=center,text=ns!60!black] at (3.1,-0.42) {same children\\under every parent};
\begin{scope}[xshift=5.3cm]
\node[font=\small\bfseries,anchor=west] at (-0.6,2.75) {(b) \Method: own children};
\node[root] (r) at (0,1.2) {to};
\node[good] (n) at (1.45,1.85) {New};
\node[good] (l) at (1.45,0.55) {Los};
\node[good] (ny) at (3.1,2.15) {York};
\node[good] (nj) at (3.1,1.5) {Jersey};
\node[good] (la) at (3.1,0.85) {Angeles};
\node[good] (lg) at (3.1,0.2) {Gatos};
\draw[ge] (r) -- (n); \draw[ge] (r) -- (l);
\draw[ge] (n.east) -- (ny.west); \draw[ge] (n.east) -- (nj.west);
\draw[ge] (l.east) -- (la.west); \draw[ge] (l.east) -- (lg.west);
\node[font=\scriptsize,align=center,text=wr!70!black] at (3.1,-0.42) {children drafted with\\the parent written};
\end{scope}
\begin{scope}[yshift=-1.3cm]
\node[font=\small\bfseries,anchor=west] at (-0.6,0) {(c) Speed-up over the target alone (Qwen3-8B, eight benchmarks)};
\foreach \name/\v/\st [count=\i] in {EAGLE-3/2.0/ns!35, DFlash/4.1/ns!35, DFlash + tree/5.1/ns!35, TreeFlash/5.5/ns!35, DARTree/6.2/ns!35, FlashMap/3.6/ns!35, \Method{} (ours)/6.5/wr!60, {\Method{}, 32-token (ours)}/7.0/wr!60} {
  \fill[\st] (2.35,-0.315*\i+0.12) rectangle ++(\v*1.0,-0.23);
  \node[anchor=east,font=\scriptsize] at (2.25,-0.315*\i) {\name};
  \node[anchor=west,font=\scriptsize] at (2.4+\v*1.0,-0.315*\i) {\v$\times$};
}
\end{scope}
\end{tikzpicture}}
\caption{\textbf{A parallel draft gives every branch of the verification tree the same children; writing each branch's prefix into the drafter's state gives each branch its own.} (a) One draft fills the positions of a block independently, so the tree verifies combinations that the target never produces (grey). (b) With the parent written, the same frozen drafter proposes the children of that parent. (c) Decoding speed; the last row fine-tunes the drafter (\cref{tab:main}).}
\label{fig:lattice}
\end{figure}

The computation of the distributions couples the positions, but the choice of tokens does not. The model returns one distribution per position, and each is computed from the state of the whole block, so every distribution depends on all positions. The tokens are then chosen from these distributions independently: choosing a token at one position does not change the distribution at any other. For example, if the first position assigns probability to \emph{New} and \emph{Los} and the second to \emph{York} and \emph{Angeles}, all four pairs remain possible whether the first token is \emph{New} or \emph{Los} (\cref{fig:lattice}a). This independence limits both verification and reward training. In speculative decoding, a verification tree~\citep{ddtree} built from these distributions gives every branch the same children: here \emph{New Angeles} appears alongside \emph{New York} and wastes a candidate that the target never accepts. In reward training, the policy is a product of the per-position distributions: a reward can change these distributions, but it cannot condition one position on the token chosen at another.

A natural remedy is to call the model again. However, this does not remove the limitation when the next call receives distributions rather than tokens. The standard sampler feeds the soft per-position distributions back into the state~\citep{fmlm,flashmap}. Reward training of continuous language models instead treats the noise added to the state as the action and gains little without a critic trained alongside the model~\citep{cfrl}. Neither lets the model condition on a chosen token, so the endpoint factorizes as before. As a result, with the released drafters a second call adds no accepted tokens to the verification tree, and on hard Sudoku, a reward on the one-call endpoint lowers eight-call accuracy from 78.9\% to 70.7\%.

\begin{figure*}[t]
\centering
\resizebox{0.96\linewidth}{!}{%
\begin{tikzpicture}[x=1cm,y=1cm,font=\footnotesize,
  ar/.style={-{Stealth[length=1.6mm,width=1.3mm]},line width=0.6pt,black!75},
  lab/.style={font=\scriptsize,text=black!60},
  hd/.style={font=\footnotesize\bfseries,anchor=west,inner sep=0pt}]
\newcommand{\dist}[7]{%
  \node[anchor=east,inner sep=0pt,font=\scriptsize] at (#1+0.98,#2+0.17) {#3};
  \node[anchor=east,inner sep=0pt,font=\scriptsize] at (#1+0.98,#2-0.17) {#5};
  \fill[#7] (#1+1.06,#2+0.08) rectangle ++(#4*0.62,0.18);
  \fill[#7] (#1+1.06,#2-0.26) rectangle ++(#6*0.62,0.18);
  \draw[black!35,line width=0.3pt] (#1+1.06,#2-0.34) -- ++(0,0.68);}
\newcommand{\noisecell}[2]{\draw[black!45,line width=0.35pt] plot[smooth,samples=30,domain=0:0.9] (#1+\x,{#2+0.09*sin(1800*\x)+0.05*sin(4300*\x+40)});}
\node[hd] at (-0.3,1.78) {One call};
\dist{-0.15}{0.95}{New}{0.55}{Los}{0.45}{black!45}
\dist{-0.15}{0.05}{York}{0.55}{Angeles}{0.45}{black!45}
\dist{-0.15}{-0.85}{is}{0.5}{has}{0.5}{black!45}
\draw[black!45,line width=0.4pt] (1.72,1.3) -- (1.84,1.3) -- (1.84,-1.2) -- (1.72,-1.2);
\draw[ar] (1.84,0.05) .. controls (2.55,0.05) and (2.35,1.0) .. (3.1,1.0);
\draw[ar,wr] (1.84,0.05) .. controls (2.55,0.05) and (2.35,-1.1) .. (3.1,-1.1);
\node[hd] at (3.25,1.78) {Standard sampler};
\node[lab,anchor=west] at (6.0,1.78) {passes on the soft prediction};
\node[anchor=west,inner sep=0pt,font=\scriptsize\itshape] at (3.25,1.0) {soft prediction};
\draw[ar] (5.2,1.0) -- node[above,lab,inner sep=1.5pt] {next call} (6.75,1.0);
\dist{6.6}{1.0}{New}{0.55}{Los}{0.45}{black!45}
\node[sf,font=\small] at (8.72,1.0) {$\times$};
\dist{8.7}{1.0}{York}{0.55}{Angeles}{0.45}{black!45}
\node[sf,font=\small] at (10.82,1.0) {$\times$};
\dist{10.5}{1.0}{is}{0.5}{has}{0.5}{black!45}
\node[anchor=west,font=\scriptsize,align=left,inner sep=0pt] at (12.9,1.0) {still a product: \emph{New York}\\[-1pt]and \textcolor{sf}{\emph{New Angeles}} are both drafted};
\draw[black!25,line width=0.3pt] (3.1,0.42) -- (16.9,0.42);
\node[hd,text=wr] at (3.25,0.08) {State writing};
\node[lab,anchor=west] at (5.4,0.08) {writes tokens and resets the other positions to noise};
\foreach \y/\w in {-0.72/New,-1.6/Los}{
  \node[anchor=west,inner sep=0pt,font=\footnotesize\bfseries,text=wr] at (3.25,\y) {\w};
  \noisecell{4.1}{\y}\noisecell{5.15}{\y}
  \draw[ar,wr] (6.25,\y) -- (6.75,\y);
}
\node[lab,anchor=south,inner sep=1.5pt] at (6.5,-0.62) {};
\dist{6.6}{-0.72}{York}{0.95}{Angeles}{0.05}{wr}
\dist{8.7}{-0.72}{is}{0.9}{has}{0.1}{wr}
\dist{6.6}{-1.6}{York}{0.05}{Angeles}{0.95}{wr}
\dist{8.7}{-1.6}{is}{0.1}{has}{0.9}{wr}
\node[anchor=west,font=\scriptsize,inner sep=0pt] at (10.6,-0.72) {\textcolor{wr}{\textbf{New}} \emph{York is}};
\node[anchor=west,font=\scriptsize,inner sep=0pt] at (10.6,-1.6) {\textcolor{wr}{\textbf{Los}} \emph{Angeles has}};
\node[anchor=west,font=\scriptsize,align=left,inner sep=0pt] at (12.9,-1.16) {each written token gets\\[-1pt]its own continuation};
\end{tikzpicture}}
\caption{\textbf{Tokens passed back into the state let the coupled computation respond.} One call returns a distribution per position. The standard sampler passes on this soft prediction, and the next call returns the same product of distributions. \Method{} writes tokens and resets every other position to noise; here two hypotheses for the first position give two different continuations. The tokens are chosen by a verifier's tree (\cref{sec:tree}) or by a decision trained with the task's reward (\cref{sec:learned}).}
\label{fig:teaser}
\end{figure*}
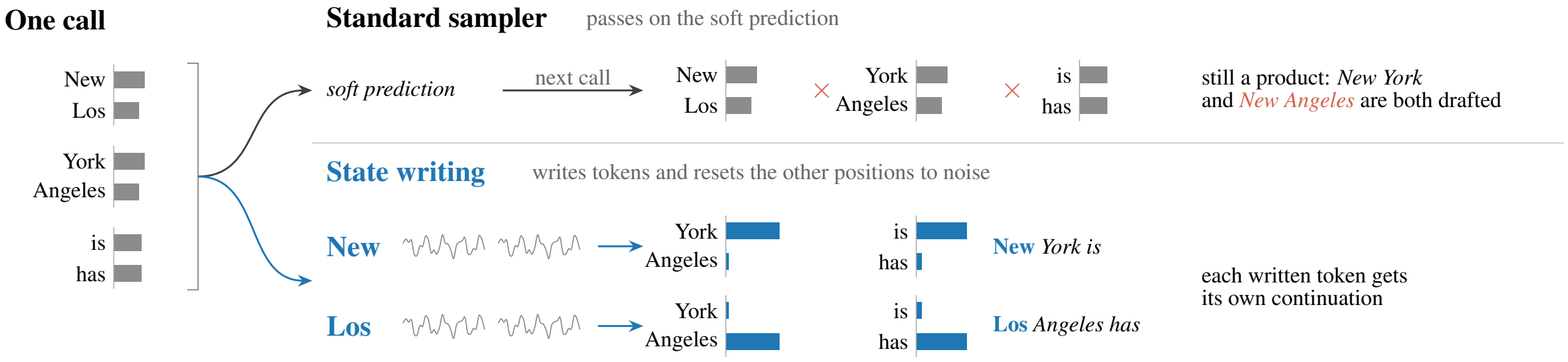

A flow-map language model holds more of the dependence between tokens than its factorized endpoint expresses. \Method{} addresses this by passing tokens instead of distributions: it places chosen tokens in the state and resets the remaining positions to noise, so that the next call predicts the rest of the block given those tokens (\cref{fig:teaser}). This works because a flow-map drafter embeds the likelihood of each token at each position~\citep{flashmap}: a written token puts all of it on that token, and noise spreads it evenly. For such an input, the optimal denoiser returns the distribution of every other position given the written tokens (\cref{sec:theory}). In practice, a released drafter never trained on written tokens already conditions on them: the cross-entropy of target text falls from 3.02 to 0.99 nats per token.

The remaining question is which tokens to write. In speculative decoding, the target verifies every hypothesis, so we take the prefixes of the verification tree and write each into its own copy of the state. A single batched call then drafts the children of every branch (\cref{fig:lattice}b), without training the drafter or changing the target's output. In generation, a wrong write stays in the output, so the write decision is learned from the task's reward. Posterior Refinement, the sampler of FMLM+~\citep{postrefine}, writes the most confident positions, but confidence does not measure how much a write helps the remaining positions. We instead sample the positions according to the model's confidences and, as unmasking orders are trained for masked diffusion language models~\citep{unmaskpolicy,sas,mapg}, train this decision with its exact likelihood and without a critic.

Our contributions are as follows.
\begin{itemize}\setlength{\itemsep}{0pt}\setlength{\parskip}{0pt}\setlength{\topsep}{0pt}
\item We show that verification and reward training of continuous language models are limited by the same factorized endpoint, and that writing tokens into the state removes the limit: the optimal denoiser returns the exact conditional, and a released drafter conditions on written tokens with no training (\cref{sec:theory}).
\item \textbf{Verified state writing.} A verification tree chooses the tokens to write, and decoding on Qwen3-8B reaches the highest speed-up, $6.5\times$, compared with $3.6\times$ for the drafter's released decoding (\cref{fig:lattice}c), with no training and the output unchanged; a fine-tuned 32-token drafter reaches $7.0\times$.
\item \textbf{Learned state writing.} We train the choice of positions to write by reinforcement learning on the task's reward, and four-call accuracy on hard Sudoku rises from 71.8\% for the tuned sampler to 82.2\%, against 68.8\% when the same reward trains the endpoint, and eight-call accuracy on GSM8K from 19.4\% to 32.4\%.
\end{itemize}

\section{Background}
\label{sec:analysis}

This section introduces continuous diffusion language models, the flow-map models distilled from them, and their use as drafters in speculative decoding with a verification tree.

\paragraph{Continuous diffusion language models.}
A continuous diffusion language model generates a block of tokens $y_{1:K}$ by iteratively denoising a continuous state initialized with Gaussian noise. Most models represent each token by an embedding of much lower dimension than the vocabulary, as in Plaid, LangFlow and Sigma~\citep{diffusionlm,cdcd,plaid,langflow,replaid,sigma}; others use its logits~\citep{ssdlm,tess} or its one-hot vector~\citep{fmlm}, and ELF~\citep{elf} and LD4LG~\citep{ld4lg} diffuse the outputs of an encoder. Here we write $e_v\in\mathbb{R}^{D}$ for the vector of token $v$, where $D=V$ for one-hot vectors. The state is then $x_t=(1-t)\,x_0+t\,e(y)\in\mathbb{R}^{K\times D}$, where $x_0$ is Gaussian noise, $e(y)$ stacks the vectors $e_{y_k}$ of the tokens $y=y_{1:K}$, and $t\in[0,1]$; other Gaussian noise schedules can be expressed in this form by rescaling the state and reparameterizing time. A denoiser processes all positions of the state jointly and returns a distribution $\hat q_k(\cdot\mid x_t)$ over the $V$ tokens of the vocabulary at every position $k$; given the state, the tokens are independent, $\hat q(y\mid x_t)=\prod_k\hat q_k(y_k\mid x_t)$. Generation moves from noise at $t=0$ to tokens at $t=1$ by iterative denoising. For example, the sampler of FMLM~\citep{fmlm} moves the state to a later time $u$ with the soft prediction $\hat\delta$, the stack of the denoiser's per-position distributions,
\begin{equation}
x_u=(1-u)\,x_0+u\,\hat\delta ,
\label{eq:semigroup}
\end{equation}
with one time $u$ for the whole block.

\paragraph{Flow-map language models.}
To reduce the number of steps, a flow-map language model distills the denoising trajectory into a network $X_{s,t}$ that maps a state at time $s$ to time $t$~\citep{fmlm,dfm}~\citep{catflowmaps}. As a result, FMLM and FMLM+~\citep{postrefine} generate a block in a few calls. A call from $t=0$ predicts the endpoint distributions $\hat q_k(\cdot\mid x_0)$ of all positions, and further calls refine them through \cref{eq:semigroup}. FMLM+ is also trained on states that contain written tokens. Its sampler, Posterior Refinement, writes the predicted tokens at a set $S$ of unwritten positions, $x^k=e_{y_k}$ for $k\in S$, redraws the other unwritten positions from fresh noise, and repeats until every position is written after $n$ calls. The set is chosen by the confidence $p_k=\max_v\hat q_k(v\mid x)$ at the current state $x$: at call $i$, with unwritten positions $U$, the budget rule writes the $m=\lceil |U|/(n-i+1)\rceil$ most confident of them, the released rule also writes every position with $p_k>\gamma$, and the last call writes all that remain.

\paragraph{Flow-map drafting.}
Speculative decoding speeds up an autoregressive language model, the target, without changing its output. Let $y_{1:K}$ be the tokens that the target produces after the text $h$. We use $a$ for tokens chosen from the flow-map model's predictions. A drafter proposes a draft $a_{1:K}$, and one pass of the target, acting as the verifier, accepts the longest prefix of the draft that matches,
\begin{equation}
A=\max\big\{d\in\{0,\dots,K\}:\ a_{1:d}=y_{1:d}\big\},
\label{eq:accept}
\end{equation}
then commits these tokens and the target's next token, $(a_1,\dots,a_A,\,y_{A+1})$, so a pass yields $\tau=A+1$ tokens. We call $\tau$ the accepted length, and a round the drafter's calls with one target pass. A flow-map model can serve as this drafter. Specifically, in FlashMap~\citep{flashmap} the network is conditioned on the target's hidden features $c$ of $h$, one call from $t=0$ returns the distributions $\hat q_k(\cdot\mid x_0,c)$ of the next block, and the draft is the most probable token at every position, $a_k=\arg\max_v\hat q_k(v\mid x_0,c)$. Such a single sequence of drafted tokens is called a chain.

\paragraph{Tree verification.}
A single chain is lost at its first wrong token. Instead, the target can verify a tree $\mathcal T$ of candidate prefixes in the same pass, with a tree attention mask~\citep{ddtree}; $A$ is then the depth of the deepest node of the tree that matches the target's continuation. Verification keeps the greedy output at temperature 0 and the sampling distribution at positive temperature~\citep{chen2024sequoia}. For a parallel drafter a prefix $a_{1:d}$ is scored by $\prod_{k\le d}\hat q_k(a_k\mid x_0,c)$, and the tree holds the $N$ prefixes with the highest scores; this tree is our baseline. The expected value of $A$ is the sum of the probabilities that the target assigns to the nodes of the tree~\citep{chen2024sequoia} (\cref{eq:mass}).

\section{Analysis of the Factorized Endpoint}
\label{sec:theory}

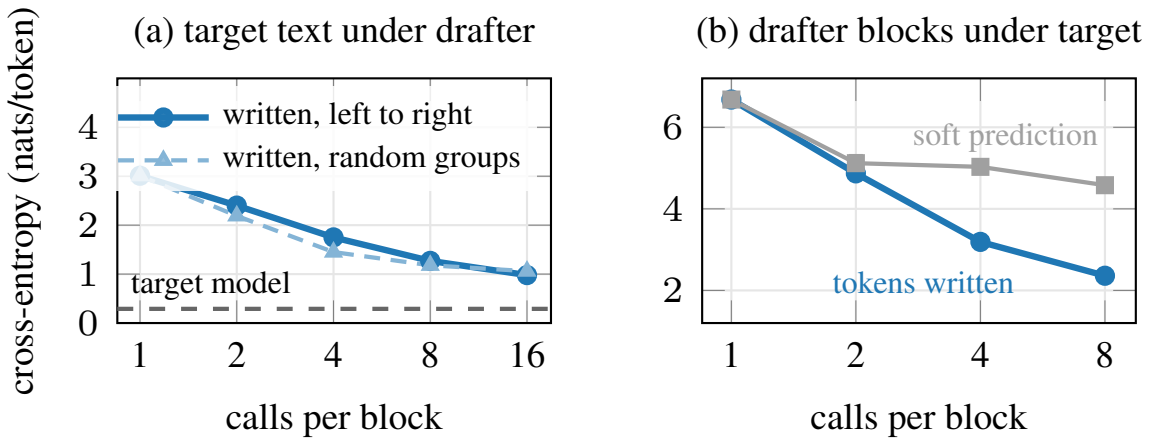
\begin{figure}[t]
\centering
\begin{tikzpicture}
\begin{groupplot}[group style={group size=2 by 1,horizontal sep=10mm},width=4.45cm,height=3.2cm,
  xmode=log,log basis x=2,tick label style={font=\scriptsize},title style={font=\scriptsize,yshift=-1.5mm},label style={font=\scriptsize},
  grid=major,grid style={gray!20},every axis plot/.append style={thick,mark size=1.3pt},
  legend style={font=\tiny,draw=none,fill=white,fill opacity=0.85,text opacity=1,inner sep=1pt,row sep=-1.5pt,legend cell align=left}]
\nextgroupplot[title={(a) target text under drafter},xlabel={calls per block},ylabel={cross-entropy (nats/token)},xtick={1,2,4,8,16},xticklabels={1,2,4,8,16},xmin=0.85,xmax=19,ymin=0,ymax=5,ytick={0,1,2,3,4},legend pos=north east]
\addplot[wr,very thick,mark=*] coordinates {(1,3.01) (2,2.40) (4,1.75) (8,1.27) (16,0.98)};
\addlegendentry{written, left to right}
\addplot[wr!55,densely dashed,mark=triangle*,mark options={solid}] coordinates {(1,3.01) (2,2.19) (4,1.45) (8,1.18) (16,1.06)};
\addlegendentry{written, random groups}
\addplot[black!60,dashed,domain=0.85:19,samples=2,forget plot] {0.29};
\node[anchor=south west,font=\tiny,inner sep=1.5pt] at (axis cs:0.88,0.29) {target model};
\nextgroupplot[title={(b) drafter blocks under target},xlabel={calls per block},xtick={1,2,4,8},xticklabels={1,2,4,8},xmin=0.85,xmax=9.5,ymin=1.2,ymax=7.2]
\addplot[wr,very thick,mark=*,error bars/.cd,y dir=both,y explicit] coordinates {(1,6.68) +- (0,0.11) (2,4.87) +- (0,0.11) (4,3.19) +- (0,0.11) (8,2.36) +- (0,0.09)};
\node[anchor=east,font=\tiny,text=wr,inner sep=1pt] at (axis cs:5,2.2) {tokens written};
\addplot[ns,mark=square*,error bars/.cd,y dir=both,y explicit] coordinates {(1,6.68) +- (0,0.11) (2,5.12) +- (0,0.20) (4,5.03) +- (0,0.17) (8,4.58) +- (0,0.12)};
\node[anchor=south,font=\tiny,text=ns,inner sep=2pt] at (axis cs:4.6,5.1) {soft prediction};
\end{groupplot}
\end{tikzpicture}
\caption{\textbf{The cross-entropy of the factorized endpoint falls with every write.} Released FlashMap drafter, 16-token blocks, no training; lower is better. (a) The target's text under the drafter, with a block decided in several calls and the earlier positions written. (b) The drafter's generated blocks under the target.}
\label{fig:price}
\end{figure}

A single call of a flow-map model cannot condition on chosen tokens and so loses the total correlation of the block (\cref{prop:gap}); writing the tokens into the next input restores the conditioning (\cref{prop:write}) and reduces the gap, which the released network confirms (\cref{fig:price}).

\paragraph{Setting.} Fix a context $c$, if present, and let $q(y)$ be the distribution of the block $y=(y_1,\dots,y_K)\in[V]^K$ that is to be filled, with marginal $q_k$ at position $k$. Here $q$ is the drafter's uncertainty about the block, which remains even when the target determines it. To measure the dependence between tokens that a factorized call loses, we use the cross-entropy on blocks drawn from $q$, as analyses of parallel unmasking do~\citep{lavenant2025error,chen2025optimal}: $\mathbb E_q[-\log\hat q(y)]=H(q)+\mathrm{KL}(q\,\|\,\hat q)$.

\paragraph{Factorization of the endpoint.}
A call returns a product over positions. \Cref{prop:gap} shows that, by predicting them independently, it loses their total correlation.
\begin{proposition}[Factorization gap; proof in \cref{app:theory}]
\label{prop:gap}
Let a call from the noise $x_0$ return the product $\hat q(y\mid x_0)=\prod_k \hat q_k(y_k\mid x_0)$, and let $\bar q(y)=\mathbb E_{x_0}[\hat q(y\mid x_0)]$ be the same model averaged over the noise, with marginals $\bar q_k$. For every $x_0$, writing $\hat q_k$ for $\hat q_k(\cdot\mid x_0)$,
\begin{equation}
\mathbb E_{q}[-\log \hat q(y\mid x_0)]=H(q)+\mathrm{TC}(q)+\!\sum_{k}\!\mathrm{KL}(q_k\|\hat q_k),
\label{eq:gap}
\end{equation}
with the total correlation $\mathrm{TC}(q)=\sum_kH(q_k)-H(q)$, and averaged over the noise
\begin{equation}
\begin{split}\mathbb E_{q}[-\log\bar q(y)]={}&H(q)+\mathrm{TC}(q)+\!\sum_{k}\!\mathrm{KL}(q_k\|\bar q_k)\\&-\mathbb E_{q}\log\big(\bar q(y)/\textstyle\prod_k\bar q_k(y_k)\big).\end{split}
\label{eq:mix}
\end{equation}
\end{proposition}
\Cref{eq:mix} describes the same model averaged over the noise: there the shared noise can capture the dependence between tokens~\citep{flashmap}, since the last term can cancel $\mathrm{TC}(q)$. In contrast, \cref{eq:gap} describes a single call, which keeps the factorization gap. Specifically, the total correlation is the dependence among positions that no product captures, $\mathrm{TC}(q)=\sum_kI(y_k;y_{<k})$ with $I$ the mutual information, and a call with exact marginals still leaves a gap of $\mathrm{TC}(q)$, because it does not condition on the tokens that are chosen.

Tree ranking and reward training both act on the product distribution of a single call, so neither can condition on chosen tokens. For a tree, the distribution at position $d{+}1$ is the same after every prefix of length $d$: \emph{New} and \emph{Los} receive the same children, and more noise draws add whole blocks but none conditioned on a chosen prefix (\cref{tab:sens}). With $A$ as in \cref{eq:accept}, the accepted length of a tree is
\begin{equation}
\mathbb E_{y\sim q}[A]=\sum_{d\ge1}q\big(y_{1:d}\in\mathcal T\big)=\sum_{n\in\mathcal T}q(n),
\label{eq:mass}
\end{equation}
so the best tree of $N$ nodes holds the $N$ prefixes most probable under the target, $\prod_{k\le d}q(y_k\mid y_{<k})$, whereas a tree built from the marginals of a call ranks a prefix by $\prod_{k\le d}q_k(y_k)$. \Cref{thm:lattice} in \cref{app:theory} bounds the loss in accepted length by the dependence that remains between tokens, which falls as prefixes are written. Likewise, a reward changes a product policy and cannot condition one sampled token on another.

\paragraph{Conditioning on written tokens.} To condition a call on chosen tokens, the tokens have to be represented in its input. \Cref{lem:suff} shows how the state encodes evidence about each token, and \cref{prop:write} what the optimal denoiser returns when tokens are written. To represent written and unwritten positions in one state, let each position have its own time, $t_k{\to}1$ if written and $t_k{=}0$ if not:
\begin{equation}
x^k=(1-t_k)\,x_0^k+t_k\,e_{y_k},\quad x_0^k\sim\mathcal N(0,I_{D}),
\label{eq:slotpath}
\end{equation}
with independent $x_0^k$ and distinct token vectors $e_v$; training uses one time for the block, $t_k\equiv t$.

\begin{lemma}[Per-position sufficiency; proof in \cref{app:theory}]
\label{lem:suff}
For $t_k<1$ let $\ell_k\in\Delta^{V}$ be the softmax over the tokens $v$ of $\big(t_k\langle x^k,e_v\rangle-\tfrac12t_k^2\|e_v\|^2\big)/(1-t_k)^2$. Then
\begin{equation}
q(y\mid x)\;\propto\;q(y)\prod_{k=1}^{K}\ell_k(y_k).
\label{eq:posterior}
\end{equation}
\end{lemma}
For one-hot vectors, $\ell_k=\operatorname{softmax}\!\big(t_k\,x^k/(1-t_k)^2\big)$. Here $\ell_k$ is the relative likelihood of each token at position $k$ given the state. It is uniform at $t_k{=}0$, where nothing is known about the token, and a point mass as $t_k{\to}1$, where the token is known. At the noise input every $\ell_k$ is uniform, so no chosen token enters the call. In a model whose input embeds $\ell_k$, a chosen token $a_k$ can enter through $\ell_k=\delta_{a_k}$.

\begin{proposition}[Writing is conditioning; proof in \cref{app:theory}]
\label{prop:write}
Let $S\subseteq[K]$ and $a_S$ with $q(y_S=a_S)>0$. If $\ell_k=\delta_{a_k}$ for $k\in S$ and $\ell_k$ is uniform for $k\notin S$, the posterior \eqref{eq:posterior} is $q(y\mid y_S=a_S)$, and the optimal denoiser returns the conditional distribution $q(y_j\mid y_S=a_S)$ \mbox{at every position $j$.}
\end{proposition}
Thus, writing tokens supplies the conditioning that \cref{prop:gap} found missing: the optimal denoiser returns the conditionals given them. Whether a network trained with one time per block does so is tested in \cref{fig:price}.

\paragraph{Correlation left by joint decisions.} Writing adds conditioning (\cref{prop:write}), but conditioning every position on all earlier tokens takes one call per token. With exact conditionals, splitting a block across $G$ calls, each deciding a group of positions given the tokens written before, leaves only the total correlation inside each group (\cref{eq:groups}).

The released network, never trained on written tokens, shows this decrease (\cref{fig:price}a). On target text its cross-entropy falls from 3.02 nats per token with one call to 0.99 with every earlier token written, which recovers 74\% of the gap to the target (0.29). The blocks it generates also improve with every write, to 2.36 nats after eight calls against 4.58 with the soft prediction (\cref{fig:price}b; \cref{tab:samp}). Different written tokens leave different dependence among the remaining positions, so the remaining question is which tokens to write.

\section{State Writing}
\label{sec:method}

\Method{} passes chosen tokens to the next call and resets every other position to noise (\cref{fig:teaser}). The operation is the same for every model that reads written tokens (\cref{sec:write}); the two uses differ in which tokens are written. In speculative decoding the verification tree chooses them for a FlashMap drafter with no training (\cref{sec:tree}). In generation the task's reward trains the choice for FMLM+, in place of the confidence rule of Posterior Refinement (\cref{sec:learned}).

\subsection{Writing Tokens into the State}
\label{sec:write}
\Cref{prop:write} identifies the input to build: a likelihood that is a point mass at the written positions and uniform elsewhere. For chosen tokens $a_k$ at a set $S$ of positions, we construct the likelihood $\tilde\ell_k$ and the state $\tilde x^k$ of every position as
\begin{equation}
\tilde\ell_k=
\begin{cases}
\delta_{a_k}, & k\in S,\\[2pt]
\tfrac{1}{V}\mathbf{1}, & k\notin S,
\end{cases}
\;\;
\tilde x^{k}=
\begin{cases}
e_{a_k}, & k\in S,\\[2pt]
x_0^{k}, & k\notin S.
\end{cases}
\label{eq:write}
\end{equation}
The likelihood is set directly, not computed from the state: at a written position it is the limit $t_k{\to}1$ of \cref{lem:suff}. A write changes only the inputs at the written positions and discards the previous soft prediction: the next call again jumps from time 0, $X_{0,1}(\tilde x)$, and its output at a position $k\notin S$ is the distribution $\hat q_k(\cdot\mid a_S,x_0,c)$.

Both models that we use accept this input (\cref{tab:reads}). FlashMap~\citep{flashmap} embeds the likelihood and reads the state linearly at its input layer, so \cref{eq:write} applies with the network unchanged, although it was never trained on written tokens. A verifier supplies prefixes, $S=\{1,\dots,d\}$ with tokens $a_{1:d}$, and the unwritten positions keep the noise $x_0$ of the first call. FMLM+ is trained with written tokens and takes a written position as its native input at time 1; generation writes arbitrary positions and draws fresh noise (\cref{alg:sw} in \cref{app:results}). The choice of noise makes no consistent difference (\cref{app:results}), whereas keeping the soft prediction removes the gain (\cref{tab:ablmain}).

\begin{table*}[t]
\centering\small
\setlength{\tabcolsep}{2pt}
\resizebox{0.79\textwidth}{!}{%
\begin{tabular}{@{}llcccccccccccccccccc@{}}
\toprule
 & & \multicolumn{2}{c}{GSM8K} & \multicolumn{2}{c}{MATH-500} & \multicolumn{2}{c}{AIME25} & \multicolumn{2}{c}{HumanEval} & \multicolumn{2}{c}{MBPP} & \multicolumn{2}{c}{MT-Bench} & \multicolumn{2}{c}{Alpaca} & \multicolumn{2}{c}{SWE-Lite} & \multicolumn{2}{c}{Mean} \\
\cmidrule(lr){3-4}\cmidrule(lr){5-6}\cmidrule(lr){7-8}\cmidrule(lr){9-10}\cmidrule(lr){11-12}\cmidrule(lr){13-14}\cmidrule(lr){15-16}\cmidrule(lr){17-18}\cmidrule(lr){19-20}
Target & Method & $\times$ & $\tau$ & $\times$ & $\tau$ & $\times$ & $\tau$ & $\times$ & $\tau$ & $\times$ & $\tau$ & $\times$ & $\tau$ & $\times$ & $\tau$ & $\times$ & $\tau$ & $\times$ & $\tau$ \\
\midrule
  & EAGLE-3~\citep{eagle3} & 2.32 & 3.80 & 2.15 & 3.55 & 2.03 & 3.37 & 2.17 & 3.65 & 1.98 & 3.49 & 1.76 & 3.11 & 1.69 & 2.97 & 1.61 & 2.88 & 1.96 & 3.35 \\
  & DFlash~\citep{dflash} & 5.10 & 6.25 & 5.77 & 7.33 & 4.91 & 6.22 & 5.02 & 6.37 & 4.47 & 5.57 & 2.61 & 3.28 & 2.30 & 2.89 & 2.58 & 3.25 & 4.10 & 5.14 \\
  & DFlash + tree~\citep{ddtree} & 6.07 & 8.50 & 6.68 & 9.65 & 6.00 & 8.45 & 6.17 & 8.75 & 5.56 & 7.99 & 3.46 & 4.89 & 3.13 & 4.39 & 3.63 & 4.89 & 5.09 & 7.19 \\
  & TreeFlash~\citep{treeflash} & 6.53 & 9.36 & 7.48 & 10.61 & 6.61 & 9.34 & 6.70 & 9.46 & 6.11 & 8.78 & 3.73 & 5.28 & 3.37 & 4.74 & 3.76 & 5.33 & 5.54 & 7.86  \\
  & Domino~\citep{domino} & 6.90 & 9.34 & 6.47 & 8.67 & 4.90 & 6.64 & 5.45 & 7.09 & 4.61 & 6.21 & 2.96 & 3.96 & 2.74 & 3.66 & 2.80 & 3.74 & 4.60 & 6.16  \\
  & DARTree~\citep{dartree} & 8.70 & 12.45 & 8.21 & 11.60 & 6.81 & 9.67 & \underline{7.24} & \underline{10.20} & 6.44 & \underline{9.20} & 4.29 & \underline{6.01} & 3.97 & \underline{5.62} & 4.14 & 5.78 & 6.22 & 8.82  \\
  & FlashMap~\citep{flashmap} & 5.41 & 7.74 & 4.98 & 7.04 & 3.83 & 5.40 & 4.00 & 5.65 & 3.57 & 5.07 & 2.37 & 3.36 & 2.14 & 3.04 & 2.30 & 3.22 & 3.58 & 5.07  \\
\ours  & \method{} (ours), $K{=}16$ & 8.59 & 12.16 & 8.50 & 11.56 & \underline{7.08} & \underline{9.68} & 6.99 & 9.76 & 6.40 & 8.91 & \underline{4.34} & 5.93 & \underline{4.01} & 5.51 & \underline{4.46} & \underline{6.06} & 6.29 & 8.70  \\
\ours  & \method{} (ours), $K{=}24$ & \underline{9.58} & \underline{13.14} & \underline{8.97} & \underline{12.08} & 7.04 & \underline{9.68} & 7.18 & 9.93 & \underline{6.47} & 8.98 & 4.29 & 5.87 & 3.91 & 5.36 & 4.34 & 5.94 & \underline{6.47} & \underline{8.87} \\
\ours  \multirow{-10}{*}{Qwen3-8B} & \method{} (ours), 32-token drafter & \textbf{10.68} & \textbf{14.87} & \textbf{9.77} & \textbf{13.34} & \textbf{7.44} & \textbf{10.39} & \textbf{7.77} & \textbf{10.95} & \textbf{6.84} & \textbf{9.68} & \textbf{4.54} & \textbf{6.34} & \textbf{4.11} & \textbf{5.73} & \textbf{4.47} & \textbf{6.21} & \textbf{6.95} & \textbf{9.69} \\
\midrule
  & EAGLE-3~\citep{eagle3} & 2.40 & 3.85 & 2.16 & 3.55 & 2.06 & 3.35 & 2.12 & 3.47 & 2.08 & 3.45 & 1.98 & 3.29 & 1.91 & 3.21 & 1.93 & 3.23 & 2.08 & 3.42 \\
  & DFlash~\citep{dflash} & 5.22 & 6.11 & 5.73 & 7.27 & 5.06 & 6.38 & 5.06 & 6.39 & 4.42 & 5.53 & 2.58 & 3.23 & 2.25 & 2.85 & 2.64 & 3.29 & 4.12 & 5.13 \\
  & DFlash + tree~\citep{ddtree} & 6.36 & 8.42 & 6.74 & 9.63 & 6.16 & 8.65 & 6.19 & 8.77 & 5.48 & 7.79 & 3.52 & 4.91 & 3.03 & 4.29 & 3.55 & 4.98 & 5.13 & 7.18 \\
  & TreeFlash~\citep{treeflash} & 6.60 & 9.33 & 7.43 & 10.55 & 6.52 & 9.08 & 6.78 & 9.49 & 6.07 & 8.65 & 3.79 & 5.29 & 3.30 & 4.63 & 3.80 & 5.27 & 5.54 & 7.79 \\
  & Domino~\citep{domino} & 6.69 & 9.16 & 6.21 & 8.34 & 4.89 & 6.62 & 5.04 & 6.83 & 4.59 & 6.26 & 2.85 & 3.84 & 2.59 & 3.49 & 2.76 & 3.72 & 4.45 & 6.03 \\
  & DARTree~\citep{dartree} & \underline{8.51} & \underline{12.27} & 7.96 & 11.28 & 6.66 & 9.51 & \underline{6.82} & 9.66 & \underline{6.25} & \underline{8.97} & 4.20 & 5.95 & 3.80 & \underline{5.40} & 4.06 & 5.71 & 6.03 & 8.59 \\
  & FlashMap~\citep{flashmap} & 5.20 & 7.58 & 4.81 & 6.87 & 3.82 & 5.43 & 3.95 & 5.66 & 3.57 & 5.12 & 2.33 & 3.33 & 2.08 & 3.00 & 2.30 & 3.29 & 3.51 & 5.03 \\
\ours  & \method{} (ours), $K{=}16$ & 8.50 & 12.17 & \underline{8.05} & \underline{11.30} & \underline{6.91} & \underline{9.75} & \underline{6.82} & \underline{9.72} & 6.17 & 8.90 & \underline{4.34} & \textbf{6.14} & \underline{3.83} & \textbf{5.45} & \underline{4.41} & \textbf{6.18} & \underline{6.13} & \underline{8.70} \\
\ours  \multirow{-9}{*}{Qwen3-4B} & \method{} (ours), $K{=}24$ & \textbf{9.38} & \textbf{13.39} & \textbf{8.63} & \textbf{11.98} & \textbf{7.32} & \textbf{9.92} & \textbf{7.28} & \textbf{10.09} & \textbf{6.49} & \textbf{9.08} & \textbf{4.44} & \underline{6.08} & \textbf{3.94} & \underline{5.40} & \textbf{4.45} & \underline{6.12} & \textbf{6.49} & \textbf{9.01} \\
\bottomrule
\end{tabular}}\par\vspace{2pt}
\caption{\textbf{With no training, \method{} has the highest speed-up on both targets.} Speed-up over autoregressive decoding ($\times$, wall time) and tokens committed per target pass ($\tau$); temperature 0, first 80 prompts of each benchmark (AIME25 has 30), mean of three runs. Baselines run their released code, checkpoints and settings; TreeFlash~\citep{treeflash} and DARTree~\citep{dartree} add a trained correction head to a masked drafter. FlashMap~\citep{flashmap} is its released decoding; \method{} uses the same drafters with $K$-token blocks. The 32-token drafter is fine-tuned from the released one. Bold: best; underlined: second. Other settings: \cref{tab:gridfull,tab:gridT1,tab:gridspec}.}
\label{tab:main}
\end{table*}

\subsection{Verified State Writing}
\label{sec:tree}

A verification tree needs children conditioned on each branch, but one draft gives every branch the same children. We obtain them by writing selected prefixes into separate copies of the state and drafting their continuations before the tree is built. Let $W$ contain these prefixes and the empty prefix $\emptyset$, whose copy is the first draft. For a path $a_{1:j}$, let $w(a_{1:j})$ be its longest prefix in $W$. Its next-token distribution and its score are
\begin{equation}
\begin{aligned}
\hat p_W(v\mid a_{1:j})&=\hat q_{j+1}\big(v\mid w(a_{1:j}),x_0,c\big),\\
s_W(a_{1:j})&=\textstyle\prod_{i\le j}\hat p_W(a_i\mid a_{1:i-1}).
\end{aligned}
\label{eq:children}
\end{equation}
Each writing iteration selects the $B$ highest-scoring prefixes outside $W$ and drafts their continuations in one batched call,
\begin{equation}
W_r=W_{r-1}\cup\operatorname*{top\text{-}\mathit{B}}_{a\notin W_{r-1}}\,s_{W_{r-1}}(a),\qquad W_0=\{\emptyset\}.
\label{eq:rounds}
\end{equation}
After $R$ writing iterations, the tree holds the $N$ prefixes with the highest scores $s_{W_R}$, and a round costs $R{+}1$ drafter calls and one target pass. Verification is unchanged: the target verifies the tree in one pass with a tree attention mask and commits the deepest matching path and its next token.

\subsection{Learned State Writing}
\label{sec:learned}
Without a verifier, a wrong write stays in the output. Posterior Refinement on FMLM+ selects positions by confidence, which measures whether a token is right but not how much writing it helps the other positions (\cref{prop:mi}). We therefore train the write decision, the positions $S\sim\pi_\theta(\cdot\mid x)$ and the tokens $a_k\sim\hat q_k(\cdot\mid x)$ at them, with the task's reward. The policy $\pi_\theta$ scores position $k$ by the model's confidence logit $z_k=\log p_k-\log(1-p_k)$ (\cref{sec:analysis}), with no additional parameters. Before training, greedy selection is the confidence rule; training updates the model, like the position term of \citet{mapg} for masked models.

At every call the sampler's rule fixes the number $m$ of positions that are written (\cref{sec:analysis}). We sample them without replacement from the unwritten positions $U$ by a Plackett--Luce distribution over the scores,
\begin{equation}
\pi_\theta(k_1,\dots,k_m\mid x)=\prod_{r=1}^{m}\frac{\exp(z_{k_r})}{\sum_{k\in U\setminus\{k_1,\dots,k_{r-1}\}}\exp(z_k)},
\label{eq:pl}
\end{equation}
and the token at each from the draft, $a_k\sim\hat q_k(\cdot\mid x)$; the last call writes every remaining position. The noise does not depend on the policy, so the probability of a trajectory $\omega$, the sequence of writes that fills one answer, is exact: with $S_i$ the ordered positions written from the state $x^{(i)}$ of call $i$, $p_\theta(\omega)=\prod_{i}\pi_\theta(S_i\mid x^{(i)})\prod_{k\in S_i}\hat q_k(a_k\mid x^{(i)})$.
A written state holds only tokens and fresh noise, so no gradient passes between calls and training stores one call at a time.

We train with the score-function gradient of a binary reward (the answer is right), $\nabla_\theta J=\mathbb{E}[\hat A(\omega)\nabla_\theta\log p_\theta(\omega)]$, with the advantage $\hat A$ normalized within the eight trajectories of each problem in place of a critic. Training uses 4 calls (16 on GSM8K), and the same weights are evaluated at every number of calls. At test time we choose positions greedily and write the most probable tokens. A sampler that carries only a continuous state has no such action: its randomness is the noise of the denoising chain, and score-function training on that noise gains the least~\citep{cfrl}.
\renewcommand{\arraystretch}{0.9}

\section{Experiments}
\label{sec:exp}

We evaluate the effect of \method{} on verification and generation (\cref{sec:main}), compare it with additional calls that write no tokens (\cref{sec:soft}), examine whether the models condition on written tokens (\cref{sec:masked}), and ablate the choice of the written tokens (\cref{sec:ablation}).

\vspace{-3pt}
\paragraph{Decoding setup.}
The targets are Qwen3-8B and Qwen3-4B, and the drafters are the released FlashMap checkpoints~\citep{flashmap} with 16-token blocks, used without training. The main comparison (\cref{tab:main}) covers eight benchmarks: GSM8K~\citep{cobbe2021gsm8k}, MATH-500~\citep{hendrycks2021math,lightman2023verify} and AIME25 for math, HumanEval~\citep{chen2021humaneval} and MBPP~\citep{austin2021mbpp} for code, and MT-Bench~\citep{zheng2023mtbench}, Alpaca~\citep{taori2023alpaca} and SWE-bench Lite~\citep{jimenez2024swebench} for chat and long prompts, with the first 80 prompts of each~\citep{li2024eagle} and at most 512 new tokens. We report the speed-up over autoregressive decoding of the target for a single request on one H100 in half precision, as is standard~\citep{li2024eagle,dflash,flashmap}, and the accepted length $\tau$. Baselines run their released configurations, and the speed-up is measured on wall-clock time, so it includes the cost of each method's tree. Our trees have $N{=}128$ nodes, \method{} writes $B{=}32$ prefixes in one writing iteration ($R{=}1$), and the one-draft tree is the tree over one draft, without a write.

\vspace{-3pt}
\paragraph{Generation setup.}
We keep the tasks and the evaluation of FMLM+~\citep{postrefine}: its released checkpoints for Sudoku and for TinyGSM, in which the model writes a program whose output is checked on GSM8K, and a model for Countdown trained with the released code for 300{,}000 steps at batch size 1{,}024. Rewards come from each checkpoint's own training set, the reported models are the last checkpoints (\cref{fig:curves}), and trained results average five seeds. Please refer to \cref{app:learned} for the training details.

\vspace{-3pt}
\subsection{Main Results}
\label{sec:main}

\vspace{-3pt}
\paragraph{Verified writing.}
With no training, \method{} has the highest speed-up on both targets (\cref{tab:main}): on Qwen3-8B it is 6.5 times as fast as the target alone with 24-token blocks of the released drafter, against 3.6 for the same drafter with its released decoding. A drafter fine-tuned to 32-token blocks is the fastest on every benchmark, at 7.0 times, and 7.3 times on the full test sets (\cref{tab:fullsets}), where the order is the same.

The gain comes from longer acceptance. With the released 16-token drafters, the target accepts 22 to 24\% more tokens per pass than with the one-draft tree (\cref{tab:ablmain}). The gain holds on the full test sets at three temperatures, where it is 18 to 26\% with the released drafters (\cref{tab:mainfull}), under sampling on the eight benchmarks (\cref{tab:gridT1}), and on Spec-Bench (\cref{tab:gridspec}). The gain grows with the block length, because the one-draft tree drafts the late positions of a long block without the tokens before them: with 24-token blocks the released drafters, still untrained, gain 23 to 36\% (\cref{tab:k24}). The second call adds less than 0.1\,GB of memory (\cref{app:results}). The output is unchanged (\cref{app:verifier}). In 32-bit arithmetic, the decoded text equals the target's greedy decoding on 1{,}481 of 1{,}483 prompts; on the other two it equals the text of the one-draft tree, which differs from greedy decoding at a numerical tie in the target.

\begin{figure}[t]
\vspace{-4mm}\centering
\begin{tikzpicture}
\begin{groupplot}[group style={group size=3 by 1,horizontal sep=7mm},width=3.42cm,height=3.3cm,
  xmode=log,log basis x=2,xtick={4,8,16,32},xticklabels={4,8,16,32},
  tick label style={font=\scriptsize},title style={font=\scriptsize,yshift=-1.5mm},label style={font=\scriptsize},
  grid=major,grid style={gray!20},every axis plot/.append style={thick,mark size=1.3pt},
  legend style={font=\tiny,draw=none}]
\nextgroupplot[title={Sudoku hard},ylabel={accuracy (\%)},ymin=45,ymax=100,xmin=3.4,xmax=19]
\addplot[ns,mark=square*,error bars/.cd,y dir=both,y explicit] coordinates {(4,71.3) +- (0,0.8) (8,79.4) +- (0,0.4) (16,80.6) +- (0,0.7)};
\addplot[sf,mark=triangle*,error bars/.cd,y dir=both,y explicit] coordinates {(4,53.6) +- (0,0.8) (8,78.9) +- (0,1.0) (16,87.4) +- (0,0.2)};
\addplot[wr,very thick,mark=*,error bars/.cd,y dir=both,y explicit] coordinates {(4,82.2) +- (0,0.4) (8,90.1) +- (0,0.7) (16,92.6) +- (0,0.7)};
\node[anchor=south west,font=\tiny,text=wr,inner sep=1pt] at (axis cs:3.6,93.5) {after training};
\node[anchor=north east,font=\tiny,text=ns!70!black,inner sep=1pt] at (axis cs:18.5,77.5) {released rule};
\node[anchor=west,font=\tiny,text=sf,inner sep=1pt] at (axis cs:5.3,55) {budget rule};
\nextgroupplot[title={Countdown},xlabel={calls},xlabel shift=-1.2mm,ymin=40,ymax=70,xmin=3.4,xmax=19]
\addplot[ns,mark=square*,error bars/.cd,y dir=both,y explicit] coordinates {(4,51.7) +- (0,1.4) (8,56.2) +- (0,1.0) (16,58.3) +- (0,0.7)};
\addplot[sf,mark=triangle*,error bars/.cd,y dir=both,y explicit] coordinates {(4,46.4) +- (0,0.9) (8,51.8) +- (0,0.5) (16,55.4) +- (0,0.5)};
\addplot[wr,very thick,mark=*,error bars/.cd,y dir=both,y explicit] coordinates {(4,59.5) +- (0,2.8) (8,62.0) +- (0,1.3) (16,63.8) +- (0,1.3)};
\nextgroupplot[title={GSM8K},ymin=12,ymax=45,xmin=6.8,xmax=38]
\addplot[ns,mark=square*,error bars/.cd,y dir=both,y explicit] coordinates {(8,16.0) +- (0,0.3) (16,25.9) +- (0,0.4) (32,30.7) +- (0,0.7)};
\addplot[wr,very thick,mark=*,error bars/.cd,y dir=both,y explicit] coordinates {(8,32.4) +- (0,2.6) (16,38.4) +- (0,4.1) (32,39.2) +- (0,4.2)};
\end{groupplot}
\end{tikzpicture}\vspace{-1.2mm}
\caption{\textbf{Training the write decision with the task's reward lifts few-step accuracy.} FMLM+ checkpoints with the released rule and the budget rule, and after training; test sets, mean and standard deviation over five training seeds (five noise draws for the untrained sampler), numbers in \cref{tab:rl}. On GSM8K the budget rule solves at most 14.1\% untrained, so the released rule is kept.}
\label{fig:rl}
\vspace{-2mm}\end{figure}
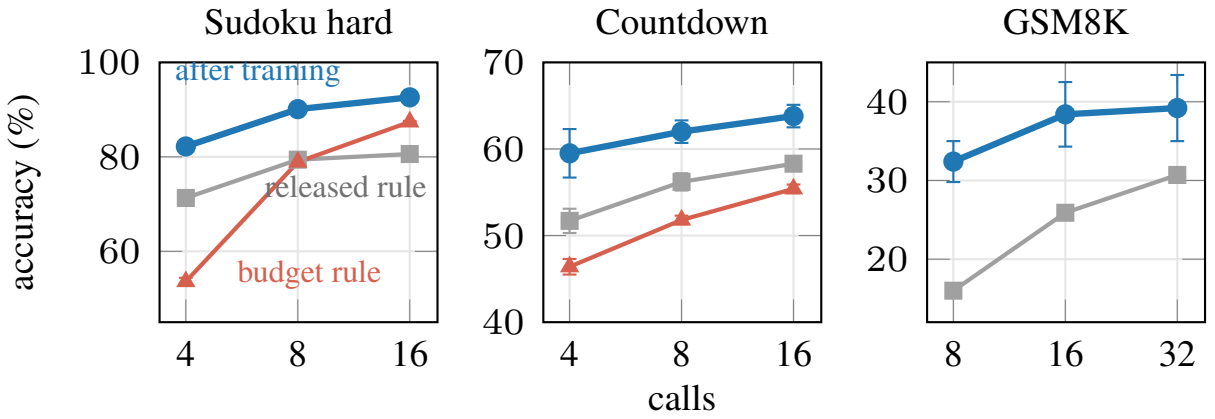

\begin{table}[t]
\centering\small
\setlength{\tabcolsep}{3pt}\renewcommand{\arraystretch}{1.35}
\resizebox{\linewidth}{!}{%
\begin{tabular}{@{}lccc@{}}
\toprule
Tokens per target pass & GSM8K & HumanEval & MT-Bench \\
\midrule
\ours \Method{}: 32 tree prefixes written, rest reset & \textbf{12.13} & \textbf{9.76} & \textbf{5.92} \\
\quad 8 prefixes & \underline{11.32} & \underline{9.15} & \underline{5.63} \\
\quad prefixes of the most probable chain only & 11.21 & 8.99 & 5.38 \\
\quad the drafter's own confident positions written & 10.24 & 8.07 & 4.94 \\
\quad rest keeps the soft prediction (no reset) & 9.43 & 7.19 & 4.33 \\
\quad each prefix given the children of another prefix & 8.38 & 6.66 & 4.07 \\
\quad no second call (one-draft tree) & 9.88 & 7.87 & 4.87 \\
\bottomrule
\end{tabular}}
\par\vspace{4pt}
\caption{\textbf{Both the write and the reset are needed, and the tree chooses the prefixes.} Each row changes one part of \method{}. Qwen3-8B, released drafter, 80 prompts, temperature 0, three seeds (standard deviation at most 0.13).}
\label{tab:ablmain}
\end{table}

\vspace{-3pt}
\paragraph{Learned writing.}
Training the write decision reduces the number of calls needed on all three tasks (\cref{fig:rl,tab:rlabl}). On hard Sudoku, four calls after training reach 82.2\%, above the 79.4\% of the released sampler with eight calls. On Countdown, eight calls after training reach 62.0\%, above the 58.3\% of the released sampler with sixteen. On GSM8K, eight calls after training reach 32.4\%, against 19.4\% for the sampler with a tuned threshold and 32.1\% for the released sampler with forty-eight calls. On the same test sets, the masked diffusion model reported by \citet{postrefine} reaches 30.2\% on hard Sudoku with 128 calls and 18.0\% on GSM8K with 1{,}024. Reference answers do not replace the reward. Supervised training on reference answers, at the states the sampler visits and with the same data and updates, reaches 68.2\% on Sudoku with four calls, matches the untrained sampler on Countdown, and falls to 0.8\% on GSM8K, where the answer is not unique.

\vspace{-3pt}
\subsection{Ablation of State Writing}
\label{sec:soft}

\vspace{-3pt}
\paragraph{Verified writing.}
Over the one-draft tree, writing raises the tokens per target pass on the eight benchmarks from 6.99 to 8.70 on Qwen3-8B and from 6.97 to 8.70 on Qwen3-4B, by 24 to 25\%. We test whether the gain of \method{} comes only from the additional drafter call. It does not: without the write, a second call does not help the tree. A second call that receives the soft prediction of the first and writes no token, as in the standard sampler, changes the accepted length by $-1.0$, $-5.4$ and $-4.2$\% on GSM8K, HumanEval and MT-Bench and lowers the decoding speed on GSM8K by 15\% (\cref{tab:jumps}), so refining the same draft is not enough. Using the second batched call for 32 noise draws without a write, merged into one tree, gives a quarter to a half of the gain of \method{} (\cref{tab:sens}), so further drafts do not replace conditioning on written prefixes. Finally, with the same prefixes written, we keep a share of the soft prediction at the other positions instead of resetting them to noise. The accepted length falls steadily with this share and, when all of it is kept, is below that of the one-draft tree (\cref{fig:dose}), so the gain requires both the write and the reset.

\begin{table*}[t]
\centering\small
\setlength{\tabcolsep}{6pt}
\resizebox{0.82\textwidth}{!}{%
\begin{tabular}{@{}lccc@{}}
\toprule
Accuracy (\%) & Sudoku hard, 4 / 8 / 16 calls & Countdown, 4 / 8 / 16 calls & GSM8K, 8 / 16 / 32 calls \\
\midrule
Posterior Refinement, released rule & 71.3{\scriptsize$\pm$0.8} / 79.4{\scriptsize$\pm$0.4} / 80.6{\scriptsize$\pm$0.7} & 51.7{\scriptsize$\pm$1.4} / 56.2{\scriptsize$\pm$1.0} / 58.3{\scriptsize$\pm$0.7} & 16.0{\scriptsize$\pm$0.3} / 25.9{\scriptsize$\pm$0.4} / 30.7{\scriptsize$\pm$0.7} \\
Posterior Refinement, budget rule & 53.6{\scriptsize$\pm$0.8} / 78.9{\scriptsize$\pm$1.0} / 87.4{\scriptsize$\pm$0.2} & 46.4{\scriptsize$\pm$0.9} / 51.8{\scriptsize$\pm$0.5} / 55.4{\scriptsize$\pm$0.5} & -- \\
Posterior Refinement, threshold tuned on held-out problems & 71.8{\scriptsize$\pm$0.8} / 85.1{\scriptsize$\pm$0.5} / 88.4{\scriptsize$\pm$0.7} & 52.7{\scriptsize$\pm$0.3} / 56.2{\scriptsize$\pm$1.0} / 58.3{\scriptsize$\pm$0.7} & 19.4{\scriptsize$\pm$0.7} / 25.9{\scriptsize$\pm$0.4} / 30.7{\scriptsize$\pm$0.7} \\
\midrule
\ours Reward on the writes (ours): both terms & \textbf{82.2}{\scriptsize$\pm$0.4} / \textbf{90.1}{\scriptsize$\pm$0.7} / \textbf{92.6}{\scriptsize$\pm$0.7} & \underline{59.5}{\scriptsize$\pm$2.8} / \underline{62.0}{\scriptsize$\pm$1.3} / \underline{63.8}{\scriptsize$\pm$1.3} & \textbf{32.4}{\scriptsize$\pm$2.6} / \underline{38.4}{\scriptsize$\pm$4.1} / \underline{39.2}{\scriptsize$\pm$4.2} \\
\ours \quad position term only (ours) & \underline{81.5}{\scriptsize$\pm$0.6} / \underline{90.0}{\scriptsize$\pm$0.5} / \underline{92.5}{\scriptsize$\pm$0.3} & \textbf{60.9}{\scriptsize$\pm$0.4} / \textbf{62.7}{\scriptsize$\pm$0.5} / \textbf{64.6}{\scriptsize$\pm$0.3} & \underline{28.4}{\scriptsize$\pm$2.5} / \textbf{38.8}{\scriptsize$\pm$2.4} / \textbf{42.9}{\scriptsize$\pm$5.3} \\
\ours \quad token term only (ours) & 68.6{\scriptsize$\pm$0.7} / 84.3{\scriptsize$\pm$1.0} / 88.1{\scriptsize$\pm$1.4} & 58.6{\scriptsize$\pm$0.6} / 59.6{\scriptsize$\pm$0.8} / 61.4{\scriptsize$\pm$0.4} & 25.1{\scriptsize$\pm$0.9} / 29.2{\scriptsize$\pm$2.1} / 29.1{\scriptsize$\pm$1.5} \\
\midrule
Reward on the endpoint: one-call trajectories & 66.1{\scriptsize$\pm$0.8} / 70.7{\scriptsize$\pm$1.1} / 72.5{\scriptsize$\pm$1.4} & 57.6{\scriptsize$\pm$0.5} / 57.9{\scriptsize$\pm$0.5} / 59.7{\scriptsize$\pm$0.5} & 23.1{\scriptsize$\pm$2.1} / 26.5{\scriptsize$\pm$1.2} / 26.9{\scriptsize$\pm$2.5} \\
Reward on the endpoint: tokens of the last call, same trajectories & 68.8{\scriptsize$\pm$0.6} / 84.6{\scriptsize$\pm$1.1} / 88.6{\scriptsize$\pm$0.7} & 58.8{\scriptsize$\pm$0.3} / 60.3{\scriptsize$\pm$0.3} / 60.8{\scriptsize$\pm$0.5} & 19.0{\scriptsize$\pm$1.4} / 29.3{\scriptsize$\pm$1.6} / 33.2{\scriptsize$\pm$1.5} \\
Supervised on reference answers at the visited states & 68.2{\scriptsize$\pm$1.9} / 86.8{\scriptsize$\pm$1.1} / 91.5{\scriptsize$\pm$0.5} & 50.4{\scriptsize$\pm$0.6} / 56.4{\scriptsize$\pm$0.4} / 58.6{\scriptsize$\pm$0.7} & 0.8{\scriptsize$\pm$0.2} / 1.6{\scriptsize$\pm$0.3} / 3.1{\scriptsize$\pm$0.4} \\
Positions scored by a separate head, model frozen & 69.9{\scriptsize$\pm$1.4} / 83.8{\scriptsize$\pm$1.2} / 88.1{\scriptsize$\pm$0.8} & 49.2{\scriptsize$\pm$1.7} / 54.7{\scriptsize$\pm$1.9} / 57.4{\scriptsize$\pm$2.4} & 17.4{\scriptsize$\pm$2.2} / 27.2{\scriptsize$\pm$1.3} / 32.5{\scriptsize$\pm$1.4} \\
Positions scored by a separate head, model trained & 72.7{\scriptsize$\pm$2.7} / 83.1{\scriptsize$\pm$3.1} / 85.9{\scriptsize$\pm$3.4} & 59.2{\scriptsize$\pm$1.7} / 61.3{\scriptsize$\pm$1.3} / 62.7{\scriptsize$\pm$1.0} & 24.9{\scriptsize$\pm$2.7} / 28.5{\scriptsize$\pm$3.7} / 29.2{\scriptsize$\pm$3.7} \\
\bottomrule
\end{tabular}}\par\vspace{1pt}
\caption{\textbf{The reward has to act on the writes, and the gain is in which positions are written.} Top: no training. Middle: the reward on the writes. A single-term row trains only the probability of the written positions, or only the probability of the tokens written there. Bottom: the same reward on the endpoint; supervised training on reference answers with the same data and updates; positions scored by a separate transformer, as for masked models~\citep{unmaskpolicy,sas}. Sudoku uses the budget rule, GSM8K the released rule; the supervised row and the other Countdown rows use the better rule per number of calls. Mean $\pm$ standard deviation over five seeds, or five noise draws without training, whose released rule gives the published 71.2\%~\citep{postrefine}.}
\label{tab:rlabl}
\vspace{-1mm}\end{table*}

\vspace{-3pt}
\paragraph{Learned writing.}
The reward has to act on the writes, not on the endpoint (\cref{tab:rlabl}). On Sudoku a reward on the endpoint gains no more than tuning the sampler does, and on Sudoku and GSM8K the same reward on the writes gains 9 to 16 points more at the smallest number of calls. Specifically, trained on the output of one call, the Sudoku model gets worse at eight and sixteen calls: the reward sharpens each position by itself, and the sampler then writes tokens that do not fit together. Trained on the sampler's own four-call trajectories, with the reward on the tokens of the last call only, it reaches only the level of the sampler with a tuned threshold. In contrast, with the reward on the writes, it reaches the highest accuracy. On Countdown, the order is the same: 63.8\% for the writes, 60.8\% for the tokens of the last call and 59.7\% for the one-call endpoint at sixteen calls.

\vspace{-3pt}
\subsection{Conditioning on Written Tokens}
\label{sec:masked}

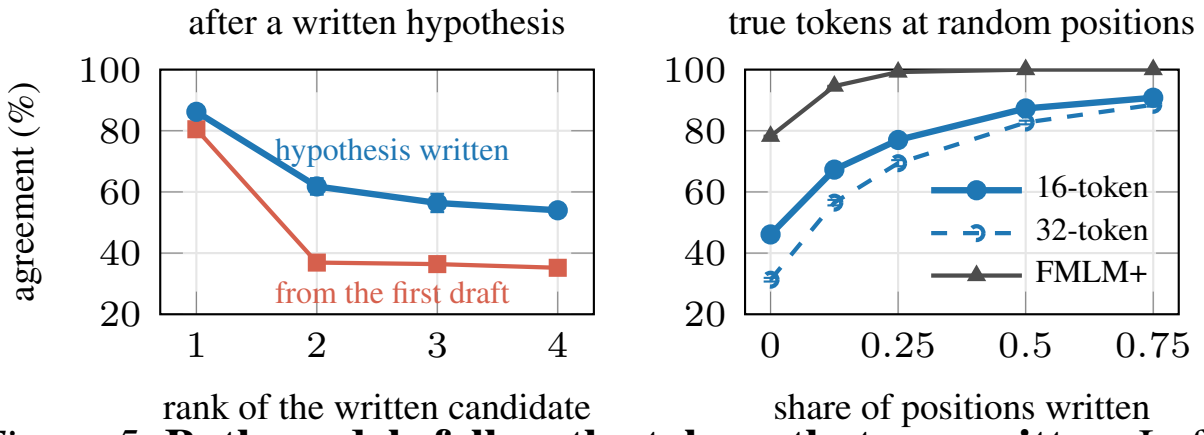
\begin{figure}[t]
\centering
\begin{tikzpicture}
\begin{groupplot}[group style={group size=2 by 1,horizontal sep=10mm},width=4.45cm,height=3.2cm,
  tick label style={font=\scriptsize},title style={font=\scriptsize,yshift=-1.5mm},label style={font=\scriptsize},
  grid=major,grid style={gray!20},every axis plot/.append style={thick,mark size=1.3pt},ymin=20,ymax=100]
\nextgroupplot[title={after a written hypothesis},xlabel={rank of the written candidate},ylabel={agreement (\%)},xtick={1,2,3,4},xmin=0.7,xmax=4.3]
\addplot[sf,mark=square*,error bars/.cd,y dir=both,y explicit] coordinates {(1,80.5) +- (0,0.3) (2,36.9) +- (0,1.3) (3,36.4) +- (0,1.0) (4,35.2) +- (0,0.8)};
\addplot[wr,very thick,mark=*,error bars/.cd,y dir=both,y explicit] coordinates {(1,86.2) +- (0,0.3) (2,61.8) +- (0,2.7) (3,56.4) +- (0,3.0) (4,54.0) +- (0,0.8)};
\node[anchor=south west,font=\tiny,text=wr,inner sep=1pt] at (axis cs:1.6,66) {hypothesis written};
\node[anchor=north west,font=\tiny,text=sf,inner sep=1pt] at (axis cs:1.6,33) {from the first draft};
\nextgroupplot[title={true tokens at random positions},xlabel={share of positions written},xtick={0,0.25,0.5,0.75},xmin=-0.05,xmax=0.8,
  legend pos=south east,legend style={font=\tiny,draw=none,fill=none,inner sep=1pt,row sep=-1.5pt,legend cell align=left}]
\addplot[wr,very thick,mark=*,error bars/.cd,y dir=both,y explicit] coordinates {(0,46.1) +- (0,0.3) (0.125,67.3) +- (0,0.3) (0.25,77.0) +- (0,1.3) (0.5,87.3) +- (0,0.1) (0.75,90.8) +- (0,0.9)};
\addlegendentry{16-token}
\addplot[wr,dashed,mark=o,error bars/.cd,y dir=both,y explicit] coordinates {(0,31.3) +- (0,0.6) (0.125,56.5) +- (0,0.9) (0.25,69.4) +- (0,1.0) (0.5,82.7) +- (0,0.6) (0.75,88.5) +- (0,0.6)};
\addlegendentry{32-token}
\addplot[black!70,mark=triangle*,error bars/.cd,y dir=both,y explicit] coordinates {(0,78.2) +- (0,0.2) (0.125,94.6) +- (0,0.1) (0.25,99.2) +- (0,0.1) (0.5,100.0) +- (0,0.0) (0.75,100.0) +- (0,0.0)};
\addlegendentry{FMLM+}
\end{groupplot}
\end{tikzpicture}\vspace{-2mm}
\caption{\textbf{Both models follow the tokens that are written.} Left: the drafter's $r$-th most probable token (rank $r$) is the hypothesis at the first position; the plot shows how often the drafter's prediction at the next position is the token that the target produces after it, read from the first draft or after the hypothesis is written. Right: true tokens are written at a random share of the positions; the plot shows how often the others agree with the text after one call. No training for written tokens; 480 blocks, 2{,}000 puzzles, three seeds.}
\label{fig:hyp}
\vspace{-0mm}\end{figure}

\vspace{-3pt}
\paragraph{Conditioning in trained networks.}
\Cref{prop:write} holds for the optimal denoiser, so we test whether the trained networks also condition on written tokens. We write the drafter's candidate of rank $r$, its $r$-th most probable token, at one position and check its prediction at the next position against the token that the target produces after this candidate (\cref{fig:hyp}, left). For the second candidate, the first draft is right 37\% of the time and the draft with the candidate written 62\%, so the written draft follows the candidate. The gain holds at later positions, with 32-token blocks and at arbitrary positions (\cref{tab:hyp,tab:reads}; examples in \cref{tab:examples}). For FMLM+ we write the true digits at a random share of the open cells of a Sudoku and measure the accuracy of one call on the other cells. Writing a quarter of the open cells raises it from 78.2\% to 99.2\% (\cref{fig:hyp}, right). Both networks thus show the conditioning of \cref{prop:write}.

\vspace{-3pt}
\paragraph{Conditioning across models.}
We then examine which models condition on written tokens without training. FlashMap does, because its input embeds the per-position likelihood (\cref{prop:write}): with this likelihood made uniform at the written positions, the conditioning disappears (\cref{app:results}). DFlash~\citep{dflash}, a masked drafter trained on fully masked blocks, does not: writing prefixes lowers its accepted length by up to 22\%, but fine-tuned on blocks with revealed tokens it accepts 7 to 17\% more than its own tree (\cref{tab:masked}). FMLM and a distilled ELF~\citep{elf} need the same training (\cref{tab:probe}), after which writing the cells where four drafts agree solves more hard Sudoku puzzles than ELF's sampler at any number of calls (\cref{fig:elf}). This conditioning depends on a model's input and training, and every model that has it gains from writing.

\vspace{-3pt}
\subsection{Ablation of the Written Tokens}
\label{sec:ablation}

\vspace{-3pt}
\paragraph{Verified writing.}
We test which tokens have to be written by changing only their choice (\cref{tab:ablmain}). Writing the drafter's most confident positions instead of tree prefixes gains almost nothing over the one-draft tree, so the written tokens have to follow the branches of the tree. The prefixes of the most probable chain alone give half of the gain, so the other half comes from the alternative branches. Eight prefixes give two thirds of it, and the gain holds for trees of 32 to 256 nodes (\cref{tab:sens}). When each prefix receives children drafted for another prefix of the same length, the tree accepts less than without a second call, so the gain comes from children conditioned on each branch's own prefix.

\vspace{-3pt}
\paragraph{Learned writing.}
The write decision chooses positions and tokens, and we test which carries the gain by training one term of the likelihood at a time (\cref{tab:rlabl}). The position term alone matches training both terms to within a point in eight of nine settings, whereas the token term alone stays 7 to 14 points below on Sudoku and GSM8K at the smallest number of calls. Likewise, the trained Sudoku model's positions with the released model's tokens keep 90\% of the gain, and the reverse combination keeps none (\cref{tab:swap}). The gain therefore lies in which positions are written. The decision also has to be trained inside the model: on Sudoku and GSM8K, a separate head that scores the positions stays 5 to 15 points below, whether or not the model is trained (see also \cref{tab:swap}).

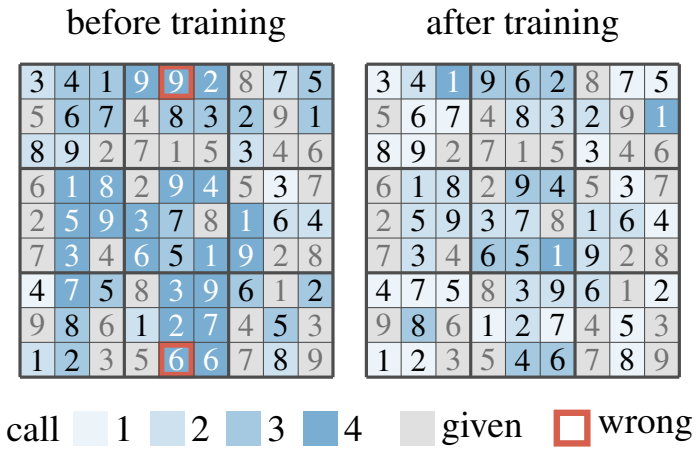
\begin{figure}[t]
\vspace{-2.5mm}\centering
\begin{tikzpicture}[x=2.3mm,y=2.3mm,font=\tiny]
\fill[wr!22] (0,0) rectangle ++(1,-1);
\node[text=black,inner sep=0pt] at (0.5,-0.5) {3};
\fill[wr!40] (1,0) rectangle ++(1,-1);
\node[text=black,inner sep=0pt] at (1.5,-0.5) {4};
\fill[wr!40] (2,0) rectangle ++(1,-1);
\node[text=black,inner sep=0pt] at (2.5,-0.5) {1};
\fill[wr!60] (3,0) rectangle ++(1,-1);
\node[text=white,inner sep=0pt] at (3.5,-0.5) {9};
\fill[wr!60] (4,0) rectangle ++(1,-1);
\node[text=white,inner sep=0pt] at (4.5,-0.5) {9};
\fill[wr!60] (5,0) rectangle ++(1,-1);
\node[text=white,inner sep=0pt] at (5.5,-0.5) {2};
\fill[black!12] (6,0) rectangle ++(1,-1);
\node[text=black!55,inner sep=0pt] at (6.5,-0.5) {8};
\fill[wr!22] (7,0) rectangle ++(1,-1);
\node[text=black,inner sep=0pt] at (7.5,-0.5) {7};
\fill[wr!40] (8,0) rectangle ++(1,-1);
\node[text=black,inner sep=0pt] at (8.5,-0.5) {5};
\fill[black!12] (0,-1) rectangle ++(1,-1);
\node[text=black!55,inner sep=0pt] at (0.5,-1.5) {5};
\fill[wr!40] (1,-1) rectangle ++(1,-1);
\node[text=black,inner sep=0pt] at (1.5,-1.5) {6};
\fill[wr!40] (2,-1) rectangle ++(1,-1);
\node[text=black,inner sep=0pt] at (2.5,-1.5) {7};
\fill[black!12] (3,-1) rectangle ++(1,-1);
\node[text=black!55,inner sep=0pt] at (3.5,-1.5) {4};
\fill[wr!40] (4,-1) rectangle ++(1,-1);
\node[text=black,inner sep=0pt] at (4.5,-1.5) {8};
\fill[wr!40] (5,-1) rectangle ++(1,-1);
\node[text=black,inner sep=0pt] at (5.5,-1.5) {3};
\fill[wr!40] (6,-1) rectangle ++(1,-1);
\node[text=black,inner sep=0pt] at (6.5,-1.5) {2};
\fill[black!12] (7,-1) rectangle ++(1,-1);
\node[text=black!55,inner sep=0pt] at (7.5,-1.5) {9};
\fill[wr!40] (8,-1) rectangle ++(1,-1);
\node[text=black,inner sep=0pt] at (8.5,-1.5) {1};
\fill[wr!22] (0,-2) rectangle ++(1,-1);
\node[text=black,inner sep=0pt] at (0.5,-2.5) {8};
\fill[wr!22] (1,-2) rectangle ++(1,-1);
\node[text=black,inner sep=0pt] at (1.5,-2.5) {9};
\fill[black!12] (2,-2) rectangle ++(1,-1);
\node[text=black!55,inner sep=0pt] at (2.5,-2.5) {2};
\fill[black!12] (3,-2) rectangle ++(1,-1);
\node[text=black!55,inner sep=0pt] at (3.5,-2.5) {7};
\fill[black!12] (4,-2) rectangle ++(1,-1);
\node[text=black!55,inner sep=0pt] at (4.5,-2.5) {1};
\fill[black!12] (5,-2) rectangle ++(1,-1);
\node[text=black!55,inner sep=0pt] at (5.5,-2.5) {5};
\fill[wr!22] (6,-2) rectangle ++(1,-1);
\node[text=black,inner sep=0pt] at (6.5,-2.5) {3};
\fill[black!12] (7,-2) rectangle ++(1,-1);
\node[text=black!55,inner sep=0pt] at (7.5,-2.5) {4};
\fill[black!12] (8,-2) rectangle ++(1,-1);
\node[text=black!55,inner sep=0pt] at (8.5,-2.5) {6};
\fill[black!12] (0,-3) rectangle ++(1,-1);
\node[text=black!55,inner sep=0pt] at (0.5,-3.5) {6};
\fill[wr!60] (1,-3) rectangle ++(1,-1);
\node[text=white,inner sep=0pt] at (1.5,-3.5) {1};
\fill[wr!60] (2,-3) rectangle ++(1,-1);
\node[text=white,inner sep=0pt] at (2.5,-3.5) {8};
\fill[black!12] (3,-3) rectangle ++(1,-1);
\node[text=black!55,inner sep=0pt] at (3.5,-3.5) {2};
\fill[wr!60] (4,-3) rectangle ++(1,-1);
\node[text=white,inner sep=0pt] at (4.5,-3.5) {9};
\fill[wr!60] (5,-3) rectangle ++(1,-1);
\node[text=white,inner sep=0pt] at (5.5,-3.5) {4};
\fill[black!12] (6,-3) rectangle ++(1,-1);
\node[text=black!55,inner sep=0pt] at (6.5,-3.5) {5};
\fill[wr!8] (7,-3) rectangle ++(1,-1);
\node[text=black,inner sep=0pt] at (7.5,-3.5) {3};
\fill[black!12] (8,-3) rectangle ++(1,-1);
\node[text=black!55,inner sep=0pt] at (8.5,-3.5) {7};
\fill[black!12] (0,-4) rectangle ++(1,-1);
\node[text=black!55,inner sep=0pt] at (0.5,-4.5) {2};
\fill[wr!60] (1,-4) rectangle ++(1,-1);
\node[text=white,inner sep=0pt] at (1.5,-4.5) {5};
\fill[wr!60] (2,-4) rectangle ++(1,-1);
\node[text=white,inner sep=0pt] at (2.5,-4.5) {9};
\fill[wr!60] (3,-4) rectangle ++(1,-1);
\node[text=white,inner sep=0pt] at (3.5,-4.5) {3};
\fill[wr!40] (4,-4) rectangle ++(1,-1);
\node[text=black,inner sep=0pt] at (4.5,-4.5) {7};
\fill[black!12] (5,-4) rectangle ++(1,-1);
\node[text=black!55,inner sep=0pt] at (5.5,-4.5) {8};
\fill[wr!60] (6,-4) rectangle ++(1,-1);
\node[text=white,inner sep=0pt] at (6.5,-4.5) {1};
\fill[wr!22] (7,-4) rectangle ++(1,-1);
\node[text=black,inner sep=0pt] at (7.5,-4.5) {6};
\fill[wr!22] (8,-4) rectangle ++(1,-1);
\node[text=black,inner sep=0pt] at (8.5,-4.5) {4};
\fill[black!12] (0,-5) rectangle ++(1,-1);
\node[text=black!55,inner sep=0pt] at (0.5,-5.5) {7};
\fill[wr!60] (1,-5) rectangle ++(1,-1);
\node[text=white,inner sep=0pt] at (1.5,-5.5) {3};
\fill[black!12] (2,-5) rectangle ++(1,-1);
\node[text=black!55,inner sep=0pt] at (2.5,-5.5) {4};
\fill[wr!60] (3,-5) rectangle ++(1,-1);
\node[text=white,inner sep=0pt] at (3.5,-5.5) {6};
\fill[wr!40] (4,-5) rectangle ++(1,-1);
\node[text=black,inner sep=0pt] at (4.5,-5.5) {5};
\fill[wr!60] (5,-5) rectangle ++(1,-1);
\node[text=white,inner sep=0pt] at (5.5,-5.5) {1};
\fill[wr!60] (6,-5) rectangle ++(1,-1);
\node[text=white,inner sep=0pt] at (6.5,-5.5) {9};
\fill[black!12] (7,-5) rectangle ++(1,-1);
\node[text=black!55,inner sep=0pt] at (7.5,-5.5) {2};
\fill[black!12] (8,-5) rectangle ++(1,-1);
\node[text=black!55,inner sep=0pt] at (8.5,-5.5) {8};
\fill[wr!8] (0,-6) rectangle ++(1,-1);
\node[text=black,inner sep=0pt] at (0.5,-6.5) {4};
\fill[wr!60] (1,-6) rectangle ++(1,-1);
\node[text=white,inner sep=0pt] at (1.5,-6.5) {7};
\fill[wr!40] (2,-6) rectangle ++(1,-1);
\node[text=black,inner sep=0pt] at (2.5,-6.5) {5};
\fill[black!12] (3,-6) rectangle ++(1,-1);
\node[text=black!55,inner sep=0pt] at (3.5,-6.5) {8};
\fill[wr!60] (4,-6) rectangle ++(1,-1);
\node[text=white,inner sep=0pt] at (4.5,-6.5) {3};
\fill[wr!60] (5,-6) rectangle ++(1,-1);
\node[text=white,inner sep=0pt] at (5.5,-6.5) {9};
\fill[wr!40] (6,-6) rectangle ++(1,-1);
\node[text=black,inner sep=0pt] at (6.5,-6.5) {6};
\fill[black!12] (7,-6) rectangle ++(1,-1);
\node[text=black!55,inner sep=0pt] at (7.5,-6.5) {1};
\fill[wr!40] (8,-6) rectangle ++(1,-1);
\node[text=black,inner sep=0pt] at (8.5,-6.5) {2};
\fill[black!12] (0,-7) rectangle ++(1,-1);
\node[text=black!55,inner sep=0pt] at (0.5,-7.5) {9};
\fill[wr!40] (1,-7) rectangle ++(1,-1);
\node[text=black,inner sep=0pt] at (1.5,-7.5) {8};
\fill[black!12] (2,-7) rectangle ++(1,-1);
\node[text=black!55,inner sep=0pt] at (2.5,-7.5) {6};
\fill[wr!22] (3,-7) rectangle ++(1,-1);
\node[text=black,inner sep=0pt] at (3.5,-7.5) {1};
\fill[wr!60] (4,-7) rectangle ++(1,-1);
\node[text=white,inner sep=0pt] at (4.5,-7.5) {2};
\fill[wr!60] (5,-7) rectangle ++(1,-1);
\node[text=white,inner sep=0pt] at (5.5,-7.5) {7};
\fill[black!12] (6,-7) rectangle ++(1,-1);
\node[text=black!55,inner sep=0pt] at (6.5,-7.5) {4};
\fill[wr!40] (7,-7) rectangle ++(1,-1);
\node[text=black,inner sep=0pt] at (7.5,-7.5) {5};
\fill[black!12] (8,-7) rectangle ++(1,-1);
\node[text=black!55,inner sep=0pt] at (8.5,-7.5) {3};
\fill[wr!22] (0,-8) rectangle ++(1,-1);
\node[text=black,inner sep=0pt] at (0.5,-8.5) {1};
\fill[wr!40] (1,-8) rectangle ++(1,-1);
\node[text=black,inner sep=0pt] at (1.5,-8.5) {2};
\fill[black!12] (2,-8) rectangle ++(1,-1);
\node[text=black!55,inner sep=0pt] at (2.5,-8.5) {3};
\fill[black!12] (3,-8) rectangle ++(1,-1);
\node[text=black!55,inner sep=0pt] at (3.5,-8.5) {5};
\fill[wr!60] (4,-8) rectangle ++(1,-1);
\node[text=white,inner sep=0pt] at (4.5,-8.5) {6};
\fill[wr!60] (5,-8) rectangle ++(1,-1);
\node[text=white,inner sep=0pt] at (5.5,-8.5) {6};
\fill[black!12] (6,-8) rectangle ++(1,-1);
\node[text=black!55,inner sep=0pt] at (6.5,-8.5) {7};
\fill[wr!22] (7,-8) rectangle ++(1,-1);
\node[text=black,inner sep=0pt] at (7.5,-8.5) {8};
\fill[black!12] (8,-8) rectangle ++(1,-1);
\node[text=black!55,inner sep=0pt] at (8.5,-8.5) {9};
\draw[sf,very thick] (4.06,-0.06) rectangle ++(0.88,-0.88);
\draw[sf,very thick] (4.06,-8.06) rectangle ++(0.88,-0.88);
\draw[semithick,black!70] (0,0)--(0,-9); \draw[semithick,black!70] (0,0)--(9,0);
\draw[very thin,black!70] (1,0)--(1,-9); \draw[very thin,black!70] (0,-1)--(9,-1);
\draw[very thin,black!70] (2,0)--(2,-9); \draw[very thin,black!70] (0,-2)--(9,-2);
\draw[semithick,black!70] (3,0)--(3,-9); \draw[semithick,black!70] (0,-3)--(9,-3);
\draw[very thin,black!70] (4,0)--(4,-9); \draw[very thin,black!70] (0,-4)--(9,-4);
\draw[very thin,black!70] (5,0)--(5,-9); \draw[very thin,black!70] (0,-5)--(9,-5);
\draw[semithick,black!70] (6,0)--(6,-9); \draw[semithick,black!70] (0,-6)--(9,-6);
\draw[very thin,black!70] (7,0)--(7,-9); \draw[very thin,black!70] (0,-7)--(9,-7);
\draw[very thin,black!70] (8,0)--(8,-9); \draw[very thin,black!70] (0,-8)--(9,-8);
\draw[semithick,black!70] (9,0)--(9,-9); \draw[semithick,black!70] (0,-9)--(9,-9);
\node[anchor=south,font=\scriptsize] at (4.5,0.1) {before training};
\end{tikzpicture}\hspace{2mm}\begin{tikzpicture}[x=2.3mm,y=2.3mm,font=\tiny]
\fill[wr!8] (0,0) rectangle ++(1,-1);
\node[text=black,inner sep=0pt] at (0.5,-0.5) {3};
\fill[wr!22] (1,0) rectangle ++(1,-1);
\node[text=black,inner sep=0pt] at (1.5,-0.5) {4};
\fill[wr!60] (2,0) rectangle ++(1,-1);
\node[text=white,inner sep=0pt] at (2.5,-0.5) {1};
\fill[wr!40] (3,0) rectangle ++(1,-1);
\node[text=black,inner sep=0pt] at (3.5,-0.5) {9};
\fill[wr!40] (4,0) rectangle ++(1,-1);
\node[text=black,inner sep=0pt] at (4.5,-0.5) {6};
\fill[wr!40] (5,0) rectangle ++(1,-1);
\node[text=black,inner sep=0pt] at (5.5,-0.5) {2};
\fill[black!12] (6,0) rectangle ++(1,-1);
\node[text=black!55,inner sep=0pt] at (6.5,-0.5) {8};
\fill[wr!8] (7,0) rectangle ++(1,-1);
\node[text=black,inner sep=0pt] at (7.5,-0.5) {7};
\fill[wr!8] (8,0) rectangle ++(1,-1);
\node[text=black,inner sep=0pt] at (8.5,-0.5) {5};
\fill[black!12] (0,-1) rectangle ++(1,-1);
\node[text=black!55,inner sep=0pt] at (0.5,-1.5) {5};
\fill[wr!8] (1,-1) rectangle ++(1,-1);
\node[text=black,inner sep=0pt] at (1.5,-1.5) {6};
\fill[wr!8] (2,-1) rectangle ++(1,-1);
\node[text=black,inner sep=0pt] at (2.5,-1.5) {7};
\fill[black!12] (3,-1) rectangle ++(1,-1);
\node[text=black!55,inner sep=0pt] at (3.5,-1.5) {4};
\fill[wr!22] (4,-1) rectangle ++(1,-1);
\node[text=black,inner sep=0pt] at (4.5,-1.5) {8};
\fill[wr!22] (5,-1) rectangle ++(1,-1);
\node[text=black,inner sep=0pt] at (5.5,-1.5) {3};
\fill[wr!22] (6,-1) rectangle ++(1,-1);
\node[text=black,inner sep=0pt] at (6.5,-1.5) {2};
\fill[black!12] (7,-1) rectangle ++(1,-1);
\node[text=black!55,inner sep=0pt] at (7.5,-1.5) {9};
\fill[wr!60] (8,-1) rectangle ++(1,-1);
\node[text=white,inner sep=0pt] at (8.5,-1.5) {1};
\fill[wr!8] (0,-2) rectangle ++(1,-1);
\node[text=black,inner sep=0pt] at (0.5,-2.5) {8};
\fill[wr!8] (1,-2) rectangle ++(1,-1);
\node[text=black,inner sep=0pt] at (1.5,-2.5) {9};
\fill[black!12] (2,-2) rectangle ++(1,-1);
\node[text=black!55,inner sep=0pt] at (2.5,-2.5) {2};
\fill[black!12] (3,-2) rectangle ++(1,-1);
\node[text=black!55,inner sep=0pt] at (3.5,-2.5) {7};
\fill[black!12] (4,-2) rectangle ++(1,-1);
\node[text=black!55,inner sep=0pt] at (4.5,-2.5) {1};
\fill[black!12] (5,-2) rectangle ++(1,-1);
\node[text=black!55,inner sep=0pt] at (5.5,-2.5) {5};
\fill[wr!8] (6,-2) rectangle ++(1,-1);
\node[text=black,inner sep=0pt] at (6.5,-2.5) {3};
\fill[black!12] (7,-2) rectangle ++(1,-1);
\node[text=black!55,inner sep=0pt] at (7.5,-2.5) {4};
\fill[black!12] (8,-2) rectangle ++(1,-1);
\node[text=black!55,inner sep=0pt] at (8.5,-2.5) {6};
\fill[black!12] (0,-3) rectangle ++(1,-1);
\node[text=black!55,inner sep=0pt] at (0.5,-3.5) {6};
\fill[wr!22] (1,-3) rectangle ++(1,-1);
\node[text=black,inner sep=0pt] at (1.5,-3.5) {1};
\fill[wr!22] (2,-3) rectangle ++(1,-1);
\node[text=black,inner sep=0pt] at (2.5,-3.5) {8};
\fill[black!12] (3,-3) rectangle ++(1,-1);
\node[text=black!55,inner sep=0pt] at (3.5,-3.5) {2};
\fill[wr!40] (4,-3) rectangle ++(1,-1);
\node[text=black,inner sep=0pt] at (4.5,-3.5) {9};
\fill[wr!40] (5,-3) rectangle ++(1,-1);
\node[text=black,inner sep=0pt] at (5.5,-3.5) {4};
\fill[black!12] (6,-3) rectangle ++(1,-1);
\node[text=black!55,inner sep=0pt] at (6.5,-3.5) {5};
\fill[wr!8] (7,-3) rectangle ++(1,-1);
\node[text=black,inner sep=0pt] at (7.5,-3.5) {3};
\fill[black!12] (8,-3) rectangle ++(1,-1);
\node[text=black!55,inner sep=0pt] at (8.5,-3.5) {7};
\fill[black!12] (0,-4) rectangle ++(1,-1);
\node[text=black!55,inner sep=0pt] at (0.5,-4.5) {2};
\fill[wr!22] (1,-4) rectangle ++(1,-1);
\node[text=black,inner sep=0pt] at (1.5,-4.5) {5};
\fill[wr!22] (2,-4) rectangle ++(1,-1);
\node[text=black,inner sep=0pt] at (2.5,-4.5) {9};
\fill[wr!22] (3,-4) rectangle ++(1,-1);
\node[text=black,inner sep=0pt] at (3.5,-4.5) {3};
\fill[wr!22] (4,-4) rectangle ++(1,-1);
\node[text=black,inner sep=0pt] at (4.5,-4.5) {7};
\fill[black!12] (5,-4) rectangle ++(1,-1);
\node[text=black!55,inner sep=0pt] at (5.5,-4.5) {8};
\fill[wr!22] (6,-4) rectangle ++(1,-1);
\node[text=black,inner sep=0pt] at (6.5,-4.5) {1};
\fill[wr!22] (7,-4) rectangle ++(1,-1);
\node[text=black,inner sep=0pt] at (7.5,-4.5) {6};
\fill[wr!8] (8,-4) rectangle ++(1,-1);
\node[text=black,inner sep=0pt] at (8.5,-4.5) {4};
\fill[black!12] (0,-5) rectangle ++(1,-1);
\node[text=black!55,inner sep=0pt] at (0.5,-5.5) {7};
\fill[wr!22] (1,-5) rectangle ++(1,-1);
\node[text=black,inner sep=0pt] at (1.5,-5.5) {3};
\fill[black!12] (2,-5) rectangle ++(1,-1);
\node[text=black!55,inner sep=0pt] at (2.5,-5.5) {4};
\fill[wr!40] (3,-5) rectangle ++(1,-1);
\node[text=black,inner sep=0pt] at (3.5,-5.5) {6};
\fill[wr!40] (4,-5) rectangle ++(1,-1);
\node[text=black,inner sep=0pt] at (4.5,-5.5) {5};
\fill[wr!60] (5,-5) rectangle ++(1,-1);
\node[text=white,inner sep=0pt] at (5.5,-5.5) {1};
\fill[wr!22] (6,-5) rectangle ++(1,-1);
\node[text=black,inner sep=0pt] at (6.5,-5.5) {9};
\fill[black!12] (7,-5) rectangle ++(1,-1);
\node[text=black!55,inner sep=0pt] at (7.5,-5.5) {2};
\fill[black!12] (8,-5) rectangle ++(1,-1);
\node[text=black!55,inner sep=0pt] at (8.5,-5.5) {8};
\fill[wr!8] (0,-6) rectangle ++(1,-1);
\node[text=black,inner sep=0pt] at (0.5,-6.5) {4};
\fill[wr!8] (1,-6) rectangle ++(1,-1);
\node[text=black,inner sep=0pt] at (1.5,-6.5) {7};
\fill[wr!8] (2,-6) rectangle ++(1,-1);
\node[text=black,inner sep=0pt] at (2.5,-6.5) {5};
\fill[black!12] (3,-6) rectangle ++(1,-1);
\node[text=black!55,inner sep=0pt] at (3.5,-6.5) {8};
\fill[wr!22] (4,-6) rectangle ++(1,-1);
\node[text=black,inner sep=0pt] at (4.5,-6.5) {3};
\fill[wr!22] (5,-6) rectangle ++(1,-1);
\node[text=black,inner sep=0pt] at (5.5,-6.5) {9};
\fill[wr!22] (6,-6) rectangle ++(1,-1);
\node[text=black,inner sep=0pt] at (6.5,-6.5) {6};
\fill[black!12] (7,-6) rectangle ++(1,-1);
\node[text=black!55,inner sep=0pt] at (7.5,-6.5) {1};
\fill[wr!8] (8,-6) rectangle ++(1,-1);
\node[text=black,inner sep=0pt] at (8.5,-6.5) {2};
\fill[black!12] (0,-7) rectangle ++(1,-1);
\node[text=black!55,inner sep=0pt] at (0.5,-7.5) {9};
\fill[wr!40] (1,-7) rectangle ++(1,-1);
\node[text=black,inner sep=0pt] at (1.5,-7.5) {8};
\fill[black!12] (2,-7) rectangle ++(1,-1);
\node[text=black!55,inner sep=0pt] at (2.5,-7.5) {6};
\fill[wr!8] (3,-7) rectangle ++(1,-1);
\node[text=black,inner sep=0pt] at (3.5,-7.5) {1};
\fill[wr!22] (4,-7) rectangle ++(1,-1);
\node[text=black,inner sep=0pt] at (4.5,-7.5) {2};
\fill[wr!8] (5,-7) rectangle ++(1,-1);
\node[text=black,inner sep=0pt] at (5.5,-7.5) {7};
\fill[black!12] (6,-7) rectangle ++(1,-1);
\node[text=black!55,inner sep=0pt] at (6.5,-7.5) {4};
\fill[wr!8] (7,-7) rectangle ++(1,-1);
\node[text=black,inner sep=0pt] at (7.5,-7.5) {5};
\fill[black!12] (8,-7) rectangle ++(1,-1);
\node[text=black!55,inner sep=0pt] at (8.5,-7.5) {3};
\fill[wr!8] (0,-8) rectangle ++(1,-1);
\node[text=black,inner sep=0pt] at (0.5,-8.5) {1};
\fill[wr!8] (1,-8) rectangle ++(1,-1);
\node[text=black,inner sep=0pt] at (1.5,-8.5) {2};
\fill[black!12] (2,-8) rectangle ++(1,-1);
\node[text=black!55,inner sep=0pt] at (2.5,-8.5) {3};
\fill[black!12] (3,-8) rectangle ++(1,-1);
\node[text=black!55,inner sep=0pt] at (3.5,-8.5) {5};
\fill[wr!40] (4,-8) rectangle ++(1,-1);
\node[text=black,inner sep=0pt] at (4.5,-8.5) {4};
\fill[wr!40] (5,-8) rectangle ++(1,-1);
\node[text=black,inner sep=0pt] at (5.5,-8.5) {6};
\fill[black!12] (6,-8) rectangle ++(1,-1);
\node[text=black!55,inner sep=0pt] at (6.5,-8.5) {7};
\fill[wr!8] (7,-8) rectangle ++(1,-1);
\node[text=black,inner sep=0pt] at (7.5,-8.5) {8};
\fill[black!12] (8,-8) rectangle ++(1,-1);
\node[text=black!55,inner sep=0pt] at (8.5,-8.5) {9};
\draw[semithick,black!70] (0,0)--(0,-9); \draw[semithick,black!70] (0,0)--(9,0);
\draw[very thin,black!70] (1,0)--(1,-9); \draw[very thin,black!70] (0,-1)--(9,-1);
\draw[very thin,black!70] (2,0)--(2,-9); \draw[very thin,black!70] (0,-2)--(9,-2);
\draw[semithick,black!70] (3,0)--(3,-9); \draw[semithick,black!70] (0,-3)--(9,-3);
\draw[very thin,black!70] (4,0)--(4,-9); \draw[very thin,black!70] (0,-4)--(9,-4);
\draw[very thin,black!70] (5,0)--(5,-9); \draw[very thin,black!70] (0,-5)--(9,-5);
\draw[semithick,black!70] (6,0)--(6,-9); \draw[semithick,black!70] (0,-6)--(9,-6);
\draw[very thin,black!70] (7,0)--(7,-9); \draw[very thin,black!70] (0,-7)--(9,-7);
\draw[very thin,black!70] (8,0)--(8,-9); \draw[very thin,black!70] (0,-8)--(9,-8);
\draw[semithick,black!70] (9,0)--(9,-9); \draw[semithick,black!70] (0,-9)--(9,-9);
\node[anchor=south,font=\scriptsize] at (4.5,0.1) {after training};
\end{tikzpicture}\\[0.5mm]
\begin{tikzpicture}[x=2.3mm,y=2.3mm,font=\scriptsize]\fill[wr!8] (0.0,0) rectangle ++(1,-1); \node[anchor=west,inner sep=1pt] at (1.0,-0.5) {1};\fill[wr!22] (2.2,0) rectangle ++(1,-1); \node[anchor=west,inner sep=1pt] at (3.2,-0.5) {2};\fill[wr!40] (4.4,0) rectangle ++(1,-1); \node[anchor=west,inner sep=1pt] at (5.4,-0.5) {3};\fill[wr!60] (6.6000000000000005,0) rectangle ++(1,-1); \node[anchor=west,inner sep=1pt] at (7.6000000000000005,-0.5) {4};\fill[black!12] (9.4,0) rectangle ++(1,-1); \node[anchor=west,inner sep=1pt] at (10.4,-0.5) {given}; \draw[sf,very thick] (13.9,-0.06) rectangle ++(0.88,-0.88); \node[anchor=west,inner sep=1pt] at (14.9,-0.5) {wrong};\node[anchor=east,inner sep=1pt] at (-0.2,-0.5) {call};\end{tikzpicture}\vspace{-0.5mm}
\caption{\textbf{The trained decision spreads the cells that need inference over the calls.} A hard Sudoku in four calls (budget rule); color marks the writing call. Before training, a block of cells is left to the last call and two are wrong. It fails before and is solved after training (31.6\% of the test set; reverse 2.3\%).}
\label{fig:sudoku}
\vspace{-3.4mm}\end{figure}

\vspace{-3pt}
\paragraph{Behaviour of the trained decision.}
We examine how the trained decision differs from the confidence rule (\cref{fig:sudoku}; a Countdown example in \cref{fig:examples}). On Sudoku, the puzzles that receive one wrong write are the puzzles that fail. The confidence rule writes the cells it is surest of first and leaves the rest to the last call, which errs at 17.5\% of its writes; after training, the cells that need inference are written earlier, and the last call errs at $9.1\pm1.4$\% (four calls, budget rule). Confidence indicates whether a token is right, but not whether the puzzle is solved: before training, a write of confidence above 0.9999 holds the right token 97.5\% of the time and belongs to a solved puzzle 58.0\%. The trained decision needs no threshold on Sudoku and Countdown. The same trained weights also raise the accuracy at numbers of calls that were not used in training, on all three tasks (\cref{fig:learned}): on Sudoku, six calls after training match sixteen calls before training.

\section{Related Work}
\label{sec:related}

\paragraph{Speculative decoding with trees.}
Speculative decoding verifies a draft with the target model~\citep{leviathan2023fast,chen2023accelerating}, and autoregressive drafters grow a tree in which each node is conditioned on its own path~\citep{li2024eagle,chen2024sequoia}. Parallel drafters draft a block in one call, and a best-first tree over their per-position distributions verifies many prefixes at once~\citep{dflash,flashmap,ddtree}, sized by the time of a round~\citep{bastion,caddtree,cast}. All branches share these distributions. Existing methods give a branch its own condition outside the drafter's input: a trained head at its output~\citep{domino,dartree,dominotree,treeflash,jetspec,taps,ubtree,dspark}, learned modes of the drafter~\citep{mfd}, or n-gram statistics of target text~\citep{dforktree}. \Method{} instead writes the branch's prefix into the drafter's input, with no training and no added parameters.

\paragraph{Writing tokens in few-step generation.}
FMLM+ is trained with written tokens in its input, and its sampler, Posterior Refinement, writes confident tokens by a fixed rule~\citep{postrefine,dforcing}. Masked diffusion language models have a discrete action, the order of unmasking: policies that choose the positions to unmask are trained around a frozen denoiser~\citep{unmaskpolicy,sas}, the policy gradient has been split into a token term and a position term computed from the model's own logits~\citep{mapg}, and the error of unmasking several positions in one step is their total correlation given the revealed ones~\citep{lavenant2025error,chen2025optimal,li2025breaking,benhamu2025accelerated}.

\section{Conclusion}
\label{sec:conclusion}

Continuous diffusion language models couple the positions of a block in their computation, but every call returns a product over positions, so verification and reward training cannot condition one position on another's token. Writing chosen tokens into the state conditions the next call on them, even for a frozen drafter never trained to read them. With a verification tree choosing the tokens, decoding is faster with no training; with the task's reward training the choice, few-call accuracy rises 7 to 13 points over the sampler.

\pdfsavepos\write-1{ENDPOS page \thepage\space x \the\pdflastxpos\space y \the\pdflastypos}%
\section*{Impact Statement}
This paper presents work whose goal is to make language model inference faster while leaving the model's outputs unchanged. The societal consequences are those of the underlying language models and of cheaper inference, none of which we feel must be specifically highlighted here.

\bibliography{main}
\bibliographystyle{icml2026}
\clearpage
\makeatletter%
\def\addcontentsline#1#2#3{\addtocontents{#1}{\protect\contentsline{#2}{#3}{\thepage}{\@currentHref}\protected@file@percent}}
\makeatother
\appendix

\renewcommand{\topfraction}{.95}\renewcommand{\bottomfraction}{.9}\renewcommand{\textfraction}{.05}\renewcommand{\floatpagefraction}{.85}\renewcommand{\dbltopfraction}{.95}\renewcommand{\dblfloatpagefraction}{.85}\setcounter{topnumber}{4}\setcounter{bottomnumber}{3}\setcounter{totalnumber}{6}
\etocdepthtag.toc{appendix}
\etocsettagdepth{body}{none}\etocsettagdepth{appendix}{paragraph}
\etocsettocstyle{\noindent{\large\bfseries Contents of the Appendix}\par\vspace{4pt}\small}{\par\vspace{8pt}}
\tableofcontents

\section{Further Statements}
\label{app:theory}

This appendix completes the analysis of \cref{sec:theory} with four statements and gives the proofs of all results. The statements answer four questions that the main text leaves open: how much a write tells the other positions (\cref{prop:mi}), why soft evidence cannot replace a write (\cref{prop:soft}), how written prefixes turn into accepted tokens (\cref{thm:lattice}), and what verification asks of a drafter (\cref{prop:reward}).

The first question is how much one written token tells another position, and how much cross-entropy remains when a call still decides several positions at once.

\begin{proposition}[What a write returns]
\label{prop:mi}
With exact conditionals, writing $a_S\sim q_S$ lowers the entropy of position $j\notin S$ on average by the mutual information,
\begin{equation}
H(q_j)-\mathbb E_{a_S\sim q}\,H\big(q_j(\cdot\mid a_S)\big)=I(y_j;\,y_S).
\end{equation}
Reading the positions in $G$ groups $g_1,\dots,g_G$, each group conditioned on the groups written before it, has the cross-entropy
\begin{equation}
H(q)+\sum_{i=1}^{G}\mathbb E_{y_{g_{<i}}}\mathrm{TC}\big(q(y_{g_i}\mid y_{g_{<i}})\big),
\label{eq:groups}
\end{equation}
which equals $H(q)$ for $G=K$ in every order.
\end{proposition}
Thus, a written token lowers the entropy of another position, on average, by the information that the two positions share, and each call adds to the entropy $H(q)$ only the total correlation among the positions that it decides together, given all tokens written before. As a result, \cref{eq:groups} gives two predictions that can be tested on a released model. First, a model that realizes \cref{prop:write} must assign the same cross-entropy to a block in every order of writing when each call decides one position. Second, with few groups the best order is the one that leaves the least dependence inside a group. When the dependence is local, that is, strongest between neighboring positions, this is an interleaved order.

The second question is whether soft evidence can replace a write. The standard sampler passes the model's own marginals on to the second call. The next statement shows that such evidence selects no hypothesis, whereas one written token does.

\begin{proposition}[Symmetric soft evidence does not select a hypothesis]
\label{prop:soft}
Feeding a soft $\ell_k$ at the positions of $S$ returns $\tilde q(y)\propto q(y)\prod_{k\in S}\ell_k(y_k)$. If each $\ell_k$ is positive and constant on the support of $q_k$, then $\tilde q=q$. In particular, for $q=\tfrac1m\sum_{i=1}^{m}\delta_{y^{(i)}}$ with modes that differ at every position, feeding back the marginals $\ell_k=q_k$ leaves all $(K-1)\log m$ nats of total correlation in place, while one written token $a_k=y^{(i)}_k$ removes all of it.
\end{proposition}
This proposition is the idealized case of the difference between the two second calls, the standard one of \cref{sec:analysis} and the written one of \cref{sec:method}. The standard sampler carries the model's own marginals forward. This evidence is spread over the modes in the proportions that the model already believed, so it favors no mode. However, a written hypothesis is evidence for one mode. Under tree verification the decisive property is that a written state belongs to one branch. Specifically, the standard second call refines one block that every branch of the tree must share, whereas writing drafts one block per branch, each conditioned on the prefix of that branch. A hypothesis can be wrong, and speculative decoding is the setting in which a wrong hypothesis is harmless: the target verifies every hypothesis, and the expected number of accepted tokens of a tree $\mathcal T$ is the target mass of its nodes, $\sum_{n\in\mathcal T}q(n)$.

\paragraph{Proofs.}
We now prove the lemma and the two propositions of the main text, followed by the two propositions above.

\emph{\Cref{lem:suff}.} The positions are conditionally independent given $y$, and $p(x^k\mid y_k=v)\propto\exp\!\big(-\|x^k-t_ke_v\|^2/2(1-t_k)^2\big)\propto\exp\!\big((t_k\langle x^k,e_v\rangle-\tfrac12t_k^2\|e_v\|^2)/(1-t_k)^2\big)$, which for one-hot vectors is proportional to $\exp\!\big(t_kx^k_v/(1-t_k)^2\big)$ because $\|e_v\|=1$. Bayes' rule then gives \cref{eq:posterior}.

\emph{\Cref{prop:write}.} By \cref{lem:suff}, $q(y\mid x)\propto q(y)\prod_{k\in S}\delta_{a_k}(y_k)\prod_{k\notin S}\ell_k(y_k)$, and the last product is constant when those $\ell_k$ are uniform. Hence $q(y\mid x)\propto q(y)\,\mathbf 1[y_S=a_S]$, which is $q(y\mid y_S=a_S)$. A denoiser trained with a per-position cross-entropy is optimal when it returns the posterior marginal of each position, here $q(y_j\mid y_S=a_S)$. The same holds for the flow map. With the written positions held at $e_{a_k}$ and the others on the path \eqref{eq:slotpath} with a common time, the data at the unwritten positions are distributed as $q(y_{-S}\mid y_S{=}a_S)$, so the flow of the marginal velocity carries the noise at time 0 to samples of this conditional at time 1, and an exact flow map $X_{0,1}$ returns them in one call.

\emph{\Cref{prop:gap}.} Fix $x_0$ and write $\hat q_k$ for $\hat q_k(\cdot\mid x_0)$. Because a call returns a product, $\mathbb E_q[-\log\hat q(y\mid x_0)]=\sum_k\mathbb E_{q_k}[-\log\hat q_k(y_k)]=\sum_k\big(H(q_k)+\mathrm{KL}(q_k\|\hat q_k)\big)$, and $\sum_kH(q_k)=H(q)+\mathrm{TC}(q)$ by definition, which gives the first identity. \Cref{eq:mix} follows from writing $-\log\bar q(y)=-\sum_k\log\bar q_k(y_k)-\log\big(\bar q(y)/\prod_k\bar q_k(y_k)\big)$, taking the expectation over $y\sim q$, and applying \cref{eq:gap} to the product of the marginals $\bar q_k$. The average $\bar q$ is not a product because all positions of a draw share the same $x_0$: if each position depended on its own independent noise, $\bar q$ would be the product of its marginals and the last term would be zero. The last term thus measures the dependence between positions that the shared noise carries. When $\bar q=q$ it equals $\mathrm{TC}(q)$ and the marginal terms vanish, so the model as a whole closes the gap that every single call has.

\emph{\Cref{prop:mi}.} The first identity is the definition of mutual information, $I(y_j;y_S)=H(y_j)-H(y_j\mid y_S)$. For the second, reading group $g_i$ with the earlier groups written uses the product of the conditionals $q(y_k\mid y_{g_{<i}})$, $k\in g_i$, whose expected cross-entropy is $\sum_{k\in g_i}H(y_k\mid y_{g_{<i}})=H(y_{g_i}\mid y_{g_{<i}})+\mathrm{TC}\big(q(y_{g_i}\mid y_{g_{<i}})\big)$, the total correlation being averaged over $y_{g_{<i}}$. Summing over $i$ and using the chain rule $H(q)=\sum_iH(y_{g_i}\mid y_{g_{<i}})$ gives \cref{eq:groups}. For $G=K$ every group is a single position and no total correlation remains inside a group.

\emph{\Cref{prop:soft}.} The form of $\tilde q$ is \cref{lem:suff} with uniform likelihoods outside $S$. If each $\ell_k$ is constant on the support of $q_k$, the product $\prod_{k\in S}\ell_k(y_k)$ takes one value on the support of $q$, so $\tilde q=q$. For the mixture, each marginal $q_k$ is uniform over $m$ distinct tokens, hence constant on its support, and $\mathrm{TC}(q)=K\log m-\log m$. A written token $a_k=y^{(i)}_k$ is compatible with mode $i$ only, so the posterior is $\delta_{y^{(i)}}$, which is a product distribution.

The third question is how a lower cross-entropy turns into accepted tokens. The next theorem answers it for a tree that is ranked with exact conditionals: written prefixes replace marginals by conditionals in the ranking, and the accepted length that the ranking loses is bounded by the dependence that the writes leave unexplained.

\begin{theorem}[Accepted length of a ranking with written prefixes]
\label{thm:lattice}
Let $W$ be a set of written prefixes of positive probability under $q$ that contains the empty prefix, and for a prefix $p$ let $w(p)$ be its longest prefix in $W$. A tree built with these writes scores a prefix $n$ of length $d$ by $r^W(n)=\prod_{k\le d}q\big(n_k\mid w(n_{<k})\big)$. Let $\mathcal T^{\star}$ and $\mathcal T^{W}$ hold the $N$ prefixes ranked highest by $q$ and by $r^W$. Then $\mathcal T^{\star}$ maximizes \eqref{eq:mass} over all trees of $N$ nodes, and
\begin{equation}
\begin{split}0&\le\mathbb E[A(\mathcal T^{\star})]-\mathbb E[A(\mathcal T^{W})]\\&\le2\sum_{d=1}^{K}\mathrm{TV}\big(q_{1:d},r^W_{1:d}\big)\\&\le\sum_{d=1}^{K}\min\Big\{2\sqrt{1-e^{-D_d}},\sqrt{2D_d}\Big\},\end{split}
\label{eq:written}
\end{equation}
with $D_d=\sum_{k\le d}R_k(W)$ and $R_k(W)=\mathbb E_{y\sim q}\,\mathrm{KL}\big(q(\cdot\mid y_{<k})\,\|\,q(\cdot\mid w(y_{<k}))\big)$. The sum $\sum_{k\le K}R_k(W)$ is the cross-entropy of $r^W$ on blocks of $q$ minus $H(q)$. Without writes, $\sum_{k\le d}R_k=\mathrm{TC}(q_{1:d})$, and $R_k(W')\le R_k(W)$ for $W\subseteq W'$ when both sets contain every prefix of their members, as the most probable prefixes do. When every prefix of $\mathcal T^{\star}$ is written, $\mathcal T^{W}=\mathcal T^{\star}$ up to ties.
\end{theorem}
The bound is stated in the quantity that \cref{fig:price} measures, the cross-entropy of the scores above the target's own. Every written prefix replaces a marginal by a conditional for the nodes below it. As a result, the bound on the accepted length that the ranking loses falls as the writes explain more of the dependence between positions.

The same bound holds for a drafter whose conditionals are not exact, with one further term.
\begin{corollary}[Drafter conditionals]
\label{cor:approx}
Let $\hat q_k(\cdot\mid p)$ be the drafter's distribution at position $k$ with the prefix $p$ written, let $\hat r^W(n)=\prod_{k\le d}\hat q_k\big(n_k\mid w(n_{<k})\big)$, and let $\hat{\mathcal T}^{W}$ hold the $N$ prefixes ranked highest by $\hat r^W$. Then \cref{eq:written} holds with $\hat{\mathcal T}^{W}$ and $\hat r^W$ in place of $\mathcal T^{W}$ and $r^W$, and with
\begin{equation}
\begin{split}
\hat D_d&=\mathrm{KL}\big(q_{1:d}\,\|\,\hat r^W_{1:d}\big)=\sum_{k\le d}\big[R_k(W)+E_k(W)\big],\\
E_k(W)&=\mathbb E_{y\sim q}\log\frac{q\big(y_k\mid w(y_{<k})\big)}{\hat q_k\big(y_k\mid w(y_{<k})\big)}
\end{split}
\label{eq:approx}
\end{equation}
in place of $D_d$. The sum $\sum_{k\le K}[R_k(W)+E_k(W)]$ is the cross-entropy of the drafter's scores on blocks of $q$ minus $H(q)$.
\end{corollary}
\begin{proof}
The proof of \cref{thm:lattice} uses of $r^W$ only that its factors sum to one and that $\mathcal T^{W}$ holds its $N$ largest prefixes; both hold for $\hat r^W$. By the chain rule, $\mathrm{KL}(q_{1:d}\|\hat r^W_{1:d})=\sum_{k\le d}\mathbb E_q\log\frac{q(y_k\mid y_{<k})}{\hat q_k(y_k\mid w(y_{<k}))}$, and each term splits into $R_k(W)$ and $E_k(W)$.
\end{proof}
The first term, $R_k(W)$, is the dependence that the writes leave unexplained, and the second, $E_k(W)$, is the cross-entropy that the drafter's conditionals add to the exact ones. The cross-entropy measured on a drafter is their sum.

The theorem is stated for exact conditionals, so we check whether the released drafter follows it. It shows the same trend: the prefixes of the best chain alone give half of the gain, and 8 prefixes give two thirds of it (\cref{tab:ablmain,tab:sens}). Specifically, on 480 blocks of the target's greedy text, the ranking has a cross-entropy of 2.71 nats per token after one call, 2.68, 2.50, 2.33 and 2.21 with 1, 8, 32 and 128 written prefixes, and 0.78 when every prefix is written. The accepted length on GSM8K rises accordingly, from 9.94 tokens to 11.34, 12.10 and 12.33 with 8, 32 and 64 (\cref{tab:sens}).

We also test whether the conditionals have to reach their own branch. We give every written prefix the children computed for another prefix of the same length, which leaves the call, the prefixes and the tree size unchanged. \Method{} then accepts 5.75 tokens per round on the eight benchmarks, against 8.69 with its own children and 6.98 for the one-draft tree, and runs at $0.68\pm0.01$ of the speed of \method{} with its own children (three runs). Therefore, the gain requires that every branch reads the conditionals of its own prefix.

The fourth question is what verification asks of a drafter, both for a tree and for a single chain.

\begin{proposition}[What verification rewards]
\label{prop:reward}
(i) Among all rankings of prefixes, the tree of the $N$ prefixes ranked highest by a drafter $\hat q$ maximizes $\sum_{n\in\mathcal T}q(n)$ when $\hat q=q$. (ii) A chain $\hat y_{1:K}$ verified at temperature 0 is accepted up to the first position at which $\hat y_k$ differs from the target's argmax given $\hat y_{<k}$; the expected accepted length depends on $\hat q$ only through its most probable token at each position.
\end{proposition}
Thus, a tree is best when the drafter ranks prefixes as the target does, whereas a chain is judged only by the most probable token of the drafter at each position.
\begin{proof}[Proof of \cref{thm:lattice} and \cref{prop:reward}]
The $N$ most probable prefixes under $q$ form a tree, because a prefix is at least as probable as its extensions, and no set of $N$ prefixes has more mass, which gives (i) and the left inequality. Write $q_d$ and $r_d$ for the distributions of the length-$d$ prefix under $q$ and under $r^W$; $r_d$ is a distribution because each factor sums to one over $n_k$, and $r^W$ does not increase along a path, so $\mathcal T^{W}$ is a tree. Write $\mathcal T_d$ for the nodes of depth $d$ of a tree. For any set $S$ of prefixes of length $d$, $|q_d(S)-r_d(S)|\le\mathrm{TV}(q_d,r_d)$. Since $\mathcal T^{W}$ holds the $N$ prefixes of largest $r^W$, $\sum_d r_d(\mathcal T^{W}_d)\ge\sum_d r_d(\mathcal T^{\star}_d)$. Hence
{\small\begin{align*}
\sum_d\big[q_d(\mathcal T^{\star}_d)-q_d(\mathcal T^{W}_d)\big]
&\le\sum_d\big[(q_d-r_d)(\mathcal T^{\star}_d)\big]\\
&\quad+\sum_d\big[(r_d-q_d)(\mathcal T^{W}_d)\big]\\
&\le\sum_d 2\,\mathrm{TV}(q_d,r_d).
\end{align*}}
By the inequalities of Pinsker and of Bretagnolle and Huber, $\mathrm{TV}(q_d,r_d)\le\min\{\sqrt{\mathrm{KL}(q_d\|r_d)/2},\sqrt{1-e^{-\mathrm{KL}(q_d\|r_d)}}\}$, and by the chain rule $\mathrm{KL}(q_d\|r_d)=\sum_{k\le d}\mathbb E_q\log\frac{q(y_k\mid y_{<k})}{q(y_k\mid w(y_{<k}))}=\sum_{k\le d}R_k(W)$; for $d=K$ this is the cross-entropy of $r^W$ minus $H(q)$. With $W=\{\emptyset\}$ every $w(\cdot)$ is empty and $\mathrm{KL}(q_d\|r_d)=\sum_{k\le d}H(q_k)-H(q_{1:d})=\mathrm{TC}(q_{1:d})$. Let $W\subseteq W'$ both contain every prefix of their members, and add the prefixes of $W'\setminus W$ to $W$ in order of length. When $v$ is added, its parent $u$ is already in the set and no extension of $v$ is, so the prefixes $p$ that start with $v$, and only these, change their written prefix, from $u$ to $v$. Their conditionals $q(\cdot\mid p)$ average to $q(\cdot\mid v)$, and $\mathbb E\,\mathrm{KL}(q(\cdot\mid p)\,\|\,m)=\mathbb E\,\mathrm{KL}(q(\cdot\mid p)\,\|\,q(\cdot\mid v))+\mathrm{KL}(q(\cdot\mid v)\,\|\,m)$ for every $m$, so replacing $m=q(\cdot\mid u)$ by $q(\cdot\mid v)$ does not increase $R_k$. If $w(p)=p$ for every prefix of $\mathcal T^{\star}$, then $r^W=q$ on $\mathcal T^{\star}$ and on the children of its nodes, and every other prefix extends such a child and has no larger $r^W$, so $\mathcal T^{W}=\mathcal T^{\star}$ up to ties. Statement (ii) is the acceptance rule of greedy chain verification.
\end{proof}

\section{Additional Results}
\label{app:results}

This appendix reports the additional results in three parts: verified writing, learned writing, and other models together with related techniques.

\subsection{Verified Writing}
\label{app:verifier}

This subsection supports the speculative-decoding results of the main text. It reports the accepted length and the speed-up in further settings, then the configuration, the exactness of the output and the time taken by the second call, and finally the measurements that show how the released drafter reads written tokens.

\begin{table*}[t]
\centering\small
\setlength{\tabcolsep}{3pt}
\resizebox{\textwidth}{!}{%
\begin{tabular}{@{}ll ccc ccc ccc@{}}
\toprule
& & \multicolumn{3}{c}{Temperature 0} & \multicolumn{3}{c}{Temperature 0.6} & \multicolumn{3}{c}{Temperature 1} \\
\cmidrule(lr){3-5}\cmidrule(lr){6-8}\cmidrule(l){9-11}
Target & Draft & GSM8K & HumanEval & MT-Bench & GSM8K & HumanEval & MT-Bench & GSM8K & HumanEval & MT-Bench \\
\midrule
 & one call & 9.94{\scriptsize$\pm$0.01} & 8.04{\scriptsize$\pm$0.03} & 4.88{\scriptsize$\pm$0.01} & 9.41{\scriptsize$\pm$0.05} & 7.59{\scriptsize$\pm$0.08} & 4.71{\scriptsize$\pm$0.04} & 8.61{\scriptsize$\pm$0.04} & 6.84{\scriptsize$\pm$0.05} & 4.37{\scriptsize$\pm$0.05} \\
 \ours \multirow{-2}{*}{Qwen3-8B} & \method{} & \textbf{12.10}{\scriptsize$\pm$0.03} & \textbf{9.95}{\scriptsize$\pm$0.05} & \textbf{5.99}{\scriptsize$\pm$0.08} & \textbf{11.35}{\scriptsize$\pm$0.03} & \textbf{9.23}{\scriptsize$\pm$0.08} & \textbf{5.66}{\scriptsize$\pm$0.04} & \textbf{10.22}{\scriptsize$\pm$0.02} & \textbf{8.18}{\scriptsize$\pm$0.04} & \textbf{5.14}{\scriptsize$\pm$0.06} \\
\midrule
 & one call & 9.91{\scriptsize$\pm$0.03} & 7.89{\scriptsize$\pm$0.03} & 4.95{\scriptsize$\pm$0.04} & 9.45{\scriptsize$\pm$0.03} & 7.72{\scriptsize$\pm$0.08} & 4.85{\scriptsize$\pm$0.06} & 8.80{\scriptsize$\pm$0.08} & 7.37{\scriptsize$\pm$0.09} & 4.59{\scriptsize$\pm$0.01} \\
 \ours \multirow{-2}{*}{Qwen3-4B} & \method{} & \textbf{12.16}{\scriptsize$\pm$0.04} & \textbf{9.92}{\scriptsize$\pm$0.01} & \textbf{6.08}{\scriptsize$\pm$0.02} & \textbf{11.53}{\scriptsize$\pm$0.03} & \textbf{9.49}{\scriptsize$\pm$0.08} & \textbf{5.82}{\scriptsize$\pm$0.06} & \textbf{10.61}{\scriptsize$\pm$0.04} & \textbf{9.10}{\scriptsize$\pm$0.04} & \textbf{5.51}{\scriptsize$\pm$0.09} \\
\midrule
 & one call & 10.63{\scriptsize$\pm$0.02} & 8.21{\scriptsize$\pm$0.02} & 4.96{\scriptsize$\pm$0.01} & 10.09{\scriptsize$\pm$0.06} & 7.79{\scriptsize$\pm$0.03} & 4.82{\scriptsize$\pm$0.01} & 9.26{\scriptsize$\pm$0.02} & 7.22{\scriptsize$\pm$0.03} & 4.52{\scriptsize$\pm$0.08} \\
 \ours \multirow{-2}{*}{\shortstack[l]{Qwen3-8B,\\32-token block}} & \method{} & \textbf{14.85}{\scriptsize$\pm$0.01} & \textbf{11.09}{\scriptsize$\pm$0.07} & \textbf{6.29}{\scriptsize$\pm$0.01} & \textbf{13.85}{\scriptsize$\pm$0.06} & \textbf{10.42}{\scriptsize$\pm$0.05} & \textbf{6.07}{\scriptsize$\pm$0.02} & \textbf{12.27}{\scriptsize$\pm$0.04} & \textbf{9.32}{\scriptsize$\pm$0.04} & \textbf{5.51}{\scriptsize$\pm$0.02} \\
\bottomrule
\end{tabular}}
\caption{\textbf{Accepted length on the full test sets, three temperatures.} Tokens committed per target pass, mean $\pm$ standard deviation over three seeds. Bold: best.}
\label{tab:mainfull}
\end{table*}

\begin{table*}[t]
\centering\small
\setlength{\tabcolsep}{3pt}
\resizebox{\textwidth}{!}{%
\begin{tabular}{@{}llcccccccccccccccccc@{}}
\toprule
 & & \multicolumn{2}{c}{GSM8K} & \multicolumn{2}{c}{MATH-500} & \multicolumn{2}{c}{AIME25} & \multicolumn{2}{c}{HumanEval} & \multicolumn{2}{c}{MBPP} & \multicolumn{2}{c}{MT-Bench} & \multicolumn{2}{c}{Alpaca} & \multicolumn{2}{c}{SWE-Lite} & \multicolumn{2}{c}{Mean} \\
\cmidrule(lr){3-4}\cmidrule(lr){5-6}\cmidrule(lr){7-8}\cmidrule(lr){9-10}\cmidrule(lr){11-12}\cmidrule(lr){13-14}\cmidrule(lr){15-16}\cmidrule(lr){17-18}\cmidrule(lr){19-20}
Target & Method & $\times$ & $\tau$ & $\times$ & $\tau$ & $\times$ & $\tau$ & $\times$ & $\tau$ & $\times$ & $\tau$ & $\times$ & $\tau$ & $\times$ & $\tau$ & $\times$ & $\tau$ & $\times$ & $\tau$ \\
\midrule
  & EAGLE-3~\citep{eagle3} & 2.32 & 3.80 & 2.15 & 3.55 & 2.03 & 3.37 & 2.17 & 3.65 & 1.98 & 3.49 & 1.76 & 3.11 & 1.69 & 2.97 & 1.61 & 2.88 & 1.96 & 3.35 \\
  & DFlash~\citep{dflash} & 5.10 & 6.25 & 5.77 & 7.33 & 4.91 & 6.22 & 5.02 & 6.37 & 4.47 & 5.57 & 2.61 & 3.28 & 2.30 & 2.89 & 2.58 & 3.25 & 4.10 & 5.14 \\
  & DFlash + tree~\citep{ddtree} & 6.07 & 8.50 & 6.68 & 9.65 & 6.00 & 8.45 & 6.17 & 8.75 & 5.56 & 7.99 & 3.46 & 4.89 & 3.13 & 4.39 & 3.63 & 4.89 & 5.09 & 7.19 \\
  & TreeFlash~\citep{treeflash} & 6.53 & 9.36 & 7.48 & 10.61 & 6.61 & 9.34 & 6.70 & 9.46 & 6.11 & 8.78 & 3.73 & 5.28 & 3.37 & 4.74 & 3.76 & 5.33 & 5.54 & 7.86 \\
  & Domino~\citep{domino} & 6.90 & 9.34 & 6.47 & 8.67 & 4.90 & 6.64 & 5.45 & 7.09 & 4.61 & 6.21 & 2.96 & 3.96 & 2.74 & 3.66 & 2.80 & 3.74 & 4.60 & 6.16 \\
  & DARTree~\citep{dartree} & 8.70 & 12.45 & 8.21 & 11.60 & 6.81 & 9.67 & \underline{7.24} & \underline{10.20} & 6.44 & \underline{9.20} & 4.29 & \underline{6.01} & 3.97 & \underline{5.62} & 4.14 & 5.78 & 6.22 & 8.82 \\
  & FlashMap~\citep{flashmap} & 5.41 & 7.74 & 4.98 & 7.04 & 3.83 & 5.40 & 4.00 & 5.65 & 3.57 & 5.07 & 2.37 & 3.36 & 2.14 & 3.04 & 2.30 & 3.22 & 3.58 & 5.07 \\
\ours  & \method{} (ours), $K{=}16$ & 8.59 & 12.16 & 8.50 & 11.56 & \underline{7.08} & \underline{9.68} & 6.99 & 9.76 & 6.40 & 8.91 & \underline{4.34} & 5.93 & \underline{4.01} & 5.51 & \underline{4.46} & \underline{6.06} & 6.29 & 8.70 \\
\ours  & \method{} (ours), $K{=}24$ & \underline{9.58} & \underline{13.14} & \underline{8.97} & \underline{12.08} & 7.04 & \underline{9.68} & 7.18 & 9.93 & \underline{6.47} & 8.98 & 4.29 & 5.87 & 3.91 & 5.36 & 4.34 & 5.94 & \underline{6.47} & \underline{8.87} \\
\ours  \multirow{-12}{*}{Qwen3-8B} & \method{} (ours), 32-token drafter & \textbf{10.68} & \textbf{14.87} & \textbf{9.77} & \textbf{13.34} & \textbf{7.44} & \textbf{10.39} & \textbf{7.77} & \textbf{10.95} & \textbf{6.84} & \textbf{9.68} & \textbf{4.54} & \textbf{6.34} & \textbf{4.11} & \textbf{5.73} & \textbf{4.47} & \textbf{6.21} & \textbf{6.95} & \textbf{9.69} \\
\midrule
  & EAGLE-3~\citep{eagle3} & 2.40 & 3.85 & 2.16 & 3.55 & 2.06 & 3.35 & 2.12 & 3.47 & 2.08 & 3.45 & 1.98 & 3.29 & 1.91 & 3.21 & 1.93 & 3.23 & 2.08 & 3.42 \\
  & DFlash~\citep{dflash} & 5.22 & 6.11 & 5.73 & 7.27 & 5.06 & 6.38 & 5.06 & 6.39 & 4.42 & 5.53 & 2.58 & 3.23 & 2.25 & 2.85 & 2.64 & 3.29 & 4.12 & 5.13 \\
  & DFlash + tree~\citep{ddtree} & 6.36 & 8.42 & 6.74 & 9.63 & 6.16 & 8.65 & 6.19 & 8.77 & 5.48 & 7.79 & 3.52 & 4.91 & 3.03 & 4.29 & 3.55 & 4.98 & 5.13 & 7.18 \\
  & TreeFlash~\citep{treeflash} & 6.60 & 9.33 & 7.43 & 10.55 & 6.52 & 9.08 & 6.78 & 9.49 & 6.07 & 8.65 & 3.79 & 5.29 & 3.30 & 4.63 & 3.80 & 5.27 & 5.54 & 7.79 \\
  & Domino~\citep{domino} & 6.69 & 9.16 & 6.21 & 8.34 & 4.89 & 6.62 & 5.04 & 6.83 & 4.59 & 6.26 & 2.85 & 3.84 & 2.59 & 3.49 & 2.76 & 3.72 & 4.45 & 6.03 \\
  & DARTree~\citep{dartree} & \underline{8.51} & \underline{12.27} & 7.96 & 11.28 & 6.66 & 9.51 & \underline{6.82} & 9.66 & \underline{6.25} & \underline{8.97} & 4.20 & 5.95 & 3.80 & \underline{5.40} & 4.06 & 5.71 & 6.03 & 8.59 \\
  & FlashMap~\citep{flashmap} & 5.20 & 7.58 & 4.81 & 6.87 & 3.82 & 5.43 & 3.95 & 5.66 & 3.57 & 5.12 & 2.33 & 3.33 & 2.08 & 3.00 & 2.30 & 3.29 & 3.51 & 5.03 \\
\ours  & \method{} (ours), $K{=}16$ & 8.50 & 12.17 & \underline{8.05} & \underline{11.30} & \underline{6.91} & \underline{9.75} & \underline{6.82} & \underline{9.72} & 6.17 & 8.90 & \underline{4.34} & \textbf{6.14} & \underline{3.83} & \textbf{5.45} & \underline{4.41} & \textbf{6.18} & \underline{6.13} & \underline{8.70} \\
\ours  \multirow{-11}{*}{Qwen3-4B} & \method{} (ours), $K{=}24$ & \textbf{9.38} & \textbf{13.39} & \textbf{8.63} & \textbf{11.98} & \textbf{7.32} & \textbf{9.92} & \textbf{7.28} & \textbf{10.09} & \textbf{6.49} & \textbf{9.08} & \textbf{4.44} & \underline{6.08} & \textbf{3.94} & \underline{5.40} & \textbf{4.45} & \underline{6.12} & \textbf{6.49} & \textbf{9.01} \\
\bottomrule
\end{tabular}}
\caption{\textbf{All configurations at temperature 0.} As \cref{tab:main}, with \method{} on the drafter fine-tuned to 32-token blocks.}
\label{tab:gridfull}
\end{table*}

\begin{table*}[t]
\centering\small
\setlength{\tabcolsep}{2pt}
\resizebox{\textwidth}{!}{%
\begin{tabular}{@{}llcccccccccccccccccc@{}}
\toprule
 & & \multicolumn{2}{c}{GSM8K} & \multicolumn{2}{c}{MATH-500} & \multicolumn{2}{c}{AIME25} & \multicolumn{2}{c}{HumanEval} & \multicolumn{2}{c}{MBPP} & \multicolumn{2}{c}{MT-Bench} & \multicolumn{2}{c}{Alpaca} & \multicolumn{2}{c}{SWE-Lite} & \multicolumn{2}{c}{Mean} \\
\cmidrule(lr){3-4}\cmidrule(lr){5-6}\cmidrule(lr){7-8}\cmidrule(lr){9-10}\cmidrule(lr){11-12}\cmidrule(lr){13-14}\cmidrule(lr){15-16}\cmidrule(lr){17-18}\cmidrule(lr){19-20}
Target & Method & $\times$ & $\tau$ & $\times$ & $\tau$ & $\times$ & $\tau$ & $\times$ & $\tau$ & $\times$ & $\tau$ & $\times$ & $\tau$ & $\times$ & $\tau$ & $\times$ & $\tau$ & $\times$ & $\tau$ \\
\midrule
  & EAGLE-3~\citep{eagle3} & 2.11 & 3.62 & 1.97 & 3.39 & 1.83 & 3.11 & 2.06 & 3.53 & 1.98 & 3.35 & 1.73 & 2.94 & 1.65 & 2.82 & 1.53 & 2.61 & 1.86 & 3.17 \\
  & DFlash~\citep{dflash} & 4.25 & 5.38 & 4.61 & 5.78 & 3.76 & 4.64 & 4.17 & 5.29 & 3.81 & 4.84 & 2.42 & 3.04 & 2.14 & 2.66 & 2.15 & 2.67 & 3.41 & 4.29 \\
  & TreeFlash~\citep{treeflash} & 5.95 & 8.47 & 6.34 & 8.97 & \underline{5.18} & \underline{7.35} & 5.93 & \underline{8.32} & 5.40 & 7.69 & 3.44 & 4.87 & 3.09 & 4.39 & 3.12 & 4.38 & 4.81 & 6.80 \\
  & Domino~\citep{domino} & 5.39 & 7.29 & 4.71 & 6.27 & 3.34 & 4.46 & 4.24 & 5.69 & 3.71 & 5.02 & 2.40 & 3.22 & 2.21 & 2.98 & 2.08 & 2.79 & 3.51 & 4.71 \\
  & DARTree~\citep{dartree} & 7.25 & 10.32 & 6.36 & 8.91 & 4.90 & 6.84 & \underline{5.98} & \underline{8.32} & \underline{5.44} & \underline{7.70} & \underline{3.79} & \underline{5.29} & \underline{3.51} & \underline{4.95} & 3.23 & 4.51 & 5.06 & \underline{7.10} \\
  & FlashMap~\citep{flashmap} & 4.41 & 6.37 & 4.00 & 5.72 & 3.05 & 4.27 & 3.51 & 4.95 & 3.18 & 4.53 & 2.17 & 3.06 & 1.98 & 2.80 & 1.97 & 2.79 & 3.03 & 4.31 \\
\ours  & \method{} (ours), $K{=}16$ & 7.14 & 9.99 & 6.45 & 8.80 & 5.00 & 7.04 & 5.67 & 8.10 & 5.32 & 7.61 & 3.70 & 5.16 & 3.47 & 4.83 & \underline{3.27} & \underline{4.62} & 5.00 & 7.02 \\
\ours  & \method{} (ours), $K{=}24$ & \underline{7.56} & \underline{10.41} & \underline{6.77} & \underline{9.16} & 4.94 & 6.88 & 5.90 & 8.27 & 5.32 & 7.47 & 3.68 & 5.13 & 3.41 & 4.76 & 3.24 & 4.50 & \underline{5.10} & 7.07 \\
\ours  \multirow{-11}{*}{Qwen3-8B} & \method{} (ours), 32-token drafter & \textbf{8.48} & \textbf{11.86} & \textbf{7.45} & \textbf{10.29} & \textbf{5.33} & \textbf{7.58} & \textbf{6.45} & \textbf{9.19} & \textbf{5.74} & \textbf{8.19} & \textbf{3.91} & \textbf{5.55} & \textbf{3.61} & \textbf{5.14} & \textbf{3.59} & \textbf{4.92} & \textbf{5.57} & \textbf{7.84} \\
\midrule
  & EAGLE-3~\citep{eagle3} & 2.30 & 3.76 & 1.97 & 3.42 & 1.83 & 3.18 & 2.01 & 3.43 & 1.94 & 3.38 & 1.85 & 3.18 & 1.86 & 3.15 & 1.80 & 3.03 & 1.95 & 3.32 \\
  & DFlash~\citep{dflash} & 4.53 & 5.63 & 4.81 & 6.01 & 3.69 & 4.65 & 4.52 & 5.70 & 4.03 & 5.05 & 2.48 & 3.08 & 2.21 & 2.73 & 2.29 & 2.83 & 3.57 & 4.46 \\
  & TreeFlash~\citep{treeflash} & 6.00 & 8.45 & 6.58 & 9.18 & 5.40 & \textbf{7.52} & 6.39 & 8.92 & 5.70 & 8.00 & 3.58 & 4.96 & 3.13 & 4.39 & 3.36 & 4.65 & 5.02 & 7.01 \\
  & Domino~\citep{domino} & 5.47 & 7.43 & 4.70 & 6.31 & 3.40 & 4.57 & 4.41 & 5.96 & 3.87 & 5.24 & 2.46 & 3.30 & 2.25 & 3.03 & 2.15 & 2.88 & 3.59 & 4.84 \\
  & DARTree~\citep{dartree} & 7.28 & \underline{10.39} & 6.45 & 9.01 & 5.11 & 7.19 & 6.38 & \underline{9.01} & \underline{5.86} & \textbf{8.30} & 3.82 & \underline{5.35} & 3.58 & 5.06 & 3.47 & 4.82 & 5.24 & 7.39 \\
  & FlashMap~\citep{flashmap} & 4.48 & 6.53 & 3.98 & 5.73 & 3.04 & 4.38 & 3.58 & 5.09 & 3.21 & 4.61 & 2.18 & 3.11 & 1.98 & 2.81 & 2.04 & 2.90 & 3.06 & 4.40 \\
\ours  & \method{} (ours), $K{=}16$ & \underline{7.81} & 10.35 & \textbf{7.09} & \underline{9.21} & \underline{5.44} & 7.39 & \underline{6.54} & 8.97 & \textbf{5.89} & 8.15 & \textbf{4.03} & \textbf{5.51} & \textbf{3.76} & \textbf{5.12} & \textbf{3.88} & \textbf{5.12} & \textbf{5.55} & \underline{7.48} \\
\ours  \multirow{-10}{*}{Qwen3-4B} & \method{} (ours), $K{=}24$ & \textbf{7.89} & \textbf{11.11} & \underline{7.08} & \textbf{9.71} & \textbf{5.54} & \underline{7.47} & \textbf{6.58} & \textbf{9.26} & 5.83 & \underline{8.21} & \underline{3.96} & \textbf{5.51} & \underline{3.63} & \underline{5.09} & \underline{3.64} & \underline{5.09} & \underline{5.52} & \textbf{7.68} \\
\bottomrule
\end{tabular}}
\caption{\textbf{Speed-up and accepted length at temperature 1.} As \cref{tab:main}, with the target sampled at temperature 1, and with \method{} on the drafter fine-tuned to 32-token blocks (Qwen3-8B).}
\label{tab:gridT1}
\end{table*}

\begin{table*}[t]
\centering\small
\setlength{\tabcolsep}{2pt}
\resizebox{\textwidth}{!}{%
\begin{tabular}{@{}llcccccccccccc@{}}
\toprule
 & & \multicolumn{2}{c}{Math} & \multicolumn{2}{c}{Translation} & \multicolumn{2}{c}{Summarization} & \multicolumn{2}{c}{QA} & \multicolumn{2}{c}{RAG} & \multicolumn{2}{c}{Mean} \\
\cmidrule(lr){3-4}\cmidrule(lr){5-6}\cmidrule(lr){7-8}\cmidrule(lr){9-10}\cmidrule(lr){11-12}\cmidrule(lr){13-14}
Target & Method & $\times$ & $\tau$ & $\times$ & $\tau$ & $\times$ & $\tau$ & $\times$ & $\tau$ & $\times$ & $\tau$ & $\times$ & $\tau$ \\
\midrule
  & EAGLE-3~\citep{eagle3} & 2.07 & 3.63 & 1.15 & 2.19 & 1.65 & 2.92 & 1.61 & 2.81 & 1.85 & 3.24 & 1.67 & 2.96 \\
  & DFlash~\citep{dflash} & 4.64 & 6.06 & 2.08 & 2.83 & 1.97 & 2.52 & 2.07 & 2.68 & 2.36 & 3.04 & 2.62 & 3.43 \\
  & DFlash + tree~\citep{ddtree} & 6.24 & 8.44 & 2.80 & 4.12 & 2.94 & 3.93 & 2.93 & 3.93 & 3.39 & 4.52 & 3.66 & 4.99 \\
  & TreeFlash~\citep{treeflash} & 6.33 & 9.19 & 2.78 & \underline{4.56} & 2.92 & 4.09 & 2.99 & 4.29 & 3.58 & 4.95 & 3.72 & 5.42 \\
  & Domino~\citep{domino} & 7.00 & 9.53 & 2.20 & 3.22 & 2.21 & 2.97 & 2.32 & 3.09 & 2.69 & 3.56 & 3.28 & 4.47 \\
  & DARTree~\citep{dartree} & 8.77 & 12.68 & 2.93 & 4.54 & 3.25 & 4.58 & \underline{3.41} & \underline{4.77} & 4.04 & 5.66 & 4.48 & 6.45 \\
  & FlashMap~\citep{flashmap} & 5.54 & 7.91 & 1.86 & 2.84 & 1.99 & 2.80 & 1.89 & 2.68 & 2.26 & 3.18 & 2.71 & 3.88 \\
\ours  & \method{} (ours), $K{=}16$ & 8.69 & 12.15 & \underline{2.98} & 4.54 & \underline{3.56} & \underline{4.94} & \underline{3.41} & 4.67 & \underline{4.17} & \underline{5.76} & \underline{4.57} & 6.41 \\
\ours  & \method{} (ours), $K{=}24$ & \underline{9.01} & \underline{13.06} & 2.84 & 4.32 & 3.43 & 4.77 & 3.36 & 4.60 & 3.86 & 5.63 & 4.50 & \underline{6.47} \\
\ours  \multirow{-12}{*}{Qwen3-8B} & \method{} (ours), 32-token drafter & \textbf{10.12} & \textbf{14.99} & \textbf{3.08} & \textbf{4.82} & \textbf{3.69} & \textbf{5.24} & \textbf{3.59} & \textbf{5.01} & \textbf{4.26} & \textbf{6.13} & \textbf{4.95} & \textbf{7.24} \\
\midrule
  & EAGLE-3~\citep{eagle3} & 2.28 & 3.74 & 1.50 & 2.56 & 1.86 & 3.06 & 1.89 & 3.11 & 2.07 & 3.41 & 1.92 & 3.18 \\
  & DFlash~\citep{dflash} & 4.87 & 6.20 & 2.03 & 2.71 & 2.07 & 2.62 & 2.13 & 2.69 & 2.45 & 3.07 & 2.71 & 3.46 \\
  & DFlash + tree~\citep{ddtree} & 5.92 & 8.45 & 2.56 & 3.93 & 2.84 & 4.01 & 2.85 & 4.04 & 3.31 & 4.63 & 3.50 & 5.01 \\
  & TreeFlash~\citep{treeflash} & 6.45 & 9.25 & 2.63 & 4.24 & 2.97 & 4.18 & 3.10 & 4.35 & 3.63 & 4.97 & 3.76 & 5.40 \\
  & Domino~\citep{domino} & 7.11 & 9.74 & 2.12 & 3.11 & 2.24 & 3.02 & 2.46 & 3.18 & 2.73 & 3.65 & 3.33 & 4.54 \\
  & DARTree~\citep{dartree} & \underline{8.81} & \underline{12.84} & 2.80 & \underline{4.38} & 3.30 & 4.66 & 3.49 & 4.93 & 4.01 & 5.61 & 4.48 & 6.48 \\
  & FlashMap~\citep{flashmap} & 5.49 & 7.98 & 1.83 & 2.83 & 2.01 & 2.85 & 1.97 & 2.81 & 2.31 & 3.26 & 2.72 & 3.95 \\
\ours  & \method{} (ours), $K{=}16$ & 8.61 & 12.44 & \underline{2.81} & \textbf{4.44} & \underline{3.62} & \textbf{5.18} & \underline{3.58} & \textbf{5.03} & \underline{4.11} & \textbf{5.92} & \underline{4.54} & \underline{6.60} \\
\ours  \multirow{-11}{*}{Qwen3-4B} & \method{} (ours), $K{=}24$ & \textbf{9.72} & \textbf{13.58} & \textbf{2.83} & 4.30 & \textbf{3.65} & \underline{5.09} & \textbf{3.63} & \underline{4.98} & \textbf{4.24} & \underline{5.90} & \textbf{4.81} & \textbf{6.77} \\
\bottomrule
\end{tabular}}
\caption{\textbf{Speed-up and accepted length on Spec-Bench.} As \cref{tab:main}, on the five categories of Spec-Bench~\citep{xia2024specbench}, temperature 0.}
\label{tab:gridspec}
\end{table*}

\begin{table}[!htb]
\centering\small
\setlength{\tabcolsep}{3pt}
\resizebox{\linewidth}{!}{%
\begin{tabular}{@{}lccccc@{}}
\toprule
Tokens per target pass & Transl. & Summ. & QA & Math & RAG \\
\midrule
8B, $K{=}16$, tree & 3.93 & 4.07 & 3.93 & 9.99 & 4.72 \\
\ours 8B, $K{=}16$, \method & \textbf{4.52} & \textbf{4.96} & \textbf{4.65} & \textbf{12.16} & \textbf{5.79} \\
\midrule
4B, $K{=}16$, tree & 3.83 & 4.24 & 4.15 & 10.09 & 4.75 \\
\ours 4B, $K{=}16$, \method & \textbf{4.43} & \textbf{5.18} & \textbf{5.02} & \textbf{12.41} & \textbf{6.00} \\
\midrule
8B, $K{=}32$, tree & 4.12 & 4.20 & 4.10 & 10.70 & 4.72 \\
\ours 8B, $K{=}32$, \method & \textbf{4.82} & \textbf{5.27} & \textbf{5.03} & \textbf{14.94} & \textbf{6.07} \\
\bottomrule
\end{tabular}}
\caption{\textbf{The gain in accepted length holds across task types.} Spec-Bench categories, 80 prompts each, temperature 0, mean of three seeds (standard deviation at most 0.08). The $K{=}16$ drafters are the released checkpoints.}
\label{tab:spec}
\end{table}

\begin{table}[!htb]
\centering\small
\setlength{\tabcolsep}{4pt}
\resizebox{\linewidth}{!}{%
\begin{tabular}{@{}llccc@{}}
\toprule
Target & Tokens per target pass, $K{=}24$ & GSM8K & HumanEval & MT-Bench \\
\midrule
Qwen3-8B & one-draft tree & 9.84{\scriptsize$\pm$0.02} & 7.76{\scriptsize$\pm$0.03} & 4.78{\scriptsize$\pm$0.02} \\
\ours & \method{} & \textbf{13.10}{\scriptsize$\pm$0.04} & \textbf{10.10}{\scriptsize$\pm$0.05} & \textbf{5.89}{\scriptsize$\pm$0.07} \\
 & gain & $+33.1$\% & $+30.2$\% & $+23.2$\% \\
\midrule
Qwen3-4B & one-draft tree & 9.79{\scriptsize$\pm$0.04} & 7.72{\scriptsize$\pm$0.02} & 4.86{\scriptsize$\pm$0.02} \\
\ours & \method{} & \textbf{13.30}{\scriptsize$\pm$0.05} & \textbf{10.27}{\scriptsize$\pm$0.04} & \textbf{6.07}{\scriptsize$\pm$0.04} \\
 & gain & $+35.9$\% & $+33.0$\% & $+24.9$\% \\
\bottomrule
\end{tabular}}
\caption{\textbf{The released drafters with 24-token blocks, no training.} Tokens committed per target pass on the full test sets, temperature 0, 128-node tree, $B{=}32$, mean and standard deviation over three seeds. The released 16-token checkpoints are run with a longer block; nothing is trained.}
\label{tab:k24}
\end{table}

\begin{table*}[!htb]
\centering\small
\setlength{\tabcolsep}{5pt}
\begin{tabular}{@{}llcccccccc@{}}
\toprule
 & & \multicolumn{2}{c}{GSM8K} & \multicolumn{2}{c}{HumanEval} & \multicolumn{2}{c}{MT-Bench} & \multicolumn{2}{c}{Mean} \\
Target & Method & $\times$ & $\tau$ & $\times$ & $\tau$ & $\times$ & $\tau$ & $\times$ & $\tau$ \\
\midrule
Qwen3-8B & Domino~\citep{domino} & 6.80{\scriptsize$\pm$0.05} & 9.37 & 5.42{\scriptsize$\pm$0.12} & 7.19 & 2.93{\scriptsize$\pm$0.01} & 3.96 & 5.05{\scriptsize$\pm$0.06} & 6.84 \\
 & TreeFlash~\citep{treeflash} & 6.64{\scriptsize$\pm$0.06} & 9.35 & 6.77{\scriptsize$\pm$0.21} & 9.62 & 3.77{\scriptsize$\pm$0.05} & 5.28 & 5.73{\scriptsize$\pm$0.10} & 8.08 \\
 & DARTree~\citep{dartree} & 8.43{\scriptsize$\pm$0.02} & 12.49 & \underline{7.23}{\scriptsize$\pm$0.04} & \underline{10.24} & 4.19{\scriptsize$\pm$0.07} & \underline{6.01} & 6.62{\scriptsize$\pm$0.03} & 9.58 \\
 & FlashMap~\citep{flashmap} & 5.46{\scriptsize$\pm$0.08} & 7.77 & 4.12{\scriptsize$\pm$0.02} & 5.79 & 2.38{\scriptsize$\pm$0.03} & 3.36 & 3.99{\scriptsize$\pm$0.02} & 5.64 \\
\ours  & \method{} (ours), $K{=}16$ & 8.49{\scriptsize$\pm$0.12} & 12.10 & 7.10{\scriptsize$\pm$0.03} & 9.97 & \underline{4.33}{\scriptsize$\pm$0.15} & 5.94 & 6.64{\scriptsize$\pm$0.03} & 9.34 \\
\ours  & \method{} (ours), $K{=}24$ & \underline{8.96}{\scriptsize$\pm$0.10} & \underline{13.10} & 7.05{\scriptsize$\pm$0.07} & 10.15 & 4.19{\scriptsize$\pm$0.14} & 5.88 & \underline{6.73}{\scriptsize$\pm$0.04} & \underline{9.71} \\
\ours  & \method{} (ours), 32-token drafter & \textbf{9.95}{\scriptsize$\pm$0.11} & \textbf{14.85} & \textbf{7.63}{\scriptsize$\pm$0.05} & \textbf{11.16} & \textbf{4.42}{\scriptsize$\pm$0.16} & \textbf{6.31} & \textbf{7.33}{\scriptsize$\pm$0.04} & \textbf{10.77} \\
\midrule
Qwen3-4B & Domino~\citep{domino} & 6.63{\scriptsize$\pm$0.06} & 9.21 & 4.98{\scriptsize$\pm$0.03} & 6.81 & 2.83{\scriptsize$\pm$0.01} & 3.84 & 4.81{\scriptsize$\pm$0.01} & 6.62 \\
 & TreeFlash~\citep{treeflash} & 6.65{\scriptsize$\pm$0.06} & 9.28 & 6.77{\scriptsize$\pm$0.12} & 9.50 & 3.78{\scriptsize$\pm$0.08} & 5.29 & 5.73{\scriptsize$\pm$0.09} & 8.02 \\
 & DARTree~\citep{dartree} & 8.30{\scriptsize$\pm$0.06} & \underline{12.33} & 6.77{\scriptsize$\pm$0.03} & 9.68 & 4.12{\scriptsize$\pm$0.03} & 5.95 & 6.39{\scriptsize$\pm$0.01} & 9.32 \\
 & FlashMap~\citep{flashmap} & 5.37{\scriptsize$\pm$0.02} & 7.69 & 4.03{\scriptsize$\pm$0.02} & 5.73 & 2.33{\scriptsize$\pm$0.01} & 3.33 & 3.91{\scriptsize$\pm$0.01} & 5.58 \\
\ours  & \method{} (ours), $K{=}16$ & \underline{8.75}{\scriptsize$\pm$0.24} & 12.15 & \underline{7.23}{\scriptsize$\pm$0.22} & \underline{9.90} & \textbf{4.49}{\scriptsize$\pm$0.14} & \textbf{6.14} & \underline{6.82}{\scriptsize$\pm$0.20} & \underline{9.40} \\
\ours  & \method{} (ours), $K{=}24$ & \textbf{9.33}{\scriptsize$\pm$0.26} & \textbf{13.31} & \textbf{7.33}{\scriptsize$\pm$0.22} & \textbf{10.29} & \underline{4.33}{\scriptsize$\pm$0.10} & \underline{6.08} & \textbf{7.00}{\scriptsize$\pm$0.19} & \textbf{9.90} \\
\bottomrule
\end{tabular}
\caption{\textbf{On the full test sets \method{} keeps the highest speed-up.} As \cref{tab:main}, on all 1{,}319 GSM8K problems, all 164 HumanEval problems and the 80 MT-Bench prompts; temperature 0, all methods on one node, baselines with their released settings, mean and standard deviation over three runs. Bold: best; underlined: second.}
\label{tab:fullsets}
\end{table*}

\paragraph{Configuration, variance and memory.} The block length, the number of written prefixes $B{=}32$ and the single writing iteration are the best of a search on 80 GSM8K and 80 HumanEval prompts disjoint from the 80 evaluated ones of each benchmark; $B{=}64$ and a second writing iteration are slower there. Speed is measured as wall time in one process together with the target alone, one run per seed. The 32 copies of the second call add less than 0.1\,GB of memory: peak GPU memory is 17.3\,GB for \method{} and for the one-draft tree on Qwen3-8B, against 16.9 for the target alone, and 9.3 against 9.1 on Qwen3-4B.

The 32-token drafter is the released 16-token drafter fine-tuned for 2{,}000 steps (learning rate $10^{-5}$) with the cross-entropy of the target's greedy text over blocks of 32; it sees no written token in training. We also ask whether training and writing add up for the 16-token drafter, and they do. Fine-tuned for 2{,}000 steps with prefixes written during training, it accepts 9.16 tokens per round against 8.67 for the released drafter on 80 prompts per benchmark and is $1.05\pm0.02$ times as fast under \method{} (three runs). Without writing, the fine-tuned drafter accepts 7.01 tokens. Thus, written prefixes contribute more than training does.

\paragraph{Exactness.} \Method{} changes only which candidates are verified, so the decoded text must equal the target's, and we check this on the full GSM8K and HumanEval sets. With the released drafter of Qwen3-8B, in 32-bit arithmetic, the decoded text equals the target's greedy decoding on 1{,}481 of the 1{,}483 GSM8K and HumanEval prompts; on the other two it equals the text of the one-draft tree, which differs from greedy decoding at a numerical tie in the target. With the drafter of Qwen3-4B the decoded text equals the target's greedy decoding on all 1{,}483 GSM8K and HumanEval prompts. With the 32-token drafter it does on 1{,}482; on the other one the one-draft tree decodes the same text as \method{}. Thus, every difference from greedy decoding is shared with the one-draft tree, and the writes themselves change no output.

\paragraph{Noise in the unwritten positions.} The two settings of \method{} reset the unwritten positions differently: under a tree they keep the noise $x_0$ of the first call, and in generation they draw fresh noise. We test in speculative decoding whether this choice matters. Resetting the unwritten positions to fresh noise in place of $x_0$ commits 11.82 against 11.34 tokens per target pass on GSM8K and 9.08 against 9.21 on HumanEval with the released drafter, and 12.97 against 13.39 and 9.94 against 9.93 with the 32-token drafter (Qwen3-8B, $B{=}16$, temperature 0, tokens written at the separate time $u{=}0.95$ of \cref{tab:sens}). The difference has no consistent sign, and the two settings of \method{} therefore run the same operation.

\paragraph{Variants in other settings.} The three numbers of each setting are for GSM8K / HumanEval / MT-Bench in this order. With a 128-node tree EAGLE-3 commits 4.01 / 3.96 / 3.29 tokens on Qwen3-8B and 4.07 / 3.71 / 3.48 on Qwen3-4B at temperature 0. The tree from 32 noise draws commits 11.04 / 8.43 / 5.18 tokens on Qwen3-4B at temperature 0; in every setting, the standard deviation of this tree over three seeds is at most 0.10.

\begin{algorithm}[h]
\caption{\Method{} between two calls}
\label{alg:sw}
\begin{algorithmic}[1]\small
\REQUIRE noise $x_0$, context $c$, flow map $X_{0,1}$
\STATE $\hat q^{(\emptyset)}\leftarrow X_{0,1}(x_0)$
\STATE \textbf{Verified writing} (tree size $N$, prefixes $B$)
\STATE $W\leftarrow\{\emptyset\}\cup\operatorname*{top\text{-}\mathit{B}}_{a}\prod_{i\le|a|}\hat q^{(\emptyset)}_i(a_i)$
\STATE $\hat q^{(a)}\leftarrow X_{0,1}\big(\tilde x(a)\big)$ for all $a\in W$, one batch \COMMENT{\cref{eq:write}}
\STATE $s_W(a_{1:j})\leftarrow\prod_{i\le j}\hat q^{(w(a_{<i}))}_i(a_i)$ \COMMENT{\cref{eq:children}}
\STATE $\mathcal T\leftarrow\operatorname*{top\text{-}\mathit{N}}_{a}\,s_W(a)$
\STATE $A\leftarrow\max\{d: a_{1:d}\in\mathcal T,\ a_{1:d}=y_{1:d}\}$
\STATE commit $(a_{1:A},\,y_{A+1})$
\STATE \textbf{Learned writing} ($n$ calls, policy $\pi_\theta$)
\STATE $x\leftarrow x_0$, $U\leftarrow[K]$
\FOR{$i=1,\dots,n$}
  \STATE $\hat q\leftarrow X_{0,1}(x)$
  \STATE $S\sim\pi_\theta(\cdot\mid x)$, $S\subseteq U$, $|S|=m$ \COMMENT{\cref{eq:pl}}
  \STATE $a_k\sim\hat q_k$ for $k\in S$; \ $U\leftarrow U\setminus S$
  \STATE $x^k\leftarrow e_{a_k}$ for $k\notin U$; \ $x^k\leftarrow\epsilon^k\sim\mathcal N(0,I_V)$ for $k\in U$
\ENDFOR
\STATE $\theta\leftarrow\theta+\eta\,\hat A(\omega)\,\nabla_\theta\log p_\theta(\omega)$ \COMMENT{training only}
\end{algorithmic}
\end{algorithm}

\begin{figure}[!htb]
\centering
\resizebox{\linewidth}{!}{%
\begin{tikzpicture}
\begin{axis}[width=0.78\linewidth,height=3.6cm,xlabel={Share of the drafter's own prediction kept in the unwritten positions},ylabel={Tokens per target pass},
xmin=-0.05,xmax=1.05,ymin=6.5,ymax=15,xtick={0,0.25,0.5,0.75,1},xticklabels={0,25\%,50\%,75\%,100\%},
legend style={font=\scriptsize,at={(0.98,0.98)},anchor=north east,draw=none,fill=none},label style={font=\small},tick label style={font=\scriptsize},
grid=major,grid style={gray!20}]
\addplot[wr,very thick,mark=*,error bars/.cd,y dir=both,y explicit] coordinates {(0,14.60) +- (0,0.12) (0.25,13.65) +- (0,0.06) (0.5,11.40) +- (0,0.09) (0.75,10.69) +- (0,0.15) (1,10.48) +- (0,0.13)};
\addlegendentry{GSM8K}
\addplot[sf,very thick,mark=square*,error bars/.cd,y dir=both,y explicit] coordinates {(0,10.81) +- (0,0.01) (0.25,10.25) +- (0,0.08) (0.5,8.57) +- (0,0.05) (0.75,7.81) +- (0,0.06) (1,7.55) +- (0,0.02)};
\addlegendentry{HumanEval}
\addplot[wr,dashed,domain=-0.05:1.05] {10.58};
\addplot[sf,dashed,domain=-0.05:1.05] {8.10};
\end{axis}
\end{tikzpicture}}
\caption{\textbf{Keeping the soft prediction in the unwritten positions shortens the accepted length.} The same prefixes are written into the second call; only the content of the remaining positions varies from reset (0) to the drafter's own soft prediction (100\%). The accepted length falls monotonically and ends below the first draft (dashed). Qwen3-8B, 32-token block, 80 prompts; the prefixes are written at time 0.95, where the content of the other positions can be varied, and the write of \cref{eq:write} gives 14.94 and 10.98. Mean and standard deviation over three seeds.}
\label{fig:dose}
\end{figure}
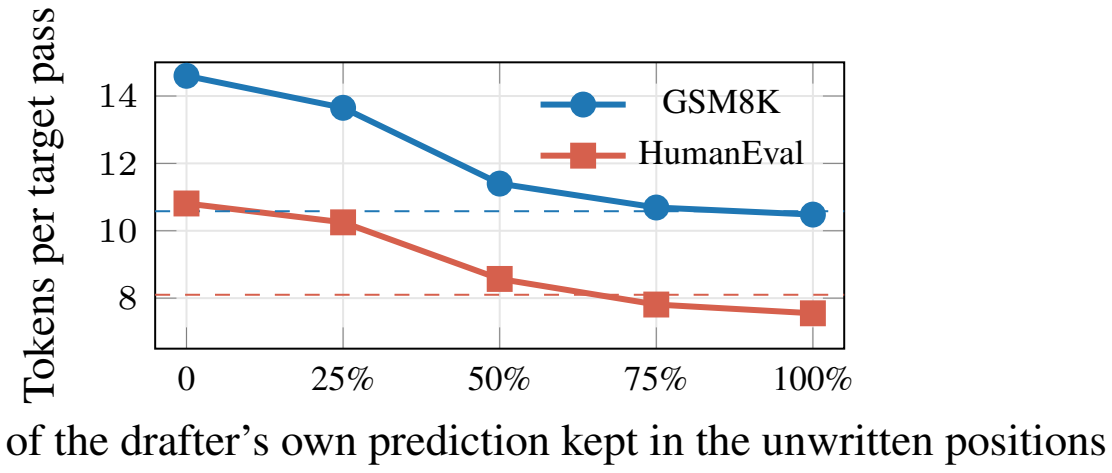

\paragraph{Reading a copy.} Every written prefix has its own copy of the state, and this paragraph states how a copy is read to give the children of the tree. On the eight positions after its prefix, a copy is read over the whole vocabulary, so that the children of a branch are its own. On later positions, which a 128-node tree rarely reaches from that prefix, the copy only re-ranks the candidates of the first draft, which is faster than a read over the whole vocabulary.

\begin{table}[!htb]
\centering\small
\setlength{\tabcolsep}{3.5pt}
\resizebox{\linewidth}{!}{%
\begin{tabular}{@{}lccc@{}}
\toprule
Qwen3-8B, tokens/s & GSM8K & HumanEval & MT-Bench \\
\midrule
Target alone & 34 & 34 & 35 \\
FlashMap, one call, one chain~\citep{flashmap} & 188 & 138 & 83 \\
FlashMap, two calls, one chain~\citep{flashmap} & 188 & 139 & 79 \\
\ours \method{}, $K{=}16$ & \underline{306} & \underline{247} & \underline{151} \\
\ours \method{}, $K{=}32$ & \textbf{359} & \textbf{267} & \textbf{158} \\
\ours \quad speed-up over the target & 10.5$\times$ & 7.8$\times$ & 4.6$\times$ \\
\midrule
Qwen3-4B, tokens/s & & & \\
\midrule
Target alone & 35 & 35 & 35 \\
FlashMap, one call & 185 & 140 & 82 \\
FlashMap, two calls & 186 & 139 & 78 \\
\ours \method{}, $K{=}16$ & \underline{310} & \underline{251} & \textbf{160} \\
\ours \method{}, $K{=}24$ & \textbf{335} & \textbf{257} & \underline{156} \\
\bottomrule
\end{tabular}}
\caption{\textbf{End-to-end decoding speed.} One H100, 80 prompts, temperature 0, mean of three seeds. Both chains are the drafter's released decoding loop, and all rows of a target run in one process. Speeds are tokens over the wall time of the whole decoding. $K{=}16$ and $K{=}24$ use the released checkpoints with no training; $K{=}32$ uses the 32-token drafter.}
\label{tab:speed}
\end{table}

\paragraph{Speed, a second round, and noise draws.} With 32-token blocks \method{} is up to 10.5 times as fast as the target alone (\cref{tab:speed}). The first extension is a second round of 32 written prefixes, chosen from the tree of the first. It commits 17.00, 12.56 and 6.83 tokens with the 32-token drafter against 14.85, 11.16 and 6.27 in the same runs, at a 3 to 7\% lower speed. The second extension is several noise draws: a tree merged from four draws accepts 3 to 6\% more tokens than the one-draft tree on the full sets.

\begin{table}[!htb]
\centering\small
\setlength{\tabcolsep}{4pt}
\resizebox{\linewidth}{!}{%
\begin{tabular}{@{}lccc@{}}
\toprule
Tokens per target pass & GSM8K & HumanEval & MT-Bench \\
\midrule
Tree & 9.94 & 8.04 & 4.88 \\
32 noise draws, no write & 11.06 & 8.51 & 5.14 \\
$B{=}8$ & 11.34 & 9.33 & 5.61 \\
$B{=}16$ & 11.79 & 9.68 & 5.81 \\
$B{=}32$ & \underline{12.10} & \underline{9.95} & \underline{5.99} \\
$B{=}64$ & \textbf{12.33} & \textbf{10.13} & \textbf{6.02} \\
\midrule
Gain at $N{=}32$ nodes & $+14.8$\% & $+16.5$\% & $+14.9$\% \\
Gain at $N{=}64$ & $+18.9$\% & $+21.3$\% & $+18.3$\% \\
Gain at $N{=}128$ & $\boldsymbol{+21.7}$\% & \underline{$+23.8$}\% & $\boldsymbol{+22.7}$\% \\
Gain at $N{=}256$ & \underline{$+20.8$}\% & $\boldsymbol{+24.4}$\% & \underline{$+21.5$}\% \\
\midrule
$u{=}0.5$ & 12.23 & 9.91 & 6.05 \\
$u{=}0.8$ & 11.93 & 9.64 & 5.85 \\
$u{=}0.95$ & 12.30 & 9.79 & 5.93 \\
$u{=}0.99$ & 12.25 & 9.76 & 5.96 \\
\method{} (\cref{eq:write}) & 12.17 & 9.80 & 6.01 \\
\bottomrule
\end{tabular}}
\caption{\textbf{Sensitivity on the released drafter.} Qwen3-8B, $K{=}16$, temperature 0. Top: a tree merged from 32 noise draws of one batched call, and the number of written prefixes $B$; a batch of $B$ copies costs what $B$ noise draws cost. Middle: gain of \method{} over the tree of the same size $N$, with $B{=}8$, 16, 32 and 32. Top and middle: full test sets, mean of three seeds (standard deviation at most 0.08 tokens). Bottom, 80 prompts: prefixes written at a separate time $u$, with the unwritten positions moved to the uninformative state at that time and a jump from $u$, compared with \cref{eq:write}. Bold: best; underlined: second, in the top two groups.}
\label{tab:sens}
\end{table}

\begin{table}[t]
\centering\small
\setlength{\tabcolsep}{4pt}
\resizebox{\linewidth}{!}{%
\begin{tabular}{@{}lccc@{}}
\toprule
Calls & GSM8K & HumanEval & MT-Bench \\
\midrule
\multicolumn{4}{@{}l}{\emph{Qwen3-8B, tokens committed per target pass}}\\
1 & 9.84 & \textbf{8.07} & \textbf{4.74} \\
2 & 9.74 & \underline{7.64} & \underline{4.54} \\
4 & 10.04 & 7.53 & 4.48 \\
\multicolumn{4}{@{}l}{\emph{Change against one call (95\% interval)}}\\
2 & $-1.0$ {\scriptsize[$-3.6$, $+1.6$]} & $-5.4$ {\scriptsize[$-10.6$, $-1.4$]} & $-4.2$ {\scriptsize[$-5.6$, $-2.7$]} \\
4 & $+2.1$ {\scriptsize[$-0.1$, $+4.3$]} & $-6.7$ {\scriptsize[$-11.6$, $-3.0$]} & $-5.5$ {\scriptsize[$-7.1$, $-3.8$]} \\
\midrule
\multicolumn{4}{@{}l}{\emph{Qwen3-4B, tokens committed per target pass}}\\
1 & \textbf{9.88} & \textbf{7.70} & \textbf{4.99} \\
2 & 9.76 & 7.65 & 4.73 \\
\bottomrule
\end{tabular}}
\caption{\textbf{More calls do not give the tree more accepted tokens.} Released FlashMap drafters, 128-node tree, temperature 0. Changes are in percent with paired bootstrap intervals over prompts. On Qwen3-8B the decoding speed on GSM8K falls by 15\% with two calls and by 31\% with four. One seed, 80 prompts.}
\label{tab:jumps}
\end{table}

\paragraph{Choice of the written prefixes.} \Method{} writes the $B{=}32$ most probable prefixes, and we ask how much a better selector of prefixes could add. On held-out greedy text we replay single rounds and replace these prefixes by the prefixes of the target's own path that lie among the 128, 512 or 2{,}048 most probable ones, filled up with the most probable others. Over three seeds the accepted length of the 128-node tree rises by 3 to 5\%, 6\% and 7\% for the released drafter and by 4 to 5\%, 7\% and 9 to 10\% for the 32-token drafter. Because this choice uses the target's own path, these gains are an upper bound for any selector of prefixes.

\paragraph{Further tables.} \Cref{tab:need} asks what a position needs in order to agree with the target. With only the features at the block start, a position of a 32-token block is right 30\% of the time, and writing the true earlier tokens lifts this to 78\%, although the drafter was never trained on written tokens. Thus, a position lacks the earlier tokens of its own block and not knowledge of the target. \Cref{tab:speed} lists the decoding speed for both targets, \cref{tab:reads} shows the sets of positions at which tokens can be written, and \cref{tab:sens} gives the sensitivity to the number of written prefixes and, on 80 prompts, to the write time.

\begin{table}[!htb]
\centering\small
\setlength{\tabcolsep}{5pt}
\resizebox{\linewidth}{!}{%
\begin{tabular}{@{}lcc@{}}
\toprule
A position is given & $K{=}16$ & $K{=}32$ \\
\midrule
features at the block start only & 0.46 & 0.30 \\
+ the previous token written & 0.73 & 0.65 \\
+ the whole prefix written & \underline{0.81} & \underline{0.78} \\
+ target features of the prefix & \textbf{0.87} & \textbf{0.87} \\
\bottomrule
\end{tabular}}
\caption{\textbf{A position lacks the block's own earlier tokens, not knowledge of the target.} Top-1 agreement with the target's greedy token, averaged over the positions of a block, when true earlier tokens are written into the state of the released drafter ($K{=}16$) and of the 32-token drafter ($K{=}32$), neither trained on written tokens. Bold: best; underlined: second.}
\label{tab:need}
\end{table}

\begin{table}[!htb]
\centering\small
\setlength{\tabcolsep}{5pt}
\resizebox{\linewidth}{!}{%
\begin{tabular}{@{}lcc@{}}
\toprule
True tokens written at & $K{=}16$ & $K{=}32$ \\
\midrule
the first 4 positions & 0.39 $\to$ 0.47 & 0.25 $\to$ 0.29 \\
the first half & 0.31 $\to$ 0.54 & 0.14 $\to$ 0.34 \\
the last half & 0.64 $\to$ 0.78 & 0.49 $\to$ 0.60 \\
the middle half & 0.51 $\to$ 0.77 & 0.37 $\to$ 0.62 \\
a random 25\% of the positions & 0.48 $\to$ 0.75 & 0.32 $\to$ 0.71 \\
every second position & 0.46 $\to$ 0.91 & 0.30 $\to$ 0.90 \\
\bottomrule
\end{tabular}}
\caption{\textbf{The drafter infills around tokens written anywhere in the block.} Agreement with the target on the positions that are \emph{not} written, with one call $\to$ after writing, for the released drafter ($K{=}16$) and the 32-token drafter ($K{=}32$), neither trained on written tokens.}
\label{tab:reads}
\end{table}

\begin{table}[!htb]
\centering\small
\setlength{\tabcolsep}{4pt}
\resizebox{\linewidth}{!}{%
\begin{tabular}{@{}llcccc@{}}
\toprule
 & & \multicolumn{2}{c}{first choice written} & \multicolumn{2}{c}{second choice written} \\
Drafter & Position & one call & written & one call & written \\
\midrule
$K{=}16$ & 1 & 80.5{\scriptsize$\pm$0.3} & \textbf{86.2}{\scriptsize$\pm$0.3} & 36.9{\scriptsize$\pm$1.3} & \textbf{61.8}{\scriptsize$\pm$2.7} \\
 & 2 & 73.0{\scriptsize$\pm$1.9} & \textbf{81.3}{\scriptsize$\pm$1.7} & 34.1{\scriptsize$\pm$0.2} & \textbf{58.6}{\scriptsize$\pm$3.8} \\
 & 4 & 61.3{\scriptsize$\pm$1.2} & \textbf{71.1}{\scriptsize$\pm$1.0} & 25.1{\scriptsize$\pm$1.8} & \textbf{48.9}{\scriptsize$\pm$2.2} \\
 & 8 & 45.5{\scriptsize$\pm$1.3} & \textbf{54.2}{\scriptsize$\pm$2.1} & 20.4{\scriptsize$\pm$0.6} & \textbf{39.2}{\scriptsize$\pm$0.2} \\
\midrule
$K{=}32$ & 1 & 81.0{\scriptsize$\pm$1.2} & \textbf{85.5}{\scriptsize$\pm$0.8} & 29.7{\scriptsize$\pm$2.0} & \textbf{53.4}{\scriptsize$\pm$3.0} \\
 & 2 & 72.6{\scriptsize$\pm$1.3} & \textbf{81.1}{\scriptsize$\pm$1.2} & 21.9{\scriptsize$\pm$1.3} & \textbf{46.3}{\scriptsize$\pm$2.4} \\
 & 4 & 62.3{\scriptsize$\pm$1.6} & \textbf{70.7}{\scriptsize$\pm$0.8} & 20.1{\scriptsize$\pm$0.6} & \textbf{41.5}{\scriptsize$\pm$0.9} \\
 & 8 & 44.7{\scriptsize$\pm$2.0} & \textbf{56.3}{\scriptsize$\pm$1.6} & 15.2{\scriptsize$\pm$0.7} & \textbf{33.4}{\scriptsize$\pm$1.6} \\
\bottomrule
\end{tabular}}
\caption{\textbf{The position after a hypothesis, numbers of \cref{fig:hyp}.} The positions before the given one hold the text, the given position holds the drafter's first or second candidate, and the table reports how often the drafter's first choice at the next position is the token the target writes after that hypothesis (\%). ``One call'' reads the next position from the draft that all branches share. The released drafter ($K{=}16$) and the 32-token drafter ($K{=}32$), neither trained on written tokens; 480 blocks, mean $\pm$ SD over three seeds. With the drafter of Qwen3-4B the first-position numbers are 79.1 and 84.5 after the first choice and 36.6 and 60.3 after the second.}
\label{tab:hyp}
\end{table}

\begin{table*}[t]
\centering\scriptsize
\setlength{\tabcolsep}{4pt}
\begin{tabular}{@{}p{0.24\linewidth}p{0.74\linewidth}@{}}
\toprule
\multicolumn{2}{@{}p{\linewidth}@{}}{\emph{Context:} \texttt{\ldots ng number directly gives the radius.\textbackslash{}n- **Cartesian Conversion**: Using}}\\
\quad written: \texttt{\textvisiblespace{}\textasciigrave{}} ($p{=}0.71$) & \\
\qquad target continues & \textcolor{black}{\textbf{\texttt{math}}} \textcolor{black}{\textbf{\texttt{.cos}}} \textcolor{black}{\textbf{\texttt{(angle}}} \textcolor{black}{\textbf{\texttt{)\textasciigrave{}}}} \textcolor{black}{\textbf{\texttt{\textvisiblespace{}and}}} \textcolor{black}{\textbf{\texttt{\textvisiblespace{}\textasciigrave{}}}} \textcolor{black}{\textbf{\texttt{math}}}\\
\qquad one-call draft & \textcolor{black!45}{\texttt{on}} \textcolor{black!45}{\texttt{\textvisiblespace{}and}} \textcolor{black!45}{\texttt{,}} \textcolor{black!45}{\texttt{\textvisiblespace{}we}} \textcolor{black!45}{\texttt{\textvisiblespace{}convert}} \textcolor{black!45}{\texttt{)\textasciigrave{}}} \textcolor{black!45}{\texttt{\textvisiblespace{}convert}}\\
\qquad draft with the token written & \textcolor{wr}{\textbf{\texttt{math}}} \textcolor{wr}{\textbf{\texttt{.cos}}} \textcolor{wr}{\textbf{\texttt{(angle}}} \textcolor{wr}{\textbf{\texttt{)\textasciigrave{}}}} \textcolor{wr}{\textbf{\texttt{\textvisiblespace{}and}}} \textcolor{wr}{\textbf{\texttt{\textvisiblespace{}\textasciigrave{}}}} \textcolor{black!45}{\texttt{\textasciigrave{}}}\\
\quad written: \texttt{\textvisiblespace{}trig} ($p{=}0.23$) & \\
\qquad target continues & \textcolor{black}{\textbf{\texttt{on}}} \textcolor{black}{\textbf{\texttt{ometry}}} \textcolor{black}{\textbf{\texttt{,}}} \textcolor{black}{\textbf{\texttt{\textvisiblespace{}we}}} \textcolor{black}{\textbf{\texttt{\textvisiblespace{}convert}}} \textcolor{black}{\textbf{\texttt{\textvisiblespace{}polar}}} \textcolor{black}{\textbf{\texttt{\textvisiblespace{}coordinates}}}\\
\qquad one-call draft & \textcolor{sf}{\textbf{\texttt{on}}} \textcolor{black!45}{\texttt{\textvisiblespace{}and}} \textcolor{black!45}{\texttt{,}} \textcolor{black!45}{\texttt{\textvisiblespace{}we}} \textcolor{black!45}{\texttt{\textvisiblespace{}convert}} \textcolor{black!45}{\texttt{)\textasciigrave{}}} \textcolor{black!45}{\texttt{\textvisiblespace{}convert}}\\
\qquad draft with the token written & \textcolor{wr}{\textbf{\texttt{on}}} \textcolor{wr}{\textbf{\texttt{ometry}}} \textcolor{wr}{\textbf{\texttt{,}}} \textcolor{wr}{\textbf{\texttt{\textvisiblespace{}we}}} \textcolor{wr}{\textbf{\texttt{\textvisiblespace{}convert}}} \textcolor{black!45}{\texttt{\textvisiblespace{}the}} \textcolor{black!45}{\texttt{\textvisiblespace{}Cartesian}}\\
\midrule
\multicolumn{2}{@{}p{\linewidth}@{}}{\emph{Context:} \texttt{\ldots Page\textless{}/h1\textgreater{}\textbackslash{}n\textless{}/body\textgreater{}\textbackslash{}n\textasciigrave{};\textbackslash{}n\textbackslash{}nconst result = convertHTMLToCSSWithUniqueClasses}}\\
\quad written: \texttt{(html} ($p{=}0.56$) & \\
\qquad target continues & \textcolor{black}{\textbf{\texttt{String}}} \textcolor{black}{\textbf{\texttt{);\textbackslash{}n}}} \textcolor{black}{\textbf{\texttt{console}}} \textcolor{black}{\textbf{\texttt{.log}}} \textcolor{black}{\textbf{\texttt{(''}}} \textcolor{black}{\textbf{\texttt{Generated}}} \textcolor{black}{\textbf{\texttt{\textvisiblespace{}CSS}}}\\
\qquad one-call draft & \textcolor{black!45}{\texttt{HTML}} \textcolor{black!45}{\texttt{);\textbackslash{}n}} \textcolor{black!45}{\texttt{console}} \textcolor{black!45}{\texttt{.log}} \textcolor{black!45}{\texttt{(''}} \textcolor{black!45}{\texttt{CSS}} \textcolor{black!45}{\texttt{CSS}}\\
\qquad draft with the token written & \textcolor{wr}{\textbf{\texttt{String}}} \textcolor{wr}{\textbf{\texttt{);\textbackslash{}n}}} \textcolor{wr}{\textbf{\texttt{console}}} \textcolor{wr}{\textbf{\texttt{.log}}} \textcolor{wr}{\textbf{\texttt{(''}}} \textcolor{black!45}{\texttt{CSS}} \textcolor{black!45}{\texttt{:'',}}\\
\quad written: \texttt{With} ($p{=}0.34$) & \\
\qquad target continues & \textcolor{black}{\textbf{\texttt{Unique}}} \textcolor{black}{\textbf{\texttt{Classes}}} \textcolor{black}{\textbf{\texttt{(html}}} \textcolor{black}{\textbf{\texttt{String}}} \textcolor{black}{\textbf{\texttt{);\textbackslash{}n}}} \textcolor{black}{\textbf{\texttt{console}}} \textcolor{black}{\textbf{\texttt{.log}}}\\
\qquad one-call draft & \textcolor{black!45}{\texttt{HTML}} \textcolor{black!45}{\texttt{);\textbackslash{}n}} \textcolor{black!45}{\texttt{console}} \textcolor{black!45}{\texttt{.log}} \textcolor{black!45}{\texttt{(''}} \textcolor{black!45}{\texttt{CSS}} \textcolor{black!45}{\texttt{CSS}}\\
\qquad draft with the token written & \textcolor{wr}{\textbf{\texttt{Unique}}} \textcolor{wr}{\textbf{\texttt{Classes}}} \textcolor{wr}{\textbf{\texttt{(html}}} \textcolor{wr}{\textbf{\texttt{String}}} \textcolor{wr}{\textbf{\texttt{);\textbackslash{}n}}} \textcolor{wr}{\textbf{\texttt{console}}} \textcolor{black!45}{\texttt{(''}}\\
\midrule
\multicolumn{2}{@{}p{\linewidth}@{}}{\emph{Context:} \texttt{\ldots st updatedHTML = doc.body.innerHTML;\textbackslash{}n    return \{\textbackslash{}n        css,\textbackslash{}n       }}\\
\quad written: \texttt{\textvisiblespace{}updated} ($p{=}0.91$) & \\
\qquad target continues & \textcolor{black}{\textbf{\texttt{HTML}}} \textcolor{black}{\textbf{\texttt{\textbackslash{}n}}} \textcolor{black}{\textbf{\texttt{\textvisiblespace{}\textvisiblespace{}\textvisiblespace{}}}} \textcolor{black}{\textbf{\texttt{\textvisiblespace{}\};\textbackslash{}n}}} \textcolor{black}{\textbf{\texttt{\}\textbackslash{}n\textbackslash{}n}}} \textcolor{black}{\textbf{\texttt{//}}} \textcolor{black}{\textbf{\texttt{\textvisiblespace{}Example}}}\\
\qquad one-call draft & \textcolor{sf}{\textbf{\texttt{HTML}}} \textcolor{black!45}{\texttt{:}} \textcolor{black!45}{\texttt{\textvisiblespace{}\textvisiblespace{}\textvisiblespace{}}} \textcolor{black!45}{\texttt{\textvisiblespace{}\};\textbackslash{}n}} \textcolor{black!45}{\texttt{\}\textbackslash{}n}} \textcolor{black!45}{\texttt{//}} \textcolor{black!45}{\texttt{//}}\\
\qquad draft with the token written & \textcolor{wr}{\textbf{\texttt{HTML}}} \textcolor{wr}{\textbf{\texttt{\textbackslash{}n}}} \textcolor{wr}{\textbf{\texttt{\textvisiblespace{}\textvisiblespace{}\textvisiblespace{}}}} \textcolor{wr}{\textbf{\texttt{\textvisiblespace{}\};\textbackslash{}n}}} \textcolor{black!45}{\texttt{\}\textbackslash{}n}} \textcolor{black!45}{\texttt{//}} \textcolor{black!45}{\texttt{\}\textbackslash{}n\textbackslash{}n}}\\
\quad written: \texttt{\textvisiblespace{}html} ($p{=}0.07$) & \\
\qquad target continues & \textcolor{black}{\textbf{\texttt{:}}} \textcolor{black}{\textbf{\texttt{\textvisiblespace{}updated}}} \textcolor{black}{\textbf{\texttt{HTML}}} \textcolor{black}{\textbf{\texttt{\textbackslash{}n}}} \textcolor{black}{\textbf{\texttt{\textvisiblespace{}\textvisiblespace{}\textvisiblespace{}}}} \textcolor{black}{\textbf{\texttt{\textvisiblespace{}\};\textbackslash{}n}}} \textcolor{black}{\textbf{\texttt{\}\textbackslash{}n\textbackslash{}n}}}\\
\qquad one-call draft & \textcolor{black!45}{\texttt{HTML}} \textcolor{black!45}{\texttt{:}} \textcolor{black!45}{\texttt{\textvisiblespace{}\textvisiblespace{}\textvisiblespace{}}} \textcolor{black!45}{\texttt{\textvisiblespace{}\};\textbackslash{}n}} \textcolor{black!45}{\texttt{\}\textbackslash{}n}} \textcolor{black!45}{\texttt{//}} \textcolor{black!45}{\texttt{//}}\\
\qquad draft with the token written & \textcolor{wr}{\textbf{\texttt{:}}} \textcolor{wr}{\textbf{\texttt{\textvisiblespace{}updated}}} \textcolor{wr}{\textbf{\texttt{HTML}}} \textcolor{wr}{\textbf{\texttt{\textbackslash{}n}}} \textcolor{wr}{\textbf{\texttt{\textvisiblespace{}\textvisiblespace{}\textvisiblespace{}}}} \textcolor{wr}{\textbf{\texttt{\textvisiblespace{}\};\textbackslash{}n}}} \textcolor{wr}{\textbf{\texttt{\}\textbackslash{}n\textbackslash{}n}}}\\
\bottomrule
\end{tabular}
\caption{\textbf{Examples: the frozen drafter continues the branch that is written.} For a context from held-out target text, the drafter's first and second candidate for the next token are written into the state. The one-call draft is the same for both branches; with the candidate written, the draft follows that branch. Colored tokens agree with what the target writes after the candidate, up to the first disagreement. Released FlashMap drafter for Qwen3-8B, no training. The three examples are the first three, in data order, of the 15 among 800 blocks in which the second candidate has probability at least 0.05, both written drafts agree with the target for at least four tokens and the first draft for at most one after the second candidate; over all 800 blocks the draft after the second candidate agrees for 2.56 tokens when it is written and 1.69 in the first draft.}
\label{tab:examples}
\end{table*}

\begin{table}[!htb]
\centering
\small
\setlength{\tabcolsep}{4pt}
\resizebox{\linewidth}{!}{%
\begin{tabular}{lcc}
\toprule
Model of the block & $T{=}1$ & $T{=}0$\\
\midrule
One-call product & 3.01 & 2.75\\
2 / 4 / 8 groups, left to right & 2.40 / 1.75 / 1.27 & 2.08 / 1.48 / 1.06\\
2 / 4 / 8 groups, random order & 2.19 / 1.45 / 1.18 & 1.97 / 1.27 / 1.00\\
\ours Chain rule, left to right & \textbf{0.98} & \textbf{0.78}\\
\ours Chain rule, right to left & 1.09 & 0.94\\
\ours Chain rule, random orders & \underline{1.06} / 1.06 / 1.06 & \underline{0.89} / 0.92 / 0.91\\
\midrule
Target (floor) & 0.29 & 0.15\\
\bottomrule
\end{tabular}}
\caption{\textbf{The released drafter contains a joint model that its one call does not emit.} Nats per token of held-out target text (sampled at temperature $T$), Qwen3-8B, $K{=}16$, 480 blocks; ``one-call product'' multiplies the per-position distributions of one call; ``chain rule'' reads each position with the true tokens before it written into the state as in \cref{sec:method}, one position per call; ``$g$ groups'' writes the block in $g$ equal parts, one part per call. Over three seeds at $T{=}1$: product $3.02\pm0.02$, chain rule $0.99\pm0.02$, which recovers 74\% of the gap to the target (bootstrap over blocks, first seed: $[73, 77]$).}
\label{tab:joint}
\end{table}

\paragraph{Which input carries the token.} We ask through which of its inputs the drafter reads a written token. The drafter embeds a state twice: as the per-position likelihood $\ell_k$ and as a linear read-out weighted by the length of the jump. We remove one path at a time at the written positions. For this test we write at time $u{=}0.95$, where the two paths are separate and the chain rule, which reads each position with the true tokens before it written, gives 0.87. First, with the likelihood made uniform there, so that the token is visible only in the linear read-out at its trained weight, the chain rule gives 2.92 nats, close to the product of the one-call distributions: the conditioning is gone. Second, with the linear read-out of the written positions replaced by that of an unwritten position, it gives 0.87, the same as with both paths. Therefore, at $u{=}0.95$, where the two paths separate, the token reaches the network through $\ell_k$, the path of \cref{lem:suff}. The default write of \cref{eq:write} sets $\ell_k=\delta_{a_k}$ at the written positions in the same way and jumps from time 0, where the linear read-out enters at full weight, and reaches a chain-rule cross-entropy of 0.99 nats (\cref{tab:joint}), against 0.87 at $u{=}0.95$. However, the accepted length is the same at both times (\cref{tab:sens}, bottom), so \method{} keeps the write that needs no extra time.

\begin{figure}[!htb]
\centering
\begin{tikzpicture}
\begin{groupplot}[group style={group size=2 by 1,horizontal sep=9mm},width=4.6cm,height=3.5cm,
  xmode=log,log basis x=2,xtick={1,2,4,8},xticklabels={1,2,4,8},xmin=0.85,xmax=9.5,
  tick label style={font=\scriptsize},title style={font=\scriptsize,yshift=-1.5mm},label style={font=\scriptsize},
  grid=major,grid style={gray!20},every axis plot/.append style={thick,mark size=1.3pt}]
\nextgroupplot[title={16-token block},ylabel={target nats per token},xlabel={calls},ymin=1.8,ymax=7.2]
\addplot[sf,mark=square*,error bars/.cd,y dir=both,y explicit] coordinates {(1,6.68) +- (0,0.11) (2,5.12) +- (0,0.20) (4,5.03) +- (0,0.17) (8,4.58) +- (0,0.12)};
\addplot[wr,very thick,mark=*,error bars/.cd,y dir=both,y explicit] coordinates {(1,6.68) +- (0,0.11) (2,4.87) +- (0,0.11) (4,3.19) +- (0,0.11) (8,2.36) +- (0,0.09)};
\nextgroupplot[title={32-token block},xlabel={calls},ymin=3.8,ymax=8.3]
\addplot[sf,mark=square*,error bars/.cd,y dir=both,y explicit] coordinates {(1,7.81) +- (0,0.04) (2,7.24) +- (0,0.07) (4,7.11) +- (0,0.10) (8,6.94) +- (0,0.09)};
\addplot[wr,very thick,mark=*,error bars/.cd,y dir=both,y explicit] coordinates {(1,7.81) +- (0,0.04) (2,6.55) +- (0,0.05) (4,5.27) +- (0,0.06) (8,4.42) +- (0,0.05)};
\end{groupplot}
\end{tikzpicture}
\caption{\textbf{The same drafter without its verifier.} Blocks sampled from the FlashMap drafter with the standard multi-call sampler (red) and with tokens sampled, written and the rest reset (blue), at equal calls; lower is more plausible under the target. 480 held-out contexts, mean and standard deviation over three seeds. Two samples of one context differ at 47 to 50\% of the positions for both samplers with 16-token blocks.}
\label{fig:samp}
\end{figure}
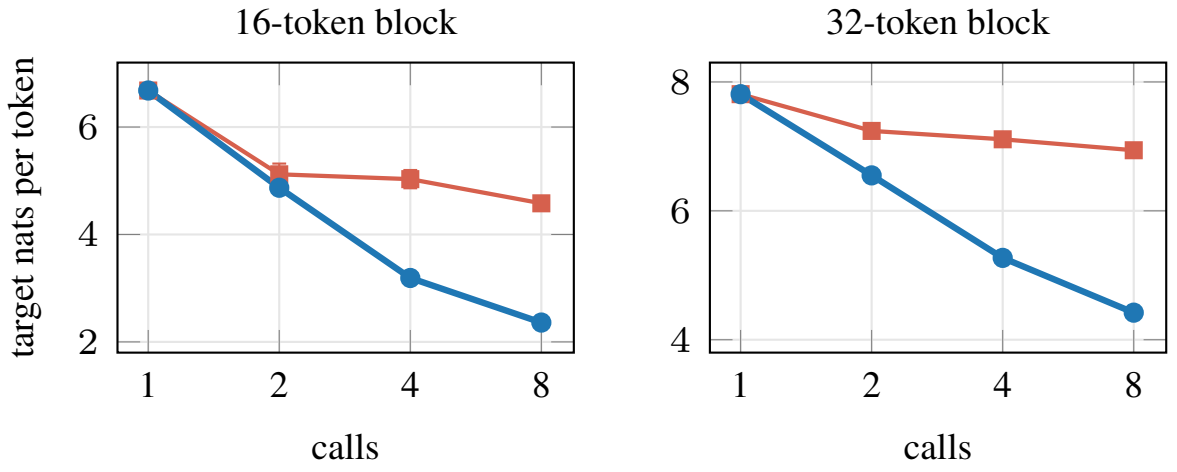

\begin{table}[!htb]
\centering\small
\setlength{\tabcolsep}{5pt}
\begin{tabular}{@{}lccc@{}}
\toprule
Target nats per token & 2 calls & 4 calls & 8 calls \\
\midrule
Standard sampler, $K{=}16$ & \underline{5.12}{\scriptsize$\pm$0.20} & 5.03{\scriptsize$\pm$0.17} & 4.58{\scriptsize$\pm$0.12} \\
\ours \Method{}, $K{=}16$ & \textbf{4.87}{\scriptsize$\pm$0.11} & \textbf{3.19}{\scriptsize$\pm$0.11} & \textbf{2.36}{\scriptsize$\pm$0.09} \\
\quad most confident first & 5.15{\scriptsize$\pm$0.13} & \underline{3.70}{\scriptsize$\pm$0.09} & \underline{2.40}{\scriptsize$\pm$0.14} \\
\quad random order & 5.20{\scriptsize$\pm$0.04} & 3.85{\scriptsize$\pm$0.03} & 2.96{\scriptsize$\pm$0.05} \\
\quad left to right & 5.45{\scriptsize$\pm$0.12} & 4.21{\scriptsize$\pm$0.12} & 2.87{\scriptsize$\pm$0.04} \\
\midrule
Standard sampler, $K{=}32$ & 7.24{\scriptsize$\pm$0.07} & 7.11{\scriptsize$\pm$0.10} & 6.94{\scriptsize$\pm$0.09} \\
\ours \Method{}, $K{=}32$ & \textbf{6.55}{\scriptsize$\pm$0.05} & \textbf{5.27}{\scriptsize$\pm$0.06} & \textbf{4.42}{\scriptsize$\pm$0.05} \\
\quad most confident first & 7.24{\scriptsize$\pm$0.07} & 6.20{\scriptsize$\pm$0.09} & \underline{4.86}{\scriptsize$\pm$0.05} \\
\quad random order & \underline{6.80}{\scriptsize$\pm$0.05} & \underline{5.74}{\scriptsize$\pm$0.06} & 4.91{\scriptsize$\pm$0.03} \\
\quad left to right & 7.37{\scriptsize$\pm$0.06} & 6.62{\scriptsize$\pm$0.06} & 5.44{\scriptsize$\pm$0.05} \\
\bottomrule
\end{tabular}
\caption{\textbf{The same drafter without its verifier, numbers of \cref{fig:samp}.} Blocks sampled from the FlashMap drafter with the standard multi-call sampler and with tokens sampled, written and the rest reset, at equal calls; lower is more plausible under the target. 480 held-out contexts, mean and standard deviation over three seeds. \Method{} writes positions spread evenly over the block; the indented rows change only which positions are written at each call. Two samples of one context differ at 47 to 50\% of the positions for both samplers at $K{=}16$.}
\label{tab:samp}
\end{table}

\subsection{Learned Writing}
\label{app:learned}

This subsection supports the generation results of the main text. It gives the accuracies behind the figures, the settings of the reward training, the comparison with supervised training, and further analyses of what the trained decision changes.

\begin{table}[!htb]
\centering\small
\setlength{\tabcolsep}{3pt}
\resizebox{\linewidth}{!}{%
\begin{tabular}{@{}lccc@{}}
\toprule
Accuracy (\%) at $n$ calls & Released & Budget & After \\
 & rule & rule & training \\
\midrule
Sudoku hard, $n{=}4/8/16$ & \underline{71.3} / \underline{79.4} / 80.6 & 53.6 / 78.9 / \underline{87.4} & \textbf{82.2}{\scriptsize$\pm$0.4} / \textbf{90.1}{\scriptsize$\pm$0.7} / \textbf{92.6}{\scriptsize$\pm$0.7} \\
Countdown, $n{=}4/8/16$ & \underline{51.7} / \underline{56.2} / \underline{58.3} & 46.4 / 51.8 / 55.4 & \textbf{59.5}{\scriptsize$\pm$2.8} / \textbf{62.0}{\scriptsize$\pm$1.3} / \textbf{63.8}{\scriptsize$\pm$1.3} \\
GSM8K, FMLM+ (Init), $n{=}8/16/32$ & 16.0 / 25.9 / 30.7 & -- & \textbf{32.4}{\scriptsize$\pm$2.6} / \textbf{38.4}{\scriptsize$\pm$4.1} / \textbf{39.2}{\scriptsize$\pm$4.2} \\
GSM8K, FMLM+ (no MDM init) & 8.6 / 15.5 / 19.0 & -- & \textbf{18.6}{\scriptsize$\pm$1.7} / \textbf{26.0}{\scriptsize$\pm$2.3} / \textbf{27.7}{\scriptsize$\pm$1.8} \\
\bottomrule
\end{tabular}}
\caption{\textbf{Training the write decision with the task reward lifts few-step accuracy.} FMLM+ checkpoints~\citep{postrefine} on the test sets (Sudoku 2{,}000 puzzles, Countdown 1{,}000 problems, GSM8K 1{,}319 problems); trained rows are means and standard deviations over five seeds (three for FMLM+ without MDM initialization); the two GSM8K rows are the two released TinyGSM checkpoints, and the Countdown model is trained by us with the released code for 300{,}000 steps with batch size 1{,}024. The first two columns are the untrained model under the two rules of \cref{sec:analysis}; on GSM8K the budget rule alone is far below the released rule and is not used. After training, Sudoku and Countdown use the budget rule and GSM8K the released rule.}
\label{tab:rl}
\end{table}

\begin{figure}[!htb]
\centering
\begin{tikzpicture}
\begin{groupplot}[group style={group size=3 by 1,horizontal sep=7mm},width=3.45cm,height=3.2cm,tick label style={font=\tiny},title style={font=\scriptsize,yshift=-1.5mm},label style={font=\scriptsize},grid=major,grid style={gray!20},scaled x ticks=false,xticklabel style={/pgf/number format/1000 sep=}]
\nextgroupplot[title={Sudoku, 4 calls},xlabel={updates},ylabel={held-out accuracy (\%)}]
\addplot[wr!45,thin,no marks] coordinates {(0,56.1) (250,69.3) (500,76.6) (750,81.7) (1000,82.0) (1250,82.6) (1500,84.8) (1750,84.5) (2000,85.1)};
\addplot[wr!45,thin,no marks] coordinates {(0,56.1) (250,68.7) (500,74.7) (750,78.7) (1000,80.1) (1250,81.6) (1500,82.3) (1750,83.2) (2000,83.2)};
\addplot[wr!45,thin,no marks] coordinates {(0,56.1) (250,74.2) (500,79.2) (750,81.0) (1000,82.8) (1250,82.8) (1500,82.7) (1750,83.2) (2000,85.0)};
\addplot[wr,very thick,no marks] coordinates {(0,56.1) (250,70.73) (500,76.83) (750,80.47) (1000,81.63) (1250,82.33) (1500,83.27) (1750,83.63) (2000,84.43)};
\nextgroupplot[title={Countdown, 4 calls},xlabel={updates}]
\addplot[wr!45,thin,no marks] coordinates {(0,49.7) (250,55.0) (500,57.7) (750,56.7) (1000,57.4) (1250,58.2) (1500,59.3) (1750,59.6) (2000,60.1)};
\addplot[wr!45,thin,no marks] coordinates {(0,49.7) (250,56.1) (500,57.1) (750,57.8) (1000,57.5) (1250,58.6) (1500,59.3) (1750,57.9) (2000,59.1)};
\addplot[wr!45,thin,no marks] coordinates {(0,49.7) (250,55.9) (500,59.4) (750,64.6) (1000,64.3) (1250,64.6) (1500,65.3) (1750,63.3) (2000,65.6)};
\addplot[wr,very thick,no marks] coordinates {(0,49.7) (250,55.67) (500,58.07) (750,59.70) (1000,59.73) (1250,60.47) (1500,61.30) (1750,60.27) (2000,61.60)};
\nextgroupplot[title={GSM8K, 8 calls},xlabel={updates}]
\addplot[wr!45,thin,no marks] coordinates {(0,32.0) (100,34.5) (200,40.0) (300,42.0) (400,45.8) (500,46.0) (600,48.0)};
\addplot[wr!45,thin,no marks] coordinates {(0,32.0) (100,32.8) (200,40.8) (300,44.8) (400,48.8) (500,50.5) (600,48.2)};
\addplot[wr!45,thin,no marks] coordinates {(0,32.0) (100,37.0) (200,41.0) (300,43.0) (400,42.8) (500,41.5) (600,44.2)};
\addplot[wr,very thick,no marks] coordinates {(0,32.0) (100,34.77) (200,40.6) (300,43.27) (400,45.8) (500,46.0) (600,46.8)};
\end{groupplot}
\end{tikzpicture}
\caption{\textbf{Accuracy rises throughout the training of the write decision.} Accuracy on held-out training problems during reward training; thin lines are three of the five seeds and the thick line their mean. The reported models are the last checkpoints.}
\label{fig:curves}
\end{figure}
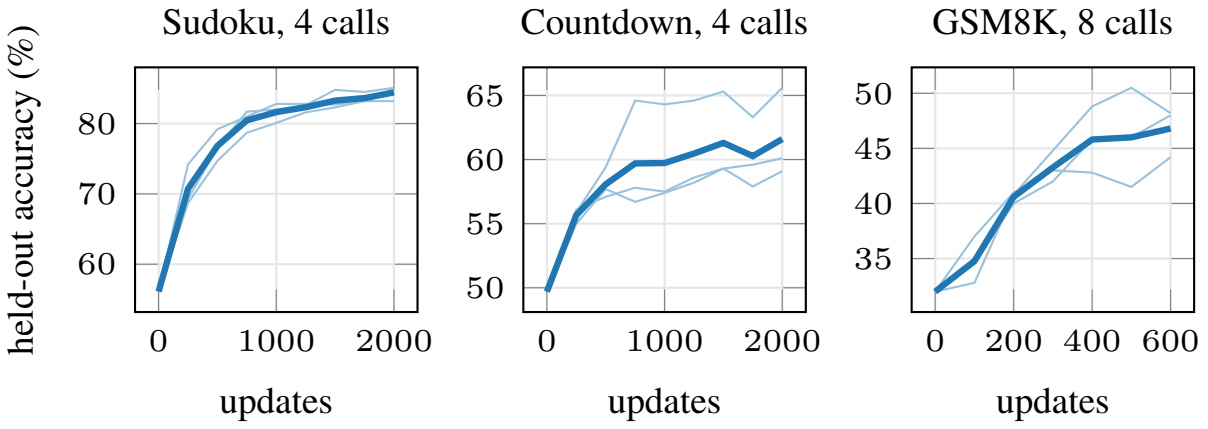

\paragraph{Training the write decision: details.} Every update uses 64 Sudoku or Countdown problems, or 16 TinyGSM problems, with eight trajectories each. The optimizer is AdamW with learning rate $10^{-5}$ for Sudoku and $3\cdot10^{-5}$ for Countdown and GSM8K, no weight decay, gradient clipping at 1 and Plackett--Luce temperature 1. Training runs for 2{,}000 updates for Sudoku and Countdown and 600 for GSM8K. On GSM8K the training policy keeps the threshold of the released rule: the budget is sampled among all open positions, and every position whose confidence exceeds the threshold (0.999) is written in addition. These positions are a deterministic function of the state, so they add no position term to the likelihood; their tokens are sampled and enter the token term. Training samples trajectories of 4 calls for Sudoku and Countdown and 16 for GSM8K.

\paragraph{Supervised training at the visited states.} We ask whether the reward is needed, or whether supervision at the same states gives the same gain. We therefore train with the cross-entropy to the reference answer at the states that the sampler visits, with the same problems, learning rate and number of updates as the reward training. On hard Sudoku this gives $68.2\pm1.9$ / $86.8\pm1.1$ / $91.5\pm0.5$\% at 4 / 8 / 16 calls under the released rule, its better rule, against $82.2\pm0.4$ / $90.1\pm0.7$ / $92.6\pm0.7$ for the trained write decision. On Countdown and GSM8K, where the answer is not unique, the reference disagrees with the tokens that the sampler has already written. As a result, Countdown gains nothing ($50.4\pm0.6$ / $56.4\pm0.4$ / $58.6\pm0.7$\%), and GSM8K falls below the untrained model. Therefore, the reward is essential for learning the decision.

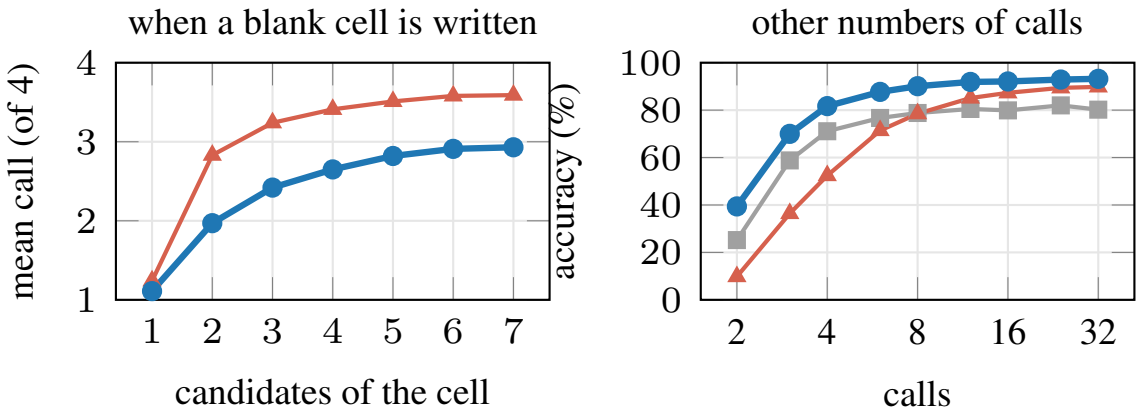
\begin{figure}[!htb]
\centering
\begin{tikzpicture}
\begin{groupplot}[group style={group size=2 by 1,horizontal sep=10mm},width=4.45cm,height=3.15cm,
  tick label style={font=\scriptsize},title style={font=\scriptsize,yshift=-1.5mm},label style={font=\scriptsize},
  grid=major,grid style={gray!20},every axis plot/.append style={thick,mark size=1.3pt}]
\nextgroupplot[title={when a blank cell is written},xlabel={candidates of the cell},ylabel={mean call (of 4)},xtick={1,2,3,4,5,6,7},ymin=1,ymax=4]
\addplot[sf,mark=triangle*] coordinates {(1,1.24) (2,2.83) (3,3.24) (4,3.41) (5,3.51) (6,3.58) (7,3.59)};
\addplot[wr,very thick,mark=*] coordinates {(1,1.11) (2,1.97) (3,2.42) (4,2.65) (5,2.82) (6,2.91) (7,2.93)};
\nextgroupplot[title={other numbers of calls},xlabel={calls},ylabel={accuracy (\%)},xmode=log,log basis x=2,xtick={2,4,8,16,32},xticklabels={2,4,8,16,32},ymin=0,ymax=100]
\addplot[ns,mark=square*] coordinates {(2,25.2) (3,58.8) (4,71.1) (6,76.7) (8,78.8) (12,80.5) (16,79.9) (24,82.0) (32,80.2)};
\addplot[sf,mark=triangle*] coordinates {(2,9.8) (3,36.4) (4,52.4) (6,71.4) (8,78.5) (12,85.1) (16,87.3) (24,89.4) (32,89.8)};
\addplot[wr,very thick,mark=*,error bars/.cd,y dir=both,y explicit] coordinates {(2,39.4) +- (0,1.4) (3,70.0) +- (0,1.1) (4,81.7) +- (0,1.4) (6,87.7) +- (0,1.1) (8,90.1) +- (0,0.8) (12,91.9) +- (0,0.9) (16,92.1) +- (0,1.0) (24,92.9) +- (0,0.6) (32,93.2) +- (0,1.2)};
\end{groupplot}
\end{tikzpicture}
\caption{\textbf{The trained decision writes the cells that need inference earlier.} Hard Sudoku, 2{,}000 test puzzles. Left: the call at which a blank cell is written, by the number of digits the givens leave open for it, before (red) and after training (blue), budget rule, four calls. Right: accuracy at numbers of calls the decision was not trained on (training uses four): released rule (grey), budget rule (red), after training (blue, three seeds). The right panel is a separate evaluation run from \cref{fig:rl}.}
\label{fig:learned}
\end{figure}

\paragraph{Further results for learned writing.} We first ask where the reward should act. With the reward on the endpoint of one call, GSM8K reaches $23.1\pm2.1$ / $26.5\pm1.2$ / $26.9\pm2.5$\% at 8 / 16 / 32 calls (16.0 / 25.9 / 30.7 before, $32.4\pm2.6$ / $38.4\pm4.1$ / $39.2\pm4.2$ with the reward on the writes). Thus, the reward on the writes gives the higher accuracy at every number of calls. We then ask whether the gain of the trained decision holds at other numbers of calls. Countdown after training solves $53.1\pm4.5$, $58.1\pm3.7$, $60.2\pm2.5$, $62.9\pm1.4$ and $64.4\pm1.5$\% with 2, 3, 4, 8 and 32 calls, against 40.9, 48.4, 53.8, 57.0 and 58.8\% for the released rule, in a separate evaluation run with other noise than \cref{tab:rl}. GSM8K solves $16.2\pm1.6$, $32.4\pm2.6$, $38.4\pm4.1$ and $39.5\pm2.7$\% with 4, 8, 16 and 64 calls (three seeds at 4 and 64), against 5.7, 17.1, 27.0 and 34.2\% (32.1\% with 48 calls) for the released sampler with one evaluation noise. The trained decision is therefore ahead at every number of calls.

\begin{table}[!htb]
\centering\small
\setlength{\tabcolsep}{4pt}
\resizebox{\linewidth}{!}{%
\begin{tabular}{@{}llcc@{}}
\toprule
Positions chosen by & Tokens from & 4 calls & 8 calls \\
\midrule
released model & released model & 53.0 & 78.2 \\
released model & trained model & 51.6{\scriptsize$\pm$0.5} & 78.3{\scriptsize$\pm$0.4} \\
\ours trained model & released model & \underline{79.5}{\scriptsize$\pm$0.7} & \underline{89.1}{\scriptsize$\pm$0.9} \\
\ours trained model & trained model & \textbf{82.3}{\scriptsize$\pm$0.3} & \textbf{90.1}{\scriptsize$\pm$0.9} \\
\midrule
head on the frozen model & released model & 70.0{\scriptsize$\pm$0.9} & 83.5{\scriptsize$\pm$1.5} \\
\bottomrule
\end{tabular}}
\caption{\textbf{The trained write decision carries the gain, with the released model's tokens.} Hard Sudoku, budget rule, accuracy (\%), three training seeds. The positions are chosen with one model's confidences and the tokens are filled in by another. Last row: the model is frozen and a small head that reads its last hidden layer is trained to rescore the positions. The untrained model scores 52.4 to 53.6\% at four calls and 78.2 to 79.8\% at eight across our tables and figures, and the trained model 81.7 to 82.4\% at four; these runs differ in how the fixed evaluation noise is batched.}
\label{tab:swap}
\end{table}

\begin{table}[!htb]
\centering\small
\setlength{\tabcolsep}{3.5pt}
\resizebox{\linewidth}{!}{%
\begin{tabular}{@{}lcccc@{}}
\toprule
Sudoku hard, accuracy (\%) & Calls & One & Own & One long \\
 & total / seq. & trajectory & score & trajectory \\
\midrule
Released, 2 trajectories & 8 / 4 & 53.5 & 65.0 & 79.8 \\
Released, 4 & 16 / 4 & 53.5 & 73.8 & 87.5 \\
Released, 8 & 32 / 4 & 53.5 & 81.3 & 89.3 \\
\midrule
Trained, 2 trajectories & 8 / 4 & 82.4 & 87.1 & 90.7 \\
Trained, 4 & 16 / 4 & 82.4 & 89.9 & 93.0 \\
Trained, 8 & 32 / 4 & 82.4 & 93.1 & 93.6 \\
\bottomrule
\end{tabular}}
\caption{\textbf{Parallel written hypotheses in generation.} Several four-call trajectories of one puzzle run in one batch (different noise for the released model, sampled write decisions for the trained one) and the trajectory with the largest sum of log-confidences at its writes is kept. ``One trajectory'' has the same four sequential calls, ``one long trajectory'' the same total calls. Budget rule, 2{,}000 test puzzles, one seed.}
\label{tab:branch}
\end{table}

\paragraph{Hypotheses in parallel.} Verified writing drafts several written hypotheses in one batch and lets the target select among them. We ask whether several written hypotheses with a selector also help in generation, and they do. Eight four-call trajectories in one batch, of which the one with the largest summed log-confidence is kept, solve 81.3\% of the hard puzzles with the released model and 93.1\% after training, against 53.5\% and 82.4\% for one trajectory (\cref{tab:branch}, one seed).

\begin{figure*}[t]
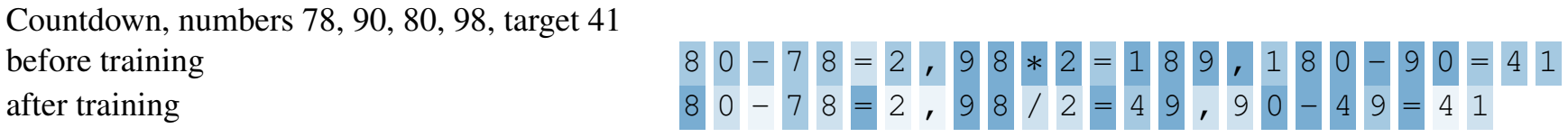

\centering
{\setlength{\fboxsep}{0.6pt}\scriptsize
\begin{tabular}{@{}ll@{}}
Countdown, numbers 78, 90, 80, 98, target 41 & \\
 before training & \colorbox{wr!40}{\strut\texttt{8}} \colorbox{wr!40}{\strut\texttt{0}} \colorbox{wr!40}{\strut\texttt{-}} \colorbox{wr!40}{\strut\texttt{7}} \colorbox{wr!40}{\strut\texttt{8}} \colorbox{wr!22}{\strut\texttt{{=}}} \colorbox{wr!40}{\strut\texttt{2}} \colorbox{wr!40}{\strut\texttt{,}} \colorbox{wr!60}{\strut\texttt{9}} \colorbox{wr!60}{\strut\texttt{8}} \colorbox{wr!60}{\strut\texttt{$\ast$}} \colorbox{wr!60}{\strut\texttt{2}} \colorbox{wr!40}{\strut\texttt{{=}}} \colorbox{wr!60}{\strut\texttt{1}} \colorbox{wr!60}{\strut\texttt{8}} \colorbox{wr!60}{\strut\texttt{9}} \colorbox{wr!60}{\strut\texttt{,}} \colorbox{wr!40}{\strut\texttt{1}} \colorbox{wr!60}{\strut\texttt{8}} \colorbox{wr!60}{\strut\texttt{0}} \colorbox{wr!60}{\strut\texttt{-}} \colorbox{wr!60}{\strut\texttt{9}} \colorbox{wr!60}{\strut\texttt{0}} \colorbox{wr!40}{\strut\texttt{{=}}} \colorbox{wr!40}{\strut\texttt{4}} \colorbox{wr!40}{\strut\texttt{1}} \\
 after training & \colorbox{wr!60}{\strut\texttt{8}} \colorbox{wr!22}{\strut\texttt{0}} \colorbox{wr!8}{\strut\texttt{-}} \colorbox{wr!40}{\strut\texttt{7}} \colorbox{wr!22}{\strut\texttt{8}} \colorbox{wr!60}{\strut\texttt{{=}}} \colorbox{wr!8}{\strut\texttt{2}} \colorbox{wr!8}{\strut\texttt{,}} \colorbox{wr!60}{\strut\texttt{9}} \colorbox{wr!60}{\strut\texttt{8}} \colorbox{wr!22}{\strut\texttt{/}} \colorbox{wr!22}{\strut\texttt{2}} \colorbox{wr!60}{\strut\texttt{{=}}} \colorbox{wr!40}{\strut\texttt{4}} \colorbox{wr!60}{\strut\texttt{9}} \colorbox{wr!22}{\strut\texttt{,}} \colorbox{wr!22}{\strut\texttt{9}} \colorbox{wr!60}{\strut\texttt{0}} \colorbox{wr!60}{\strut\texttt{-}} \colorbox{wr!60}{\strut\texttt{4}} \colorbox{wr!40}{\strut\texttt{9}} \colorbox{wr!60}{\strut\texttt{{=}}} \colorbox{wr!8}{\strut\texttt{4}} \colorbox{wr!22}{\strut\texttt{1}} \\
\end{tabular}}
\caption{\textbf{A Countdown example: what is written at which call.} Color is the call at which a token is written, from the first (light) to the fourth (dark). The derivation before training is not valid arithmetic; the one after training is. The first test problem, in order, that is failed before and solved after training ($16.6\pm2.2$\% of the test set over five training seeds; the reverse $3.3\pm0.3$\%). The Sudoku example of \cref{fig:sudoku} is chosen by the same rule.}
\label{fig:examples}
\end{figure*}

\subsection{Other Models and Related Techniques}
\label{app:models}

This subsection asks which other models read written tokens and places \method{} among related techniques. It covers a masked drafter, the continuous model ELF, and a table of the design space.

\begin{table}[!htb]
\centering\small
\setlength{\tabcolsep}{4pt}
\resizebox{\linewidth}{!}{%
\begin{tabular}{@{}llc@{}}
\toprule
Model & Input sees & Others right \\
\midrule
FlashMap~\citep{flashmap} & per-position likelihood & 0.46 $\to$ \textbf{0.91} \\
FMLM~\citep{fmlm} & raw state & 0.15 \\
ELF, distilled~\citep{elf} & encoder outputs & 0.19 to 0.22 \\
\bottomrule
\end{tabular}}
\caption{\textbf{Reading written tokens depends on what the input represents.} Agreement with the true text at the unwritten positions when every second position holds its true token; released checkpoints, no training. For FlashMap the first number is the first draft.}
\label{tab:probe}
\end{table}

\begin{table}[!htb]
\centering\small
\setlength{\tabcolsep}{3.5pt}
\resizebox{\linewidth}{!}{%
\begin{tabular}{@{}lccc@{}}
\toprule
Change from writing (\%) & GSM8K & HumanEval & MT-B. \\
\midrule
FlashMap, Qwen3-8B, released & $+22$ & $+24$ & $\boldsymbol{+23}$ \\
FlashMap, Qwen3-4B, released & $\boldsymbol{+23}$ & $\boldsymbol{+26}$ & $\boldsymbol{+23}$ \\
\midrule
DFlash, Qwen3-8B, released & $-19$ & $-22$ & $-8$ \\
DFlash, 8B, tuned w/o written blocks & $-20$ & $-23$ & $-8$ \\
DFlash, 8B, tuned with written blocks & $+17$ & $+10$ & $+12$ \\
DFlash, 8B, same, twice the steps & $\boldsymbol{+19}$ & $\boldsymbol{+12}$ & $\boldsymbol{+15}$ \\
\midrule
DFlash, Qwen3-4B, released & $-14$ & $-18$ & $-2$ \\
DFlash, 4B, tuned w/o written blocks & $-12$ & $-17$ & $-1$ \\
DFlash, 4B, tuned with written blocks & $\boldsymbol{+16}$ & $\boldsymbol{+7}$ & $\boldsymbol{+13}$ \\
\bottomrule
\end{tabular}}
\caption{\textbf{Writing prefixes needs no training for the flow-map drafter and has to be learned by the masked one.} Change in tokens per target pass when the most probable tree prefixes are written and the block is drafted again, relative to the one-draft tree of the same drafter (32 prefixes). Full test sets, temperature 0. Fine-tunes run 8{,}000 steps; in the written ones half of the blocks carry revealed tokens. Bold: best in each group.}
\label{tab:masked}
\end{table}

\paragraph{Validation on a masked drafter.}
\label{app:masked}
The criterion of \cref{sec:masked}, that a model reads written tokens when its input and its training cover written states, predicts opposite outcomes for two drafters, and we test the prediction on the second. The flow-map drafter, whose input covers written states, reads them with no training. For a masked drafter, writing should fail until such states are trained. We use DFlash~\citep{dflash}, a masked drafter released for the same targets, with a tree built on its one pass~\citep{ddtree}. DFlash is trained with every position of the block masked, so it has never seen a written token inside a block. As predicted, the released DFlash loses up to 22\% when prefixes are written in place of masks, on both targets (\cref{tab:masked}). \citet{dforktree} report the same for the DFlash drafters of two other targets: filling a branch's tokens into the block lowers the accepted length, which they attribute to training with masks after the first position. However, after fine-tuning in which half of the blocks carry revealed tokens, the same operation gains 7 to 17\%, while an identical fine-tune without such blocks changes nothing. In 32-bit arithmetic the output again equals the target's.

The cross-entropy shows the same reversal. In nats per token, the released DFlash has 2.59 in one pass and 2.90 by the chain rule over written prefixes, so there is nothing to read. After training, the one pass is at 2.50 and the chain rule falls to 1.40. Thus, the gap between what a drafter emits and what can be read from it is absent where the states were never trained and opens once they are, whereas the flow-map drafter has it from the start (3.02 against 0.99).

\paragraph{ELF: an endpoint without per-position uncertainty.} ELF~\citep{elf} decodes a point of a continuous embedding space. We ask two questions about it: whether it reads written tokens, and which tokens to write. We fine-tune it on Sudoku three times and report means and standard deviations over the three models (2{,}000 hard test puzzles).

First, ELF reads written tokens. With the more confident half of the answer cells set to the reference answer at the middle of an 8-step trajectory, $97.3\pm1.4$\% of the puzzles are solved, and $99.9\pm0.1$\% are solved when the other cells are reset to noise.

However, ELF's own confidence does not say which cells to trust. The more confident half errs at $5.2\pm0.6$\% and the other half at $5.6\pm0.6$\%. As a result, writing the confident half solves as many puzzles as writing a random half ($72.1\pm2.8$\% and $71.4\pm2.0$\%). Agreement between drafts does order the cells: of four drafts of 4 steps from different noise, the cells on which all agree err at $1.6\pm0.2$\%, those with one dissent at $30.5\pm2.3$\% and those on which only two agree at $52.9\pm0.7$\%.

We therefore write the cells with the highest agreement, with the majority token, and draft the rest again. This solves $78.8\pm1.6$\%, $80.7\pm1.3$\% and $81.5\pm1.8$\% in 2, 3 and 4 rounds with two drafts per round, and $82.9\pm1.0$\%, $85.1\pm1.2$\% and $85.5\pm1.2$\% with four. For comparison, ELF's own sampler solves $76.4\pm3.1$\%, $78.2\pm3.4$\% and $79.1\pm3.5$\% with 8, 16 and 64 steps, and writing by the confidence of one draft $70.9\pm2.2$\% and $74.1\pm2.1$\% in 2 and 4 rounds. Within each model, writing by the agreement of four drafts exceeds the saturated own sampler by 8.4, 7.1 and 3.8 points. Thus, ELF gains from writing once agreement between drafts chooses the cells.

Finally, we apply reward training of the write decision to the first of the three models, with the gradient taken through the steps of one round and not between rounds. This training improves the model itself: its own sampler rises from $76.6\pm0.3$\% to $86.2\pm0.3$\% at 64 steps (deviation over evaluation noise before training and over three training seeds after).

\begin{figure}[!htb]
\centering
\begin{tikzpicture}
\begin{groupplot}[group style={group size=2 by 1,horizontal sep=10mm},width=4.45cm,height=2.8cm,
  tick label style={font=\scriptsize},title style={font=\scriptsize,yshift=-1.5mm},label style={font=\scriptsize},
  grid=major,grid style={gray!20},every axis plot/.append style={thick,mark size=1.3pt}]
\nextgroupplot[title={wrong cells (\%)},ybar,bar width=5pt,ymin=0,ymax=60,xtick={1,2,3.4,4.4,5.4},xticklabels={hi,lo,4/4,3/4,2/4},xmin=0.4,xmax=6,x tick label style={font=\tiny},xlabel={confidence\quad drafts that agree}]
\addplot[fill=sf!55,draw=sf!80!black] coordinates {(1,5.2) (2,5.6)};
\addplot[fill=wr!55,draw=wr!80!black] coordinates {(3.4,1.6) (4.4,30.5) (5.4,52.9)};
\nextgroupplot[title={accuracy (\%)},xlabel={calls},xmode=log,log basis x=2,xtick={10,20,40,80},xticklabels={10,20,40,80},xmin=8,xmax=95,ymin=66,ymax=88]
\addplot[ns,mark=square*] coordinates {(9,76.4) (17,78.2) (65,79.1)};
\addplot[sf,mark=triangle*] coordinates {(10,70.9) (20,74.1)};
\addplot[wr,mark=o] coordinates {(20,78.8) (30,80.7) (40,81.5)};
\addplot[wr,very thick,mark=*] coordinates {(40,82.9) (60,85.1) (80,85.5)};
\end{groupplot}
\end{tikzpicture}
\caption{\textbf{On ELF the endpoint cannot say which cells to trust; agreement between drafts can.} Hard Sudoku, no training of the sampler, mean of three task fine-tunings. Left: share of wrong cells in the more and the less confident half of one draft, and by how many of four drafts agree. Right: ELF's own sampler (grey), writing by the confidence of one draft (red), and writing by the agreement of two (open) and four drafts (blue).}
\label{fig:elf}
\end{figure}
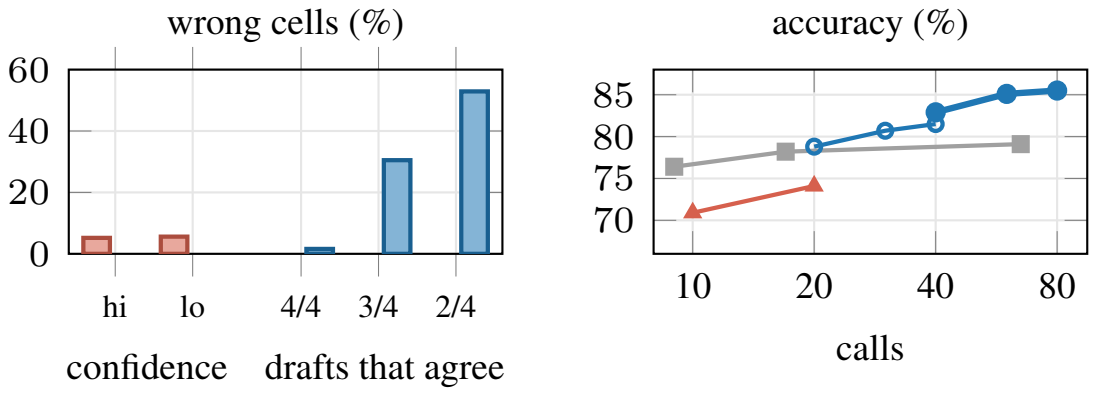

\paragraph{ELF at other difficulties.} We repeat the comparison on easier puzzles, with one model per difficulty and deviations over three draws of the evaluation noise. Writing by the agreement of four drafts, in four rounds and with no training, solves $95.7\pm0.3$\% of medium and $98.8\pm0.1$\% of easy Sudoku puzzles, where ELF's own sampler saturates at $90.9\pm0.3$\% and $97.1\pm0.5$\%; writing by the confidence of one draft gives $89.3\pm0.4$\% and $95.4\pm0.5$\%. Thus, the three samplers rank in the same order at every difficulty.

\begin{table}[!htb]
\centering\small
\setlength{\tabcolsep}{3pt}
\resizebox{\linewidth}{!}{%
\begin{tabular}{@{}llll@{}}
\toprule
A position is conditioned on & Chosen by & Trained & Instance \\
\midrule
soft prediction & -- & -- & multi-call sampling \\
one token, at the output & every tree node & head & \citet{treeflash} \\
statistics, on the scores & every tree node & -- & \citet{dforktree} \\
tokens, at the input & confidence rule & model & Posterior Refinement \\
tokens, at the input & separate policy & policy & \citet{unmaskpolicy} \\
\ours tokens, at the input & verifier's tree & -- & \method{}, verified \\
\ours tokens, at the input & trained decision & model, via the decision & \method{}, learned \\
\bottomrule
\end{tabular}}
\caption{\textbf{What passes from one call to the next, and who chooses it.} Writing tokens at the input is the operation in the last four rows, and \method{} denotes the last two; this paper shows that a flow-map drafter supports it without training, and adds the last two ways of choosing the tokens.}
\label{tab:space}
\end{table}

\paragraph{Related techniques in one design space.} We place \method{} among related techniques by two questions: what a position is conditioned on in the next call, and who chooses it. \Cref{tab:space} lists the answers for every technique.

\end{document}